\documentclass[10pt,letterpaper]{article}
\usepackage[letterpaper,textwidth=6.5in,textheight=9.15in,centering]{geometry}
\usepackage[T1]{fontenc}
\usepackage{lmodern,microtype}
\usepackage[scaled=0.97]{helvet}
\usepackage{tikz}
\usepackage{natbib}
\setcitestyle{authoryear,round,citesep={;},aysep={,},yysep={;}}
\usepackage{xspace,xcolor}
\usepackage{graphicx}
\usepackage{amsmath}
\usepackage{amssymb}
\usepackage{booktabs}
\usepackage{caption}
\usepackage{enumitem}
\usepackage{multirow}
\usepackage{makecell}
\usepackage{array}
\usepackage{colortbl}
\usepackage{tabularx}
\usepackage{longtable}
\usepackage{placeins}
\usepackage{needspace}
\usepackage{algorithm}
\usepackage{algpseudocode}

\graphicspath{{figures/}}

\newcommand{\ours}{Overjet-1\xspace}
\newcommand{\bench}{Overjet Dental Bench\xspace}
\newcommand{\graphname}{Dental Graph\xspace}

\newcommand{\na}{\textendash}

\newcommand{\ncorpus}{1{,}607{,}528\xspace}
\newcommand{\ncorpusfull}{1{,}631{,}594\xspace}
\newcommand{\nchannels}{122\xspace}
\newcommand{\ncotshare}{54.2\%\xspace}
\newcommand{\nbase}{Gemma 4 26B-A4B\xspace}

\newcommand{\best}[1]{\textbf{#1}}
\newcommand{\nd}[1]{\underline{#1}}

\newcolumntype{L}{>{\raggedright\arraybackslash}X}
\newcolumntype{C}{>{\centering\arraybackslash}X}
\newcommand{\hlrow}{\rowcolor{ourshl}}

\setlist{nosep,leftmargin=1.2em}

\definecolor{ink}{HTML}{1D1A2C}
\definecolor{accent}{HTML}{56458C}
\definecolor{cover}{HTML}{F3F1FA}
\definecolor{ourshl}{HTML}{F1EDFF}
\definecolor{link}{HTML}{504AB9}
\usepackage[unicode,pdfencoding=auto,colorlinks,allcolors=link]{hyperref}
\usepackage[capitalise,nameinlink]{cleveref}
\crefname{figure}{Figure}{Figures}
\crefname{equation}{Equation}{Equations}
\hypersetup{
  pdftitle={Overjet-1: A Multi-modal Generalist Vision-Language Model for Grounded Dental Image Understanding},
  pdfauthor={Chenjun Li, Sri Kalyan Yarlagadda, Xinyu Yuan, Sagar Bhonde, Parisa Badihi Najafabadi, Kevin Wang, Mahmoud Sayed Badry, Asmaa Mady, Alireza Sojoudi, Seyed Sadegh Mohseni Salehi, Natalia Chalmers, Wardah Inam, Johannes C. Paetzold, Jo Schlemper}
}
\makeatletter
\providecommand{\theHALG@line}{}
\renewcommand{\theHALG@line}{\theHalgorithm.\arabic{ALG@line}}
\renewcommand{\@seccntformat}[1]{\csname the#1\endcsname\enspace}
\renewcommand{\section}{%
  \Needspace{6\baselineskip}%
  \@startsection{section}{1}{\z@}{-2.3ex plus -.5ex minus -.2ex}{.8ex plus .2ex}{\sffamily\fontsize{13}{15}\selectfont\bfseries\color{ink}\raggedright}}
\renewcommand{\subsection}{%
  \Needspace{4\baselineskip}%
  \@startsection{subsection}{2}{\z@}{-1.7ex plus -.4ex minus -.2ex}{.5ex plus .2ex}{\normalsize\sffamily\bfseries\color{ink}\raggedright}}
\renewcommand{\subsubsection}{\@startsection{subsubsection}{3}{\z@}{-1.5ex plus -.3ex minus -.2ex}{.3ex plus .1ex}{\normalsize\sffamily\bfseries\color{ink}\raggedright}}
\renewcommand{\paragraph}{\@startsection{paragraph}{4}{\z@}{1.3ex plus .4ex minus .2ex}{-.65em}{\normalsize\bfseries}}
\makeatother

\newcommand{\overjetlogo}{%
  \mbox{%
    \raisebox{-2.6pt}{\includegraphics[width=15pt]{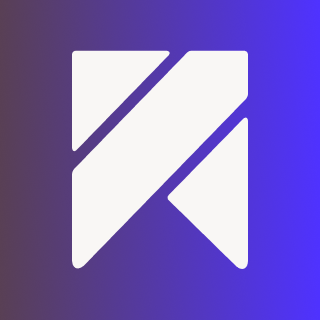}}%
    \hspace{4pt}\includegraphics[width=49pt]{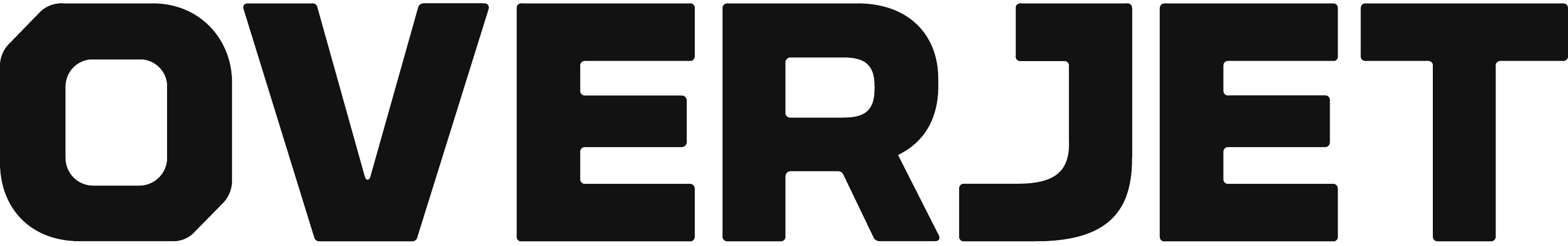}%
  }%
}
\newcommand{\authorname}[2]{\mbox{#1\textsuperscript{\color{accent}#2}}}
\renewenvironment{abstract}
  {\par\medskip\color{ink}\noindent\ignorespaces}
  {\par}

\makeatletter
\newcommand{\ps@firstpage}{%
  \def\@oddfoot{\footnotesize\color{accent}$^*$Work completed during an internship at Overjet.\hfil}%
}
\makeatother

\begin{document}
\thispagestyle{firstpage}

\noindent
\begin{tikzpicture}
  \node[fill=cover, rounded corners=9pt, inner xsep=16pt, inner ysep=13pt, outer sep=0pt] {%
    \begin{minipage}{\dimexpr\linewidth-32pt\relax}
      \begin{flushleft}
        {\sffamily\bfseries\fontsize{19}{22}\selectfont\color{ink}%
         Overjet-1: A Multi-modal Generalist\hfill\overjetlogo\\
         Vision-Language Model for Grounded\\
         Dental Image Understanding\par}
        \vspace{7pt}
        {\sffamily\bfseries\fontsize{9}{13}\selectfont
         \authorname{Chenjun Li}{1,2,*}, \authorname{Sri Kalyan Yarlagadda}{1},
         \authorname{Xinyu Yuan}{1}, \authorname{Sagar Bhonde}{1},
         \authorname{Parisa Badihi Najafabadi}{1},
         \authorname{Kevin Wang}{1}, \authorname{Mahmoud Sayed Badry}{1},
         \authorname{Asmaa Mady}{1}, \authorname{Alireza Sojoudi}{1},
         \authorname{Seyed Sadegh Mohseni Salehi}{1},
         \authorname{Natalia Chalmers}{1}, \authorname{Wardah Inam}{1},
         \authorname{Johannes C. Paetzold}{2}, \authorname{Jo Schlemper}{1}\par}
        \vspace{5pt}
        {\small\color{accent}%
         \textsuperscript{1}Overjet \quad
         \textsuperscript{2}Cornell University\par}
      \end{flushleft}
      \setlength{\medskipamount}{0pt}
      \begin{abstract}
A complete dental examination is an inherently multi-modal, multi-view diagnostic
task: no single imaging source provides complete insight into underlying
pathologies. Clinicians aggregate evidence across sources such as panoramic and
intraoral radiographs, color photographs, cephalograms, periodontal charts, and 3D
CBCT scans. With the advent of deep learning and vision-language models (VLMs),
significant progress has been made in dental image analysis. However, current VLMs
and task-specific models process single images in isolation, missing crucial
cross-modal context and allowing errors to compound across findings.
We present \textit{\ours}, a generalist dental VLM built on \nbase that natively
processes multi-image, multi-modal inputs. \ours is post-trained on \ncorpusfull
supervised records spanning \nchannels dental tasks. These records are organized
through the \graphname, a case-level representation that unifies tooth
segmentations, finding regions, clinical measurements, and 3D geometry across all
available multi-modal sources. The graph supplies the spatial coordinates for each
training target, links observations of the same tooth across views, and constructs
chain-of-thought (CoT) reasoning paths through graph traversal.
We introduce \textit{Dental Consistency Reinforcement Learning (DC-RL)}, a novel
framework extending Group Relative Policy Optimization (GRPO). DC-RL computes
verifiable, deterministic reward signals directly from grounded facts in the
\graphname, simultaneously optimizing diagnostic correctness and spatial
localization without relying on extensive manual annotation or CoT distillation.
Evaluated on MMOral-OPG-Bench, \ours achieves a new state of the art of $71.5\%$,
compared to the best baseline of $61.3\%$. We also introduce \textit{\bench}, a more
comprehensive benchmark covering 9 task families across single-image, multi-image,
and multi-modal setups. \ours achieves a composite score of 73.5\% on \bench,
outperforming top proprietary and open-source baselines ($37.2\%$) significantly on
real-world tasks. To our knowledge, \ours is the first model natively trained and
evaluated on both multi-image and multi-modal dental tasks with grounded
supervision.
\end{abstract}

      \vspace{6pt}
      {\sffamily\small
        \href{https://anonymous.4open.science/r/Overjet-1-code-D205}{\textbf{Code}}%
        \enspace{\color{accent!45}\textbar}\enspace
        \textcolor{ink}{Please follow \href{https://www.overjet.com/}{our website}
          for updates on the benchmark evaluations.}\par}
    \end{minipage}%
  };
\end{tikzpicture}
\par

\begin{figure}[!t]
  \centering
  \includegraphics[width=0.95\linewidth]{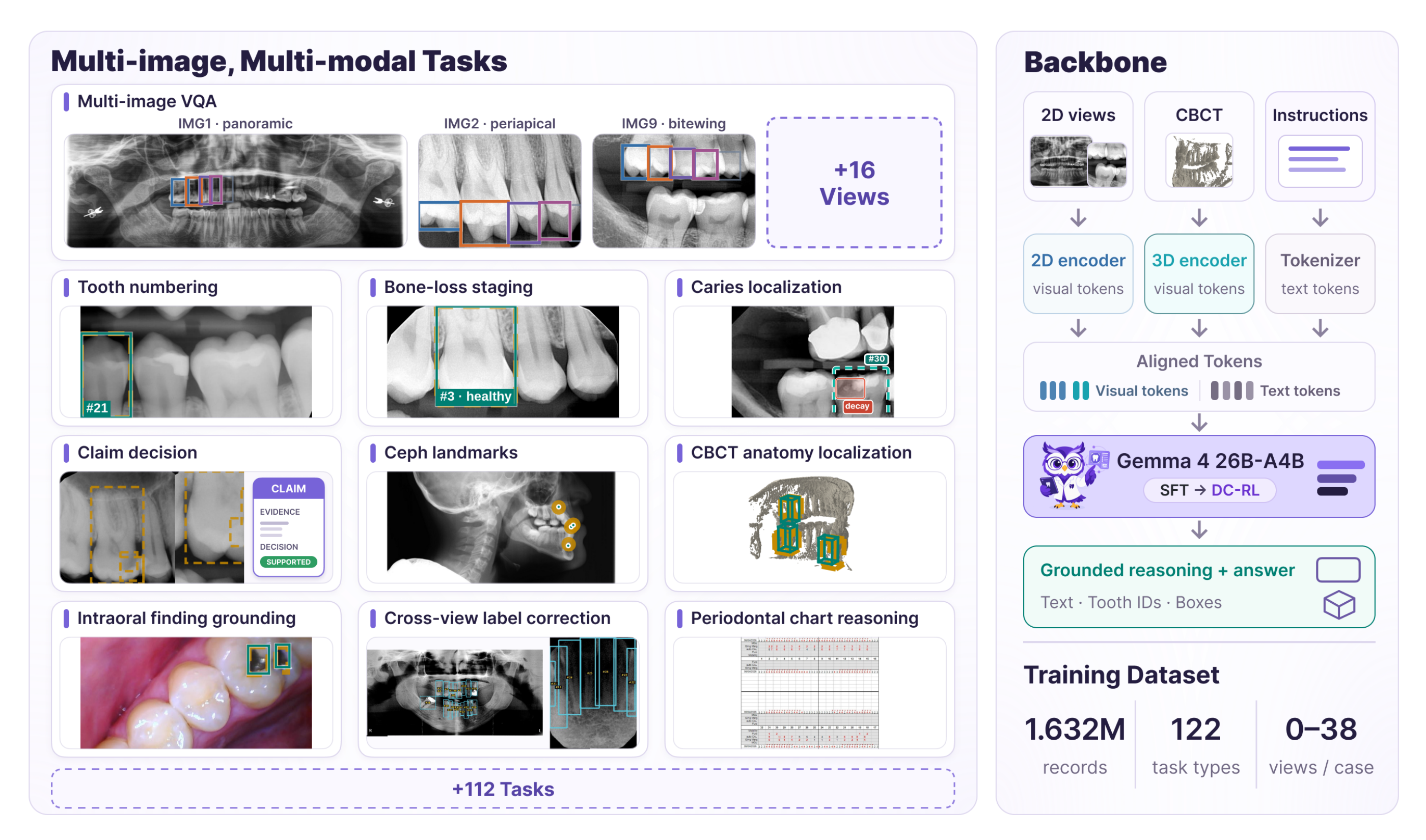}
  \caption{\textbf{Overview of \ours capabilities and architecture.}
  \emph{Left:} Ten representative tasks spanning multi-image and multi-modal
  dental inputs.
  \emph{Right:} 2D images, CBCT volumes, and text instructions are encoded
  separately and passed to a shared language model, which generates clinical
  text, tooth identities, and coordinates. \ours is trained with supervised
  fine-tuning followed by DC-RL. The lower panel summarizes the training
  dataset.}
  \label{fig:overview}
\end{figure}

\section{Introduction}
\label{sec:intro}

Real-world dental diagnosis is inherently a multi-modal, multi-view reasoning
task because no single imaging modality captures the complete clinical
picture. Visual examination is the first-line method for caries on accessible
surfaces, while intraoral bitewing radiographs provide complementary evidence.
Cone-beam computed tomography (CBCT) adds 3D anatomical information beyond 2D
radiography in selected endodontic situations and for indications such as impacted
teeth and implant placement~\citep{aae2015cbct}. Periodontal assessment
adds structured clinical measurements: conventional 2D radiographs do not
capture soft-tissue attachment, so probing and periodontal charting remain
necessary alongside radiographic bone
assessment~\citep{herrera2025periodontal}. Dental clinicians---and dental AI
systems---therefore cannot treat image interpretation as an isolated single-view
classification task. A generalist system must aggregate heterogeneous 2D, 3D,
visual, and structured clinical evidence into a unified tooth-level
understanding.

CNN- and transformer-based specialized models trained for tooth segmentation,
numbering, and pathology detection can perform very well on panoramic and intraoral
radiographs~\citep{ufba2018,dentex2023,oralbbnet2024,yarlagadda2025development}.
However, most of these specialized models accept only one image from a specific
modality, operate within a fixed label space, and return labels or segmentation
masks. In practice, these tasks are handled by separate models. Even when each model
is accurate on its own task, their predictions can disagree about the same tooth
across images or modalities. The main limitation is therefore not single-task
accuracy, but the lack of one consistent and explainable interpretation of the whole
case.

\begin{figure}[!htb]
  \centering
  \includegraphics[width=0.95\linewidth]{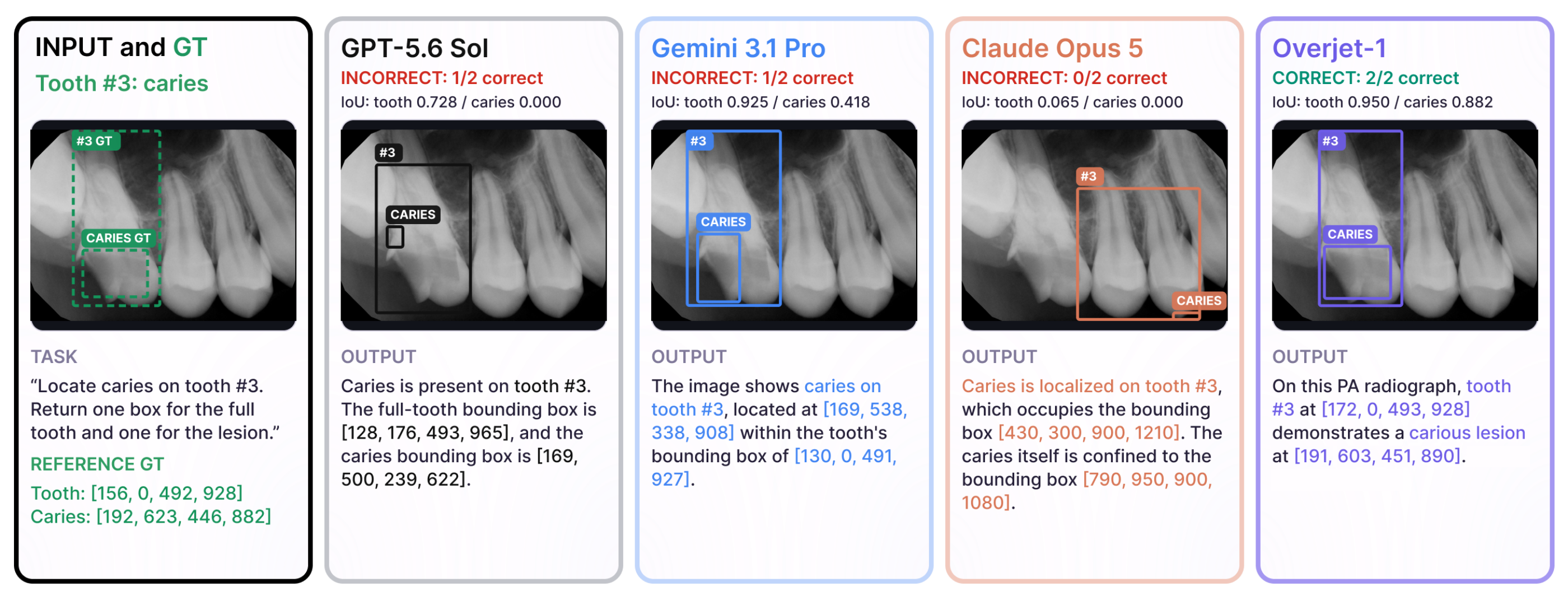}
  \caption{\textbf{Caries localization on a periapical radiograph.}
  Three frontier vision-language models and \ours receive the same image
  and prompt. GPT-5.6 Sol, Gemini 3.1 Pro, and Claude Opus 5 all report that caries
  is present, but their lesion boxes miss the annotated region. Only \ours correctly
  localizes both tooth \#3 and the carious lesion.}
  \label{fig:compare}
\end{figure}

Vision-language models have shown promising results in medical
imaging~\citep{llavamed2023,medflamingo2023,medpalmm2024,medgemma15_4bit2026}, and
recent work has begun to extend them to dentistry~\citep{mmoral2025,
oralgptomni2025,oralgptplus2026}. However, even when medical VLMs cover several
modalities, their training and evaluation usually treat each image
independently~\citep{dentiask2026,oralmllmbench2026,metadent2026}, leaving
case-level reasoning across multiple inputs underexplored. Beyond being
underexplored, such cross-image reasoning is also difficult: on general-domain
benchmarks, even frontier VLMs fall well below human accuracy and below their own
single-image performance~\citep{muirbench2025,mmiu2025,blink2024,mirb2024}.
Moreover, language generation does not by itself ensure that an answer is based on
the relevant image evidence. In \cref{fig:compare}, all three frontier models
identify caries on tooth \#3, yet their predicted bounding boxes miss the annotated
lesion.

Crucially, no existing dental benchmark evaluates grounding and reasoning across
multiple images within a case, preventing accurate quantification of this
performance gap.
To address these limitations, we propose a method for constructing
high-quality grounded training data, a novel specialized reinforcement learning
framework that exploits dental data structure, and a novel multi-modal evaluation
benchmark. Our contributions are the following:

\begin{itemize}\itemsep2pt
  \item \textbf{Large-scale grounded dental supervision.}
  Training a VLM on multi-image, multi-modal dental cases requires explicit
  links across the inputs: which observations belong to the same tooth,
  which finding comes from which source, and where the supporting evidence
  appears. We construct this supervision from a large, diverse clinical
  database spanning the full range of dental modalities, including repeated
  observations of the same teeth across radiographs, photographs, and 3D
  scans. We generate tooth segmentations, finding regions, and clinical
  measurements from proprietary specialist systems, such that every
  coordinate and clinical fact traces to a source annotation and is \textit{grounded}
  in the images. From this data we build \ncorpusfull multi-modal,
  multi-image records across \nchannels tasks.

  \item \textbf{Scalable chain-of-thought generation through Dental Graph.}
  We organize this dataset and its annotations into the \graphname, a
  case-level representation indexed by tooth and view that anchors each
  training target in image geometry. \textit{Graph traversal} then generates
  chain-of-thought (CoT) traces that identify the relevant teeth, link each finding
  to its region, and derive the final answer. This yields reasoning
  supervision at scale, derived from the graph itself and extending grounding
  to the intermediate reasoning steps rather than the final answer alone.
  \ncotshare (more than 800,000) of the records include such traces.

  \item \textbf{Dental consistency reinforcement learning (DC-RL).}
  We introduce \emph{DC-RL}, a novel GRPO framework specialized for dental tasks
  that computes a deterministic, verifiable reward directly from the task
  schema and the graph, without a learned reward model or an LLM judge. The
  highest reward is given when the final answer is clinically correct, the
  reasoning trace supports that answer, and the grounding references identify
  the correct teeth and regions; the reward also checks tooth order, spacing,
  and arch separation within each view, and shared tooth identities across images
  and modalities. DC-RL improves every
  reported metric, adding 7.6 points to the \bench Overall score over a matched
  control without spatial consistency.

  \item \textbf{State-of-the-art performance on a public dental benchmark.}
  We fine-tune Gemma 4 26B-A4B on this data with the proposed method. The resulting
  model, \ours, achieves a new state of the art of 71.5\% and 75.1\% on the closed
  and open splits of MMOral-OPG-Bench, exceeding the strongest baselines by
  10.2 and 11.5 points and surpassing proprietary frontier models, while zero-shot
  outperforming a dental VLM trained directly on the benchmark dataset. We also
  compare \ours with specialist systems for
  dental-image modality recognition and end-to-end tooth numbering, and \ours
  remains competitive on both (\cref{sec:results:specialist}).

  \item \textbf{\bench, a multi-modal VLM benchmark for broad dental image
  understanding.}
  To evaluate case-level reasoning with explicit spatial grounding, we construct
  \bench, which evaluates localization, tooth identification, question
  answering, cross-view reasoning, and report generation on both single- and
  multi-image cases. \ours reaches 73.5\% on \bench, a gain of 36.3 points
  over the second-best model, with larger remaining challenges for comparison models
  on multi-image and multi-modal tasks.
\end{itemize}

\section{Related Work}
\label{sec:related}

\paragraph{Specialist models for dental image analysis.}
Automated dental image analysis has been extensively
investigated~\citep{singh2022dentalreview,sivari2023dentalDL,demir2024dentallesion,khattak2025dentalreview,zhou2025dentalsurvey}.
Representative examples include tooth instance segmentation on panoramic
radiographs~\citep{ufba2018,oralbbnet2024} and benchmarks for tooth
detection, enumeration, and diagnosis~\citep{dentex2023}.
Other extensively studied tasks include caries
detection~\citep{mohammadrahimi2022cariesreview} and radiographic periodontal
bone loss assessment~\citep{khubrani2025periodontalreview}.
These models can achieve strong performance in the settings for which
they are trained, but they usually use a fixed label set, return labels,
boxes, or masks, and process one image at a time.
Applying them to a complete examination in real-world scenarios therefore
often requires several models and an additional procedure to combine
their outputs across tasks and views.

\paragraph{Medical and dental vision-language models.}
Medical vision-language models have been developed for biomedical question
answering, few-shot image interpretation, and broader multi-modal medical
tasks~\citep{llavamed2023,medflamingo2023,medpalmm2024,li2025fine,li2025synthetic}. MMOral introduced
1.3 million instructions from 20,563 panoramic images and used them to train
the 7B OralGPT model~\citep{mmoral2025}. OralGPT-Omni expanded to five
modalities and added a reasoning dataset and the MMOral-Uni
benchmark~\citep{oralgptomni2025}. OralGPT-Plus introduced visual-tool use and
reinforcement learning for panoramic analysis~\citep{oralgptplus2026}. DentVLM
fine-tunes a general VLM for seven imaging modalities and 36 tasks, but reads
each image on its own and names a predefined region instead of returning
coordinates~\citep{dentvlm2026}. OrthoAgent and DentAgent leave the model
untrained and route the images through specialist tools, merging the outputs
with fixed rules~\citep{orthoagent2026} or flagging conflicts among
them~\citep{dentagent2026}. Neither system is trained to check the evidence
against the image, so a tool error that nothing contradicts passes into the
answer. In contrast, we organize the training data by examination rather than treating
each image in isolation, and train the model itself to ground and check each
finding.

\paragraph{Grounding in vision-language models.}
Grounded vision-language models connect generated text to points, boxes, or
masks. Shikra and Kosmos-2 represent spatial references in the language
sequence~\citep{shikra2023,kosmos2_2023}, while Ferret, Groma, and GLaMM use
region features or segmentation
interfaces~\citep{ferret2024,groma2024,glamm2024}. In medical imaging, MAIRA-2
and related work ground phrases in radiology
reports~\citep{maira2_2024,medrg2024}. Thinking with Visual Primitives extends
grounding to intermediate reasoning steps~\citep{visualprimitives2026}. Likewise, we include
coordinates directly in the reasoning process and the final output. Every piece of evidence is derived
from geometry stored in the \graphname, so the tooth identity, clinical finding,
and supporting image region remain linked to the same source annotation.

\paragraph{Reinforcement learning for medical reasoning.}
Recent medical vision-language models use GRPO and related methods to improve
reasoning from verified examples~\citep{medvlmr1_2025}. These approaches use rewards designed for
answer verification or tool use, whereas grounded dental answers require a
score for both clinical content and spatial evidence. Our reward is computed
directly from the \graphname rather than by a learned judge. The spatial terms
contribute only when the clinical answer is correct, so a plausible box cannot
compensate for a wrong answer.

\section{Method}
\label{sec:method}

We formulate conditional generation over a set of
multi-modal inputs: let $X=(x_1,\ldots,x_m)$ denote the visual or
textual inputs available for one dental examination, which we refer to as a
case. Given a task prompt $q$, \ours models
$p_\theta(y\mid X,q)$, where the target $y$ contains the clinical answer and
grounding information for the teeth or findings it mentions.

\subsection{Grounded dental reasoning data}
\label{sec:method:graph}

Our proprietary database groups all material from the same dental examination.
Specialist systems provide tooth segmentations, finding regions, restorations,
bone measurements, and cephalometric landmarks; structured records provide
periodontal measurements, clinical notes, and treatment information; and human
annotations provide precise geometry for tasks such as full-mouth tooth
numbering. For each case, we combine these sources in a \graphname
$\mathcal{G}=(V,E_{\mathrm{within}},E_{\mathrm{cross}})$. A node $v\in V$
represents one appearance of a tooth in one image and stores its image
identifier, tooth number, geometry, findings, restorations, and available
measurements. Structured information used by a task but not tied to a specific
tooth is stored as a case-level attribute rather than as a node. Edges in
$E_{\mathrm{within}}$ encode relationships among tooth appearances in the same
image, while edges in $E_{\mathrm{cross}}$ link appearances of the same
physical tooth across images.

\begin{figure}[!htb]
  \centering
  \includegraphics[width=0.95\linewidth,trim=0 475bp 0 0,clip]{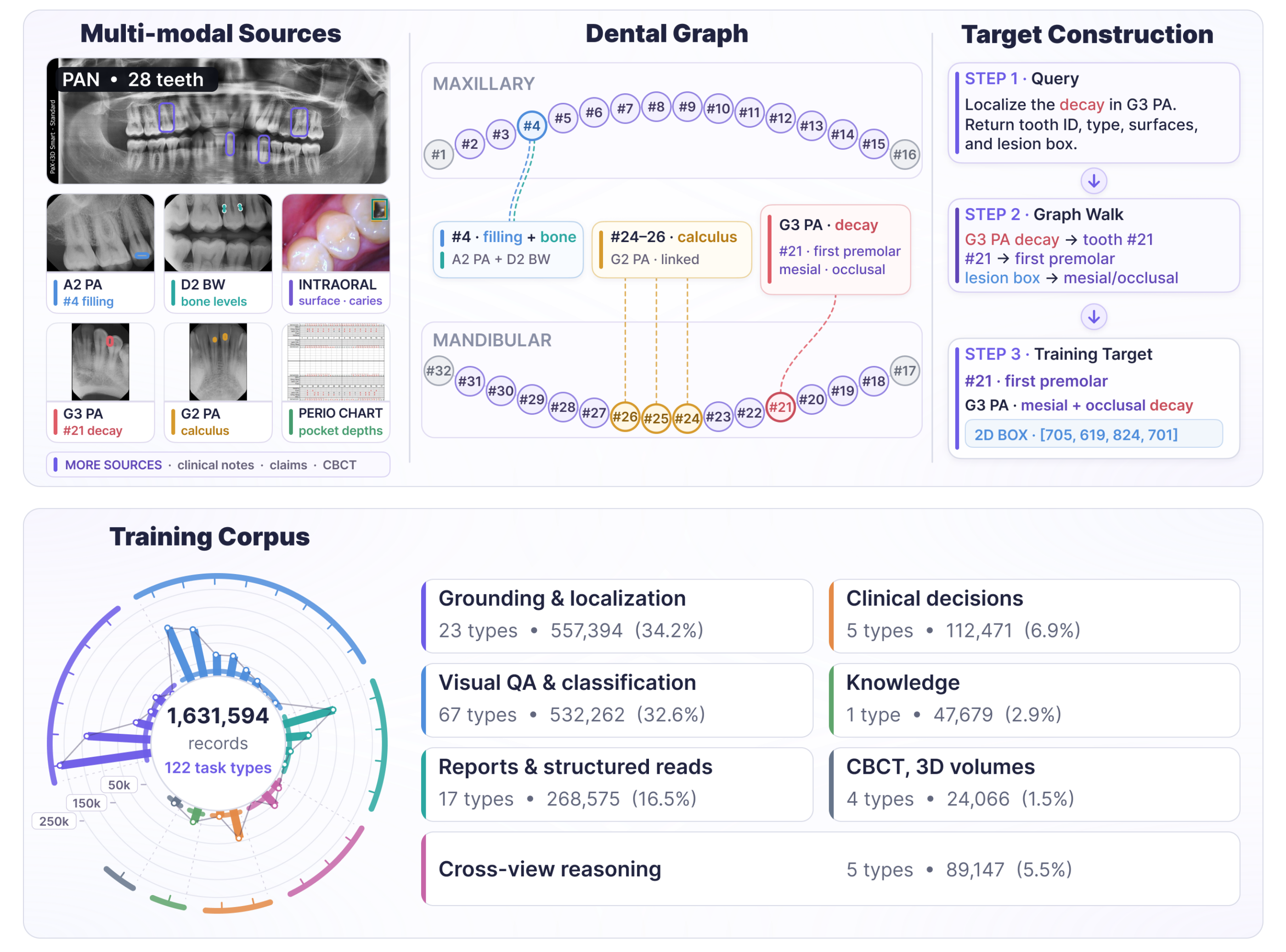}
  \caption{\textbf{Multi-modal sources and \graphname construction.}
  Sources including radiographs, intraoral photographs, and periodontal
  charts from the same examination are linked by tooth in the \graphname;
  the selected subgraph forms the grounded target. A typical radiographic set
  contains an 18-image full-mouth series and one panoramic image, and additionally
  it can contain intraoral photographs, CBCT, charts and notes.}
  \label{fig:graph}
\end{figure}

Each task type defines a graph query, a prompt generator, and a target schema (\cref{fig:graph}).
The graph query first selects the relevant teeth, findings, relations, and
geometry, after which the prompt generator samples the wording. Short targets,
including localization, counting, tooth identification, and multiple-choice
answers, are generated deterministically. Every coordinate is copied from the
geometry returned by the query, so the named tooth or finding and its spatial
reference come from the same source annotation. We then use Gemini 3.5 Flash-Lite to
diversify the language styles of the reasoning traces from the queried
facts~\citep{gemini35flash2026}. Its instructions prohibit new findings,
restrict clinical terminology, and require coordinates to be kept exactly as provided.
For most tasks, the teacher receives only the structured facts and does not
receive the source image.
Using the \graphname, we turn existing annotations into verifiable reasoning
supervision at scale, without requiring expensive human annotations. For tasks
involving several images, the graph query
follows the identity links between appearances of the same tooth. Across the 2D and text dataset,
\ncotshare of records contain a supported reasoning trace. Further details are
provided in \cref{sec:app:pipeline,alg:walk}.
The 2D and text dataset contains \ncorpus records across 118 task types,
and four CBCT task types contribute another 24,066 records. The
complete training set therefore contains \ncorpusfull records across \nchannels task
types (\cref{tab:data}). All data splits used for supervised training, DC-RL, validation, and
internal evaluation are patient-disjoint.
This study was approved by Advarra IRB. All data were
de-identified prior to analysis in accordance with institutional and applicable
privacy regulations. For privacy and licensing reasons, the training corpus cannot
be released.

\ours fully fine-tunes \nbase~\citep{gemma4_2026}. Supervised
training runs for one epoch on eight H200 GPUs
(\cref{sec:app:training}). Direct CBCT volumes use a
separate 3D encoder that passes semantic slot tokens and a coarse spatial grid
to the language model; its design and evaluation are described in
\cref{sec:app:cbct}.

\subsection{Dental Consistency Reinforcement Learning (DC-RL)}
\label{sec:method:rl}

Supervised fine-tuning teaches the model to produce clinical answers together
with spatial references. We then apply DC-RL. All reward components are deterministic and
are computed based on the information from the \graphname. For a prediction $\hat y$, the reward is
\begin{equation}
  r(\hat y) =
  c(\hat y)\left(
  1 + \lambda_g g(\hat y)
  + \lambda_e e(\hat y)
  + \mu f(\hat y)
  \right),
  \label{eq:reward}
\end{equation}
where $c$ measures task-specific correctness, $g$ combines agreement with
available reference geometry and tooth-layout consistency, $e$ matches complete
graph-trace patterns, including source-image IDs for image-bound claims,
and $f$ checks
the required answer format. We use $\lambda_g=0.35$, $\lambda_e=0.15$, and
$\mu=0.05$.
The definition of $c$ follows the target schema. Since $c$ multiplies the complete reward, a
completion with $c=0$ receives no reward for plausible geometry or fluent
reasoning. The grounding term
$g$ compares predicted regions with the references stored for the structures
they describe.
Within $g$, a spatial-consistency score $s$ examines the relationships among
predicted tooth regions: anatomical order, inter-tooth spacing, separation of
the maxillary and mandibular arches, and reuse of one box for several teeth.
These relative checks complement absolute overlap and provide a signal
when reference regions are unavailable. Detailed definitions and
boundary cases, the DC-RL training setup, and the matched control that removes
the spatial-consistency contribution are given in
\cref{sec:app:training,sec:app:rl}.

\subsection{\bench}
\label{sec:method:bench}

\bench extends dental VLM evaluation beyond isolated images by including
case-level tasks that require evidence to be combined across inputs from the
same dental examination. It has nine task families from 29
source task types.
Because the family metrics measure different quantities, we
report each family separately and use a question-weighted Overall composite only as a
summary of task coverage. The benchmark contains 3,000 examples:
825 single-image, 1,040 multi-image, and 1,135 multi-modal examples over
5,314 unique images. Its composition and
scoring rules are summarized in \cref{tab:bench}.

\begin{table}[!tb]
 \centering
 \caption{\textbf{Results on MMOral-OPG-Bench.}
The closed-ended split contains 491 questions; Avg. is accuracy over all of them,
and a question can count toward several dimensions.
The open split reports the mean LLM-judge score as a percentage
(\cref{sec:app:eval}). Overall averages the Closed and Open aggregate
scores. Proprietary-model split aggregates average three API runs
(\cref{tab:api-repeatability}).
$\dagger$ marks closed scores reported by the MMOral
authors~\citep{mmoral2025}; other filled cells use our evaluations.
Bold and underline indicate the best and second-best values
in each metric column.}
 \label{tab:mmoral}
 \normalsize
 \renewcommand{\arraystretch}{0.96}
 \setlength{\tabcolsep}{3pt}
 \begin{tabularx}{\linewidth}{L c *{8}{c}}
   \toprule
   & & \multicolumn{6}{c}{Closed split (\%)} & Open split & \\
   \cmidrule(lr){3-8}\cmidrule(lr){9-9}
   Model & Params & Teeth & Path. & Treat. & Bone & Sum. & Avg. & Avg. & \textbf{Overall} \\
   \midrule
   \nbase{} base                         & 26B & 43.1 & 45.3 & 60.6 & 55.8 & 64.5 & 46.4 & 61.3 & 53.9 \\
   \hlrow\textbf{\ours{}}               & 26B & \best{71.0} & \best{66.2} & \nd{73.2} & \best{76.7} & \nd{67.7} & \best{71.5} & \best{75.1} & \best{73.3} \\
   \midrule
   \multicolumn{10}{p{\dimexpr\linewidth-2\tabcolsep\relax}}{\emph{Medical and dental vision-language models}~\citep{llavamed2023,medvlmr1_2025,medgemma15_4bit2026,healthgpt2025,mmoral2025}} \\
   LLaVA-Med       & 7B  & 9.0 & 8.8 & 13.4 & 14.7 & 12.9 & 10.8 & 52.3 & 31.6 \\
   MedVLM-R1      & 2B  & 31.5 & 30.4 & 40.8 & 55.8 & 41.9 & 38.1 & 42.3 & 40.2 \\
   MedGemma 1.5-4B & 4B & 28.7 & 16.9 & 34.5 & 58.1 & 38.7 & 35.4 & 45.2 & 40.3 \\
   HealthGPT-XL32 & 32B & 37.2 & 41.2 & 39.4 & 61.2 & 64.5 & 43.0 & 46.7 & 44.9 \\
   OralGPT$^\dagger$           & 7B  & 43.2 & 41.0 & 43.1 & 63.6 & 37.5 & 46.2$^\dagger$ & - & - \\
   \midrule
   \multicolumn{10}{p{\dimexpr\linewidth-2\tabcolsep\relax}}{\emph{General open models}~\citep{qwen36_35ba3b2026,internvl35_30ba3b2025,museglimmer30b2026}} \\
   Qwen3.6-35B-A3B & 35B & 39.7 & 31.1 & 48.6 & 67.4 & 61.3 & 46.2 & 57.5 & 51.9 \\
   InternVL3.5-30B-A3B & 30B & 40.6 & 43.2 & 41.5 & 65.9 & 54.8 & 46.2 & 58.4 & 52.3 \\
   Muse Glimmer-30B & 30B & 42.5 & 42.6 & 60.6 & 59.7 & \best{74.2} & 47.3 & 50.1  & 48.7 \\
   \midrule
   \multicolumn{10}{p{\dimexpr\linewidth-2\tabcolsep\relax}}{\emph{Frontier proprietary models}~\citep{gpt56sol2026,gemini31pro2026,claudeopus5_2026}} \\
   GPT-5.6 Sol    & \na & \nd{60.0} & \nd{48.6} & \best{75.4} & 67.4 & 64.5 & \nd{61.3} & 60.9 & \nd{61.1} \\
   Gemini 3.1 Pro & \na & 53.5 & 43.2 & 71.8 & 67.4 & 54.8 & 56.6 & \nd{63.6} & 60.1 \\
   Claude Opus 5  & \na & 49.9 & 48.0 & 71.1 & \nd{69.8} & 61.3 & 55.0 & 59.3 & 57.1 \\
   \bottomrule
 \end{tabularx}
\end{table}

\begin{table}[!tb]
  \centering
  \caption{\textbf{Results on \bench.}
Scores on the 3,000-example benchmark use the task-specific
metrics in \cref{sec:app:benchcomp}, scaled to 0--100. S, MI, and MM denote
single-image, multi-image, and multi-modal subsets. Family and input-subset
scores average the questions in each group; MI and MM cover all 1,040 and
1,135 questions. Overall averages all 3,000 questions, including cross-input
reasoning, rather than averaging the displayed columns.
Bold and underline indicate the best and second-best values
in each metric column.}
  \label{tab:devbench}
  \small
  \renewcommand{\arraystretch}{1.0}
  \setlength{\tabcolsep}{2.45pt}
  \begin{tabularx}{\linewidth}{L *{12}{c}}
    \toprule
    Model & Ground & Ident. & Numb. & QA & Count & Bone & Report & Mod. & S & MI & MM & \textbf{Overall} \\
    \midrule
    \nbase{} base & 7.0 & 6.8 & 32.1 & 24.1 & 15.8 & 18.8 & 21.1 & 73.2 & 23.6 & 17.6 & 15.9 & 18.6 \\
    \hlrow\textbf{\ours} & \best{79.3} & \best{83.1} & \best{89.5} & \best{55.4} & \best{62.5} & \best{44.8} & \best{53.0} & \nd{88.4} & \best{76.4} & \best{73.6} & \best{71.4} & \best{73.5} \\
    \midrule
    \multicolumn{13}{l}{\emph{Medical and dental vision-language models}} \\
    LLaVA-Med & 7.2 & 0.2 & 9.7 & 12.9 & 5.5 & 6.0 & 20.4 & 21.1 & 13.0 & 6.8 & 6.0 & 8.2 \\
    MedVLM-R1 & 4.4 & 1.7 & 9.9 & 14.6 & 0.2 & 5.6 & 8.7 & 13.7 & 11.1 & 4.7 & 3.9 & 6.2 \\
    MedGemma 1.5-4B & 8.1 & 1.4 & 34.4 & 19.3 & 7.9 & 21.2 & 24.3 & 55.8 & 23.7 & 13.8 & 11.8 & 15.8 \\
    HealthGPT-XL32 & 7.4 & 1.7 & 16.8 & 27.5 & 15.3 & 22.4 & 12.0 & 46.8 & 21.1 & 11.9 & 10.3 & 13.8 \\
    \midrule
    \multicolumn{13}{l}{\emph{General open models}} \\
    Qwen3.6-35B-A3B & 5.6 & 13.8 & 29.1 & 16.1 & 13.3 & 18.0 & 22.4 & 63.2 & 25.8 & 14.6 & 13.6 & 17.3 \\
    InternVL3.5-30B-A3B & 5.9 & 1.2 & 30.0 & 7.9 & 11.6 & 14.0 & 18.5 & 61.6 & 18.7 & 11.9 & 10.2 & 13.1 \\
    Muse Glimmer-30B & 15.8 & \nd{46.0} & 52.2 & \nd{45.2} & 39.2 & 20.8 & 26.8 & 82.6 & 35.7 & \nd{38.6} & \nd{37.1} & \nd{37.2} \\
    \midrule
    \multicolumn{13}{l}{\emph{Frontier proprietary models}} \\
    GPT-5.6 Sol & \nd{16.0} & 21.4 & \nd{84.4} & 14.1 & 51.1 & \nd{32.4} & \nd{31.5} & \best{93.7} & \nd{38.8} & 36.4 & 33.6 & 36.0 \\
    Gemini 3.1 Pro & 8.8 & 2.5 & 55.3 & 3.4 & 16.1 & 14.8 & 29.2 & 75.8 & 27.2 & 16.8 & 14.3 & 18.7 \\
    Claude Opus 5 & 11.6 & 16.4 & 62.4 & 15.2 & \nd{55.1} & 25.6 & 28.6 & 83.7 & 33.9 & 27.6 & 25.4 & 28.5 \\
    \bottomrule
  \end{tabularx}
\end{table}

\begin{table}[!tb]
 \centering
 \caption{\textbf{Ablations.} The MMOral-OPG \emph{Avg.} is the
 mean of Closed and Open. For \bench, S, MI, MM, and Overall follow
 \cref{tab:devbench}. The rightmost Overall is the arithmetic mean of
 MMOral-OPG Avg. and \bench Overall.
 Best and second-best values in each metric column within the 26B block
 are bolded and underlined.}
 \label{tab:ablation}
 \small
 \renewcommand{\arraystretch}{1.0}
 \setlength{\tabcolsep}{2.75pt}
 \begin{tabularx}{\linewidth}{L L *{8}{c}}
   \toprule
   & & \multicolumn{3}{c}{MMOral-OPG} & \multicolumn{4}{c}{\bench} & \\
   \cmidrule(lr){3-5}\cmidrule(lr){6-9}
   Variant & What changes & Closed & Open & Avg. & S & MI & MM & Overall & \textbf{Overall} \\
   \midrule
   \multicolumn{10}{l}{\emph{Our backbone (\nbase)}} \\
   Base & no post-training & 46.4 & 61.3 & 53.9 & 23.6 & 17.6 & 15.9 & 18.6 & 36.2 \\
   \multicolumn{2}{l}{\hspace{0.3em}+ SFT, no grounding/reasoning} & 53.2 & 60.6 & 56.9 & 43.2 & 29.4 & 28.4 & 32.8 & 44.8 \\
   \hspace{0.3em}+ SFT, no grounding & coordinates removed & 56.6 & 65.1 & 60.9 & 49.3 & 36.8 & 34.8 & 39.5 & 50.2 \\
   \hspace{0.3em}+ SFT, no reasoning & answer-only targets & 60.7 & 61.9 & 61.3 & 62.0 & 48.1 & 45.9 & 51.1 & 56.2 \\
   \hlrow\hspace{0.3em}+ SFT (full) & full data in \cref{tab:data} & 65.4 & 72.2 & 68.8 & 70.4 & 62.3 & 61.0 & 64.0 & 66.4 \\
   Correctness-only RL & $c$ only & 67.6 & 72.4 & 70.0 & 72.8 & 64.3 & 63.2 & 66.2 & 68.1 \\
   \hspace{0.3em}+ DC-RL, no $g$ & no grounding reward & 68.4 & \nd{73.4} & 70.9 & 68.6 & 70.0 & 68.4 & 69.0 & 69.9 \\
   \hspace{0.3em}+ DC-RL, no $e$ & no graph-trace evidence & 68.0 & 72.7 & 70.4 & 74.7 & 66.6 & 63.9 & 67.8 & 69.1 \\
   \hspace{0.3em}+ DC-RL, no $s$ & no spatial consistency & 67.0 & 71.9 & 69.5 & 75.2 & 63.0 & 61.8 & 65.9 & 67.7 \\
   \hspace{0.3em}+ DC-RL, no $f$ & no format reward & \nd{71.1} & 72.3 & \nd{71.7} & \nd{75.4} & \nd{70.8} & \nd{68.9} & \nd{71.3} & \nd{71.5} \\
   \hlrow\hspace{0.3em}+ DC-RL & full reward in \eqref{eq:reward} & \best{71.5} & \best{75.1} & \best{73.3} & \best{76.4} & \best{73.6} & \best{71.4} & \best{73.5} & \best{73.4} \\
   \midrule
   \multicolumn{10}{l}{\emph{OralGPT's backbone (Qwen2.5-VL-7B)}} \\
   Base & no post-training & 31.2 & 37.5 & 34.3 & 20.3 & 10.8 & 10.3 & 13.2 & 23.8 \\
   \hspace{0.3em}+ SFT & same data and schedule & 59.9 & 60.3 & 60.1 & 60.4 & 49.8 & 48.2 & 52.1 & 56.1 \\
   \hspace{0.3em}+ DC-RL & same full reward & 62.1 & 63.9 & 63.0 & 62.8 & 53.1 & 50.9 & 54.9 & 59.0 \\
   \bottomrule
 \end{tabularx}
\end{table}

\section{Experiments}
\label{sec:exp}

\paragraph{Evaluation sets.}

MMOral-OPG-Bench contains a
491-question closed-ended split and an open-ended
split~\citep{mmoral2025}. Each item contains one panoramic radiograph. \bench
evaluates the nine task families defined in
\cref{sec:method:bench}.

\paragraph{Comparison models.}

The comparison set includes OralGPT~\citep{mmoral2025}, medical
vision-language models, and general-purpose open-weight vision-language
models. The proprietary frontier models are GPT-5.6
Sol~\citep{gpt56sol2026}, Gemini 3.1 Pro~\citep{gemini31pro2026}, and Claude
Opus 5~\citep{claudeopus5_2026}. We also evaluate Muse
Glimmer-30B~\citep{museglimmer30b2026} as a general-purpose open-weight
vision-language model.
The inference settings, the scoring rules, the statistical protocol, and the
ablation design are described in \cref{sec:app:setup}.

\section{Results and Discussion}
\label{sec:results}

\paragraph{MMOral-OPG-Bench.}
\label{sec:results:mmoral}

\ours reaches 71.5\% on the 491 closed questions. Unlike OralGPT, which was
trained on the MMOral instruction corpus, \ours was trained
\textbf{without any in-distribution images or question templates}, hence evaluating
the \emph{zero-shot} performance on their dataset distribution. The strongest
comparison model, GPT-5.6 Sol, averages $(61.30 \pm 1.43)\%$ over three
API runs, giving \ours a 10.2-point advantage.
On the open split, \ours obtains 75.1\% under the LLM-judge protocol. The strongest
comparison model, Gemini 3.1 Pro, averages $(63.60 \pm 3.55)\%$, leaving an
11.5-point gap; GPT-5.6 Sol averages $(60.90 \pm 3.29)\%$, while LLaVA-Med
scores 52.3\%. This
judge-based metric does not reproduce the closed-split ordering.
\ours ranks first under all three judge models
(\cref{tab:judge-sensitivity}).
Averaging the closed and open scores, \ours reaches 73.3\% Overall, 12.2
points above the strongest comparison model's 61.1\%. Per-dimension scores are
reported in \cref{sec:app:results:mmoral}.
These results show that case-level grounded training transfers to
external question answering.
External transfer is also observed on COde~\citep{lv2026code}, where \ours reaches
76.63\% accuracy without COde fine-tuning, compared with 65.14\%
for the strongest other zero-shot model (\cref{tab:code}).

\paragraph{\bench.}
\label{sec:results:bench}

\begin{figure}[!htb]
  \centering
  \includegraphics[width=\linewidth]{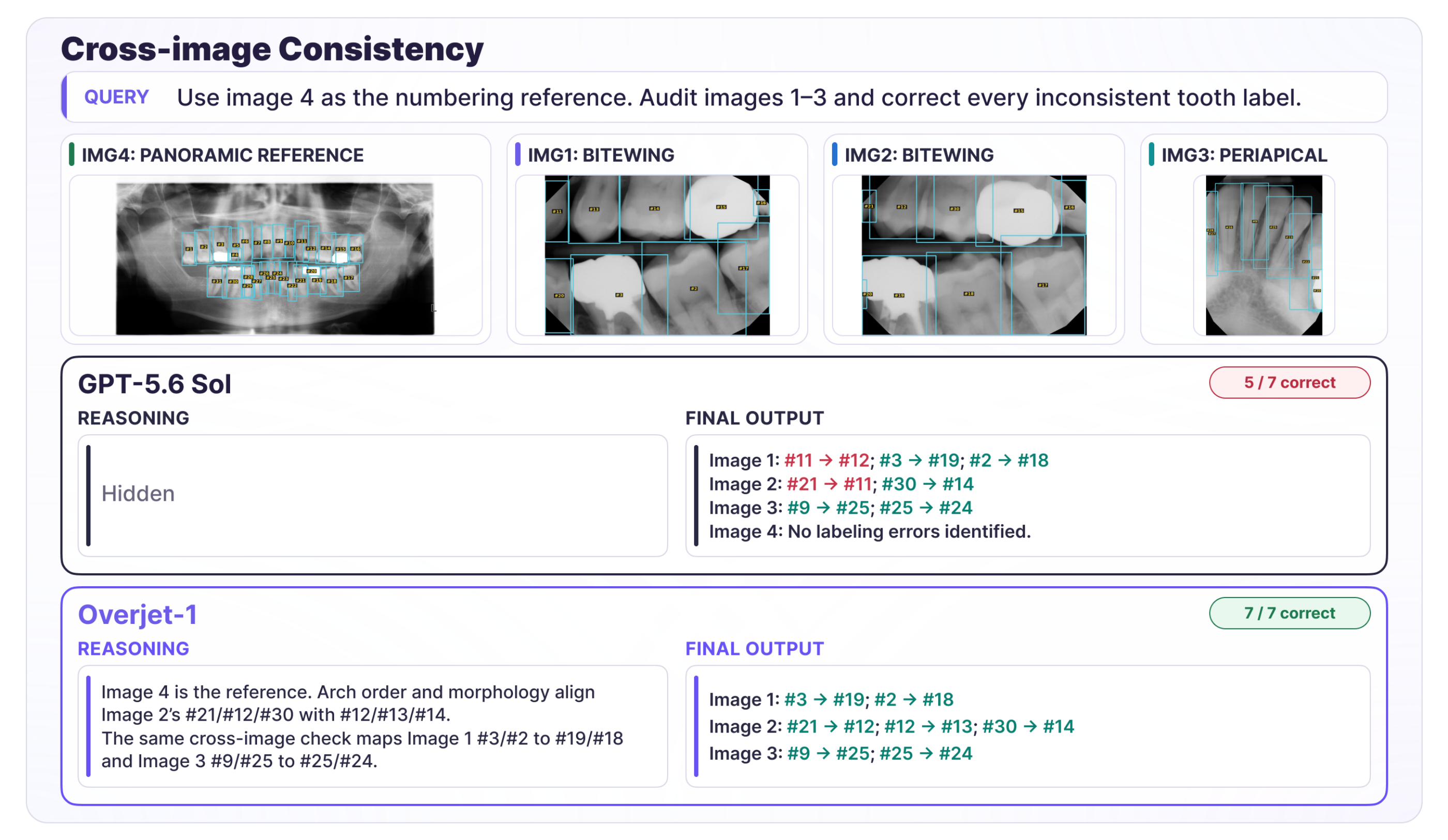}
  \caption{\textbf{Cross-view tooth-number consistency comparison with GPT-5.6
  Sol and \ours.} Image 4 is the panoramic numbering
  reference. Each model audits two bitewing views and one periapical view.
  GPT-5.6 Sol returns five of seven corrections and misses two errors. \ours returns
  all seven corrections consistently. GPT-5.6 Sol's reasoning is hidden.}
  \label{fig:cotcompare}
\end{figure}

\ours obtains an Overall score of 73.5 on \bench, exceeding the
strongest comparison model by 36.3 points
(\cref{tab:devbench}).
It also improves over its 26B base by 54.9 points, demonstrating the
contribution of our post-training pipeline.
On MI and MM tasks, \ours scores 73.6 and 71.4, respectively, exceeding
the strongest comparison model, Muse Glimmer-30B, by 35.0 and 34.3 points.
Across the 2,175 MI/MM questions, it scores 72.4, a 34.6-point lead.
Its single-image score is 76.4.
Joint supervision improves cross-input localization and identification
$F_1$ by 10.8 and 10.6 points over per-view supervision under DC-RL
(\cref{tab:joint-supervision}).
\ours remains top-ranked after retrying parsing failures
(\cref{tab:parsing-sensitivity}).
The qualitative comparison in \cref{fig:cotcompare} shows a cross-view
tooth-number consistency audit from the multi-image family.

\paragraph{Effect of DC-RL.}
\label{sec:results:rl}

As shown in \cref{tab:ablation}, all RL variants improve MMOral closed
accuracy and \bench Overall over full SFT. Full DC-RL improves \bench
Overall by 9.5 points, with gains of 6.0, 11.3, and 10.4 points on S, MI,
and MM, respectively.
Relative to full SFT, the no-spatial control changes MMOral closed, MMOral open,
and \bench Overall by $+1.6$, $-0.3$, and $+1.9$ points.
Adding spatial consistency contributes a further 4.5, 3.2, and 7.6 points.
Removing evidence reward $e$ lowers MI and MM scores by 7.0 and 7.5
points, respectively; correctness-only RL and the other component ablations
are also reported in \cref{tab:ablation}.
With evidence reward $e$, final wrong-tooth and wrong-view rates are
lower (\cref{tab:evidence-attribution}).
\bench Overall varies by at most 0.9 points from the default across
the tested reward-weight settings
(\cref{tab:reward-sensitivity,fig:reward-sensitivity}).

\begin{figure}[!htb]
  \centering
  \includegraphics[width=\linewidth]{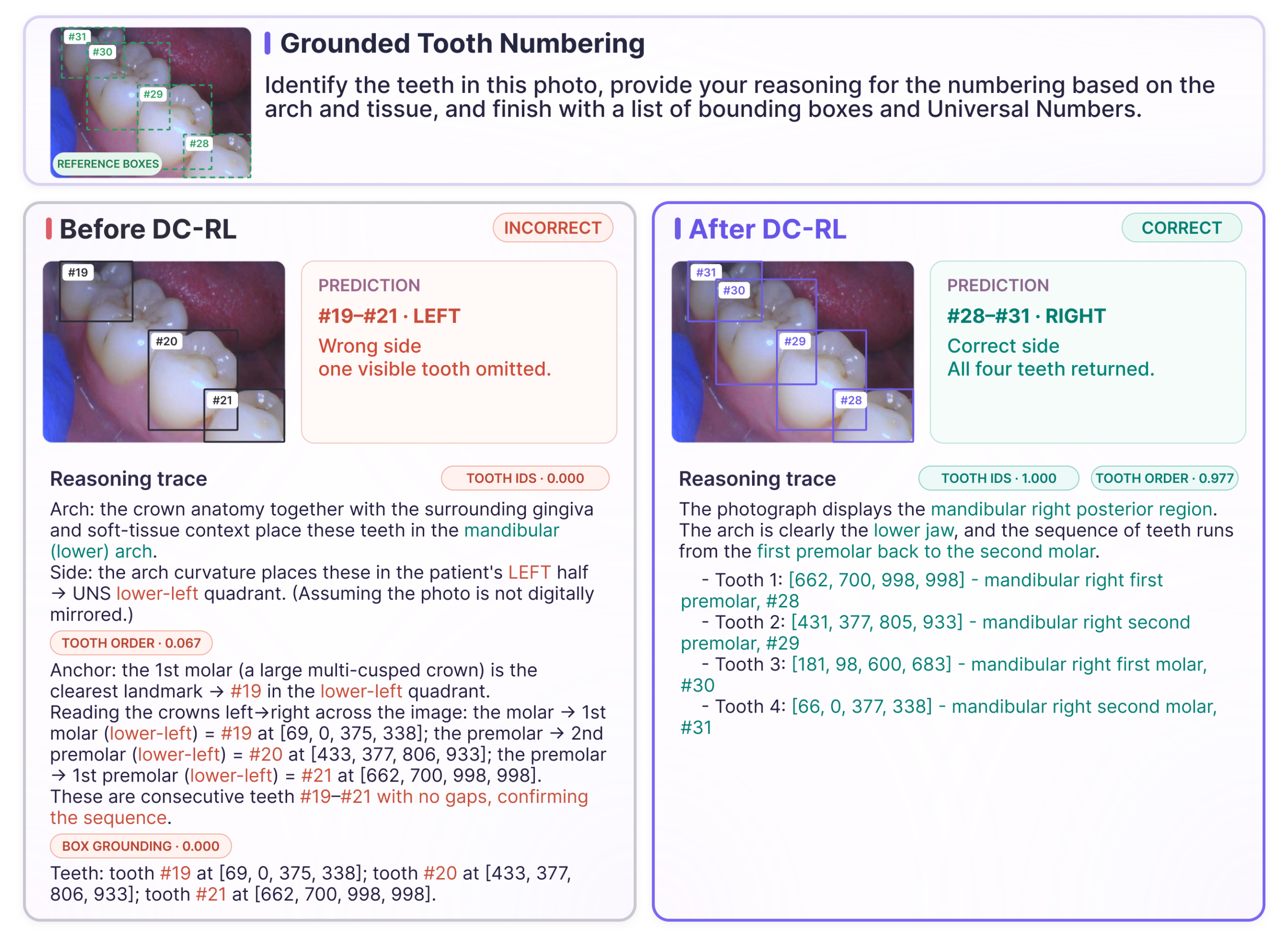}
  \caption{\textbf{Comparison of model output before and after DC-RL.}
  The supervised checkpoint assigns a mandibular-right view to the left
  quadrant, returns teeth \#19--\#21, and does not produce a final answer.
  After DC-RL, the saved final answer recovers the
  reference sequence \#28--\#31 with aligned boxes.}
  \label{fig:rl}
\end{figure}

\Cref{fig:rl} shows the two error types addressed by the reward. The SFT model
uses a coherent sequence from the wrong quadrant. Reference grounding detects
the absolute error, while arch order alone would not. Full DC-RL recovers both the
correct sequence and its supporting regions.

\paragraph{Whole-case multi-modal reasoning.}
\label{sec:results:whole-case}

\begin{figure}[!htb]
  \centering
  \includegraphics[width=\linewidth]{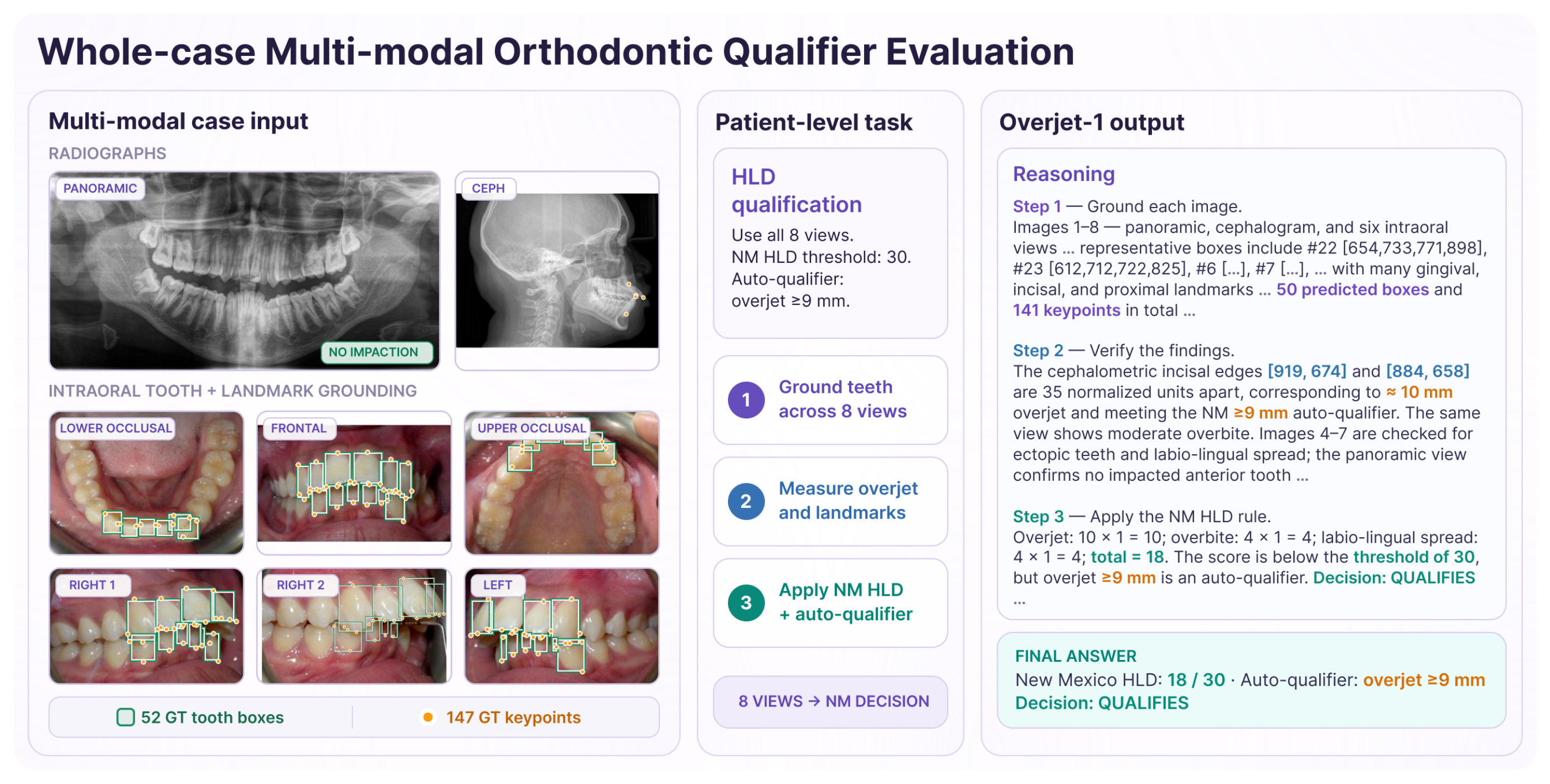}
  \caption{\textbf{Whole-case multi-modal orthodontic decision.} Eight views
  from one patient are interpreted jointly. The model uses the grounded evidence to
  apply the criteria and predict the decision.}
  \label{fig:whole-case}
\end{figure}

\Cref{fig:whole-case} shows a multi-modal orthodontic task that combines a
panoramic radiograph, a lateral cephalogram, and six intraoral photographs.
The grounded evidence links tooth identity across views, measures the
findings, and applies the New Mexico Handicapping Labio-lingual Deviation (HLD)
criteria to return the score and
decision.
On the 200-case orthodontic evaluation, qualification $F_1$
drops from 88.9 to 24.3 when photographs are shuffled across patients
(\cref{tab:crossmodal}). This shows the importance of
correctly matching patient inputs across modalities.

\paragraph{Ablations.}
\label{sec:exp:abl}

Full SFT reaches an \bench Overall score of 64.0, compared with
39.5 without grounding and 51.1 without reasoning.
Full DC-RL improves Overall over the no-spatial control by
7.6 points. This matched comparison supports an additional
contribution from spatial consistency. Per-metric changes are reported in
\cref{sec:app:results:ablation}.
The same ordering holds for Qwen2.5-VL-7B~\citep{qwen25vl2025}: its \bench
Overall score rises from 13.2 to 52.1 after SFT and to
54.9 after DC-RL,
providing evidence that the training gains can extend to other backbones.

\FloatBarrier
\begin{samepage}
\section{Conclusion}
\label{sec:conclusion}

We introduced \ours, a generalist dental vision-language model for
multi-image and multi-modal case interpretation. Its 1,631,594 training records
span 122 task types and are organized through the \graphname, which connects
tooth segmentations, clinical findings, measurements, and geometry within each
case. This representation supports grounded training targets,
annotation-derived reasoning traces, and a DC-RL reward that
evaluates answer correctness and localization without relying on a learned
judge. \ours achieves 71.5\% on the MMOral-OPG closed-ended split,
75.1\% on the open-ended split, and 73.5\% on \bench,
exceeding the strongest comparison models by 10.2, 11.5, and
36.3 points, respectively. Ablations show
that grounding and supported reasoning traces both improve supervised
training, that DC-RL provides a further gain, and that
spatial consistency adds another 7.6-point improvement on
\bench. The same training recipe also improves Qwen2.5-VL-7B,
indicating that the gains are not specific to the larger backbone. Overall,
\ours brings multi-modal and multi-image question answering, report generation, localization, and
reasoning into one model while keeping its predictions linked to grounded
evidence. Limitations are discussed in \cref{sec:exp:lim}.

\end{samepage}

\bibliographystyle{references}
\bibliography{bibs/main}

@inproceedings{mmoral2025,
  title={Towards Better Dental {AI}: A Multimodal Benchmark and Instruction Dataset for Panoramic {X}-ray Analysis},
  author={Hao, Jing and Fan, Yuxuan and Sun, Yanpeng and Guo, Kaixin and Lin, Lizhuo and Yang, Jinrong and Ai, Qi Yong H. and Wong, Lun M. and Tang, Hao and Hung, Kuo Feng},
  booktitle={Advances in Neural Information Processing Systems (NeurIPS) Datasets and Benchmarks Track},
  year={2025}
}

@article{shikra2023,
  title={Shikra: Unleashing Multimodal {LLM}'s Referential Dialogue Magic},
  author={Chen, Keqin and Zhang, Zhao and Zeng, Weili and Zhang, Richong and Zhu, Feng and Zhao, Rui},
  journal={arXiv preprint arXiv:2306.15195},
  year={2023}
}

@inproceedings{ferret2024,
  title={Ferret: Refer and Ground Anything Anywhere at Any Granularity},
  author={You, Haoxuan and Zhang, Haotian and Gan, Zhe and Du, Xianzhi and Zhang, Bowen and Wang, Zirui and Cao, Liangliang and Chang, Shih-Fu and Yang, Yinfei},
  booktitle={International Conference on Learning Representations (ICLR)},
  year={2024}
}

@article{medpalmm2024,
  title={Towards Generalist Biomedical {AI}},
  author={Tu, Tao and Azizi, Shekoofeh and Driess, Danny and Schaekermann, Mike and Amin, Mohamed and Chang, Pi-Chuan and Carroll, Andrew and Lau, Charles and Tanno, Ryutaro and Ktena, Ira and others},
  journal={NEJM AI},
  volume={1},
  number={3},
  year={2024}
}

@inproceedings{kosmos2_2023,
  title={Grounding Multimodal Large Language Models to the World},
  author={Peng, Zhiliang and Wang, Wenhui and Dong, Li and Hao, Yaru and Huang, Shaohan and Ma, Shuming and Ye, Qixiang and Wei, Furu},
  booktitle={International Conference on Learning Representations (ICLR)},
  year={2024},
  url={https://proceedings.iclr.cc/paper_files/paper/2024/hash/e112a4671e8779aa9f640a0e3f81bd26-Abstract-Conference.html}
}

@inproceedings{llavamed2023,
  title={{LLaVA-Med}: Training a Large Language-and-Vision Assistant for Biomedicine in One Day},
  author={Li, Chunyuan and Wong, Cliff and Zhang, Sheng and Usuyama, Naoto and Liu, Haotian and Yang, Jianwei and Naumann, Tristan and Poon, Hoifung and Gao, Jianfeng},
  booktitle={Advances in Neural Information Processing Systems (NeurIPS) Datasets and Benchmarks Track},
  year={2023}
}

@inproceedings{medflamingo2023,
  title={{Med-Flamingo}: A Multimodal Medical Few-shot Learner},
  author={Moor, Michael and Huang, Qian and Wu, Shirley and Yasunaga, Michihiro and Dalmia, Yash and Leskovec, Jure and Zakka, Cyril and Reis, Eduardo Pontes and Rajpurkar, Pranav},
  booktitle={Proceedings of the 3rd Machine Learning for Health Symposium},
  series={Proceedings of Machine Learning Research},
  volume={225},
  pages={353--367},
  publisher={PMLR},
  year={2023},
  url={https://proceedings.mlr.press/v225/moor23a.html}
}

@article{dentex2023,
  title={{DENTEX}: Dental Enumeration and Tooth Pathosis Detection Benchmark for Panoramic {X}-ray},
  author={Hamamci, Ibrahim Ethem and
          Er, Sezgin and
          Durugol, Omer Faruk and
          Cakmak, Gulsade Rabia and
          de la Rosa, Ezequiel and
          Simsar, Enis and
          Yuksel, Atif Emre and
          Gultekin, Sadullah and
          Ozdemir, Serife Damla and
          Yang, Kaiyuan and
          others},
  journal={arXiv preprint arXiv:2305.19112},
  year={2023},
  note={Revised challenge report, 2025}
}

@inproceedings{healthgpt2025,
  title={{HealthGPT}: A Medical Large Vision-Language Model for Unifying Comprehension and Generation via Heterogeneous Knowledge Adaptation},
  author={Lin, Tianwei and
          Zhang, Wenqiao and
          Li, Sijing and
          Yuan, Yuqian and
          Yu, Binhe and
          Li, Haoyuan and
          He, Wanggui and
          Jiang, Hao and
          Li, Mengze and
          Song, Xiaohui and
          Tang, Siliang and
          Xiao, Jun and
          Lin, Hui and
          Zhuang, Yueting and
          Ooi, Beng Chin},
  booktitle={International Conference on Machine Learning (ICML)},
  year={2025},
  note={arXiv:2502.09838}
}

@inproceedings{ufba2018,
  title={Deep Instance Segmentation of Teeth in Panoramic {X}-Ray Images},
  author={Jader, Gil and Fontineli, Jefferson and Ruiz, Marco and Abdalla, Kalyf and Pithon, Matheus and Oliveira, Luciano},
  booktitle={SIBGRAPI Conference on Graphics, Patterns and Images},
  year={2018}
}

@inproceedings{convnext2022,
  title={A {ConvNet} for the 2020s},
  author={Liu, Zhuang and Mao, Hanzi and Wu, Chao-Yuan and Feichtenhofer, Christoph and Darrell, Trevor and Xie, Saining},
  booktitle={IEEE/CVF Conference on Computer Vision and Pattern Recognition (CVPR)},
  year={2022}
}

@inproceedings{groma2024,
  title={{Groma}: Localized Visual Tokenization for Grounding Multimodal Large Language Models},
  author={Ma, Chuofan and Jiang, Yi and Wu, Jiannan and Yuan, Zehuan and Qi, Xiaojuan},
  booktitle={European Conference on Computer Vision (ECCV)},
  year={2024}
}

@inproceedings{glamm2024,
  title={{GLaMM}: Pixel Grounding Large Multimodal Model},
  author={Rasheed, Hanoona and Maaz, Muhammad and Shaji, Sahal and Shaker, Abdelrahman and Khan, Salman and Cholakkal, Hisham and Anwer, Rao Muhammad and Xing, Eric and Yang, Ming-Hsuan and Khan, Fahad Shahbaz},
  booktitle={IEEE/CVF Conference on Computer Vision and Pattern Recognition (CVPR)},
  year={2024}
}

@article{maira2_2024,
  title={{MAIRA-2}: Grounded Radiology Report Generation},
  author={Bannur, Shruthi and
          Bouzid, Kenza and
          Castro, Daniel C. and
          Schwaighofer, Anton and
          Thieme, Anja and
          Bond-Taylor, Sam and
          Ilse, Maximilian and
          Perez-Garcia, Fernando and
          Salvatelli, Valentina and
          Sharma, Harshita and
          others},
  journal={arXiv preprint arXiv:2406.04449},
  year={2024}
}

@article{medrg2024,
  title={Uncertainty-aware Medical Diagnostic Phrase Identification and Grounding},
  author={Zou, Ke and Bai, Yang and Liu, Bo and Chen, Yidi and Chen, Zhihao and Zhou, Yang and Yuan, Xuedong and Wang, Meng and Shen, Xiaojing and Cao, Xiaochun and Tham, Yih Chung and Fu, Huazhu},
  journal={IEEE Transactions on Pattern Analysis and Machine Intelligence},
  volume={47},
  number={12},
  pages={11315--11329},
  year={2025},
  doi={10.1109/TPAMI.2025.3596878}
}

@misc{visualprimitives2026,
  title={Thinking with Visual Primitives},
  author={Lu, Ruijie and
          Ma, Yiyang and
          Chen, Xiaokang and
          Luo, Lingxiao and
          Wu, Zhiyu and
          Pan, Zizheng and
          Liu, Xingchao and
          Lin, Yutong and
          Li, Hao and
          Liu, Wen and
          others},
  month={April},
  year={2026},
  howpublished={Technical report, DeepSeek-AI},
  url={https://huggingface.co/datasets/NodeLinker/deepseek-ai-Thinking-with-Visual-Primitives-deleted-repo},
  note={Released 30 April 2026 and later withdrawn from the official GitHub repository;
        mirror accessed 18 September 2026}
}

@misc{gemini35flash2026,
  title={{Gemini 3.5 Flash-Lite}: Model Card},
  author={{Google DeepMind}},
  year={2026},
  howpublished={\url{https://deepmind.google/models/model-cards/gemini-3-5-flash-lite/}},
  note={Model card published 21 July 2026. Used through the Vertex AI API,
        model identifier \texttt{gemini-3.5-flash-lite}}
}

@misc{gemini31pro2026,
  title={{Gemini 3.1 Pro}: Model Card},
  author={{Google DeepMind}},
  year={2026},
  howpublished={\url{https://deepmind.google/models/model-cards/gemini-3-1-pro/}},
  note={Model card published 19 February 2026. Baseline run zero-shot through
        the API using \texttt{gemini-3.1-pro-preview}}
}

@misc{gpt56sol2026,
  title={{GPT-5.6} System Card},
  author={{OpenAI}},
  year={2026},
  howpublished={\url{https://deploymentsafety.openai.com/gpt-5-6}},
  note={System card published 9 July 2026. Baseline run zero-shot through the
        API using \texttt{gpt-5.6-sol}}
}

@misc{claudeopus5_2026,
  title={Claude {Opus} 5 System Card},
  author={{Anthropic}},
  year={2026},
  howpublished={\url{https://www.anthropic.com/claude-opus-5-system-card}},
  note={System card published 24 July 2026. Baseline run zero-shot through the
        API using \texttt{claude-opus-5}; accessed 11 August 2026}
}

@inproceedings{oralgptomni2025,
  title     = {{OralGPT-Omni}: A Versatile Dental Multimodal Large Language Model},
  author    = {Hao, Jing and Liang, Yuci and Lin, Lizhuo and Fan, Yuxuan and Zhou, Wenkai and
               Guo, Kaixin and Ye, Zanting and Sun, Yanpeng and Zhang, Xinyu and Yang, Yanqi and
               Li, Qiankun and Tang, Hao and Tsoi, James Kit-Hon and Shen, Linlin and Hung, Kuo Feng},
  booktitle = {IEEE/CVF Conference on Computer Vision and Pattern Recognition (CVPR)},
  year      = {2026},
  note      = {arXiv:2511.22055}
}

@inproceedings{oralgptplus2026,
  title     = {{OralGPT-Plus}: Learning to Use Visual Tools via Reinforcement Learning
               for Panoramic {X}-ray Analysis},
  author    = {Fan, Yuxuan and Hao, Jing and Chen, Hong and Bao, Jiahao and Shao, Yihua and
               Liang, Yuci and Hung, Kuo Feng and Tang, Hao},
  booktitle = {IEEE/CVF Conference on Computer Vision and Pattern Recognition (CVPR)},
  year      = {2026},
  note      = {arXiv:2603.06366}
}

@article{oralbbnet2024,
  title   = {{OralBBNet}: Spatially Guided Dental Segmentation of Panoramic {X}-Rays with Bounding Box Priors},
  author  = {Budagam, Devichand and Imanbayev, Azamat Zhanatuly and Akhmetov, Iskander Rafailovich and
             Sinitca, Aleksandr and Antonov, Sergey and Kaplun, Dmitrii},
  journal = {arXiv preprint arXiv:2406.03747},
  year    = {2024},
  note    = {Code and the UFBA-425 dataset: \url{https://github.com/devichand579/Instance_seg_teeth}}
}

@article{medgemma15_4bit2026,
  title   = {{MedGemma 1.5} Technical Report},
  author  = {Sellergren, Andrew and Gao, Chufan and Mahvar, Fereshteh and
             Kohlberger, Timo and Jamil, Fayaz and Traverse, Madeleine and
             Tono, Alberto and Sadjad, Bashir and Yang, Lin and Lau, Charles
             and others},
  journal = {arXiv preprint arXiv:2604.05081},
  year    = {2026},
  note    = {Checkpoint: google/medgemma-1.5-4b-it;
             model card: \url{https://huggingface.co/google/medgemma-1.5-4b-it}},
  url     = {https://arxiv.org/abs/2604.05081}
}

@misc{qwen36_35ba3b2026,
  title        = {{Qwen3.6-35B-A3B}: Agentic Coding Power, Now Open to All},
  author       = {{Qwen Team}},
  month        = {April},
  year         = {2026},
  howpublished = {Official model card for the Qwen/Qwen3.6-35B-A3B checkpoint},
  note         = {35B parameters in total, 3B activated},
  url          = {https://huggingface.co/Qwen/Qwen3.6-35B-A3B}
}

@misc{museglimmer30b2026,
  title        = {{Muse Glimmer-30B} Model Card},
  author       = {{Meta Superintelligence Lab}},
  month        = {August},
  year         = {2026},
  howpublished = {Official model card for the meta-models/Muse-Glimmer-30B checkpoint},
  note         = {30-billion-parameter open-weight vision-language model with a dedicated perception encoder},
  url          = {https://huggingface.co/meta-models/Muse-Glimmer-30B}
}

@misc{gemma4_2026,
  title        = {{Gemma 4}: Model Card},
  author       = {{Google DeepMind}},
  year         = {2026},
  howpublished = {\url{https://ai.google.dev/gemma/docs/core/model_card_4}},
  note         = {Checkpoint google/gemma-4-26B-A4B-it,
                  \url{https://huggingface.co/google/gemma-4-26B-A4B-it}}
}

@inproceedings{medvlmr1_2025,
  title     = {{MedVLM-R1}: Incentivizing Medical Reasoning Capability of
               Vision-Language Models ({VLMs}) via Reinforcement Learning},
  author    = {Pan, Jiazhen and Liu, Che and Wu, Junde and Liu, Fenglin and
               Zhu, Jiayuan and Li, Hongwei Bran and Chen, Chen and
               Ouyang, Cheng and Rueckert, Daniel},
  booktitle = {Medical Image Computing and Computer Assisted Intervention (MICCAI)},
  year      = {2025},
  doi       = {10.1007/978-3-032-04981-0_32},
  note      = {arXiv:2502.19634. 2B parameters, 600 VQA training samples}
}

@article{internvl35_30ba3b2025,
  title   = {{InternVL3.5}: Advancing Open-Source Multimodal Models in
             Versatility, Reasoning, and Efficiency},
  author  = {Wang, Weiyun and Gao, Zhangwei and Gu, Lixin and Pu, Hengjun and
             Cui, Long and Wei, Xingguang and Liu, Zhaoyang and Jing, Linglin
             and Ye, Shenglong and Shao, Jie and others},
  journal = {arXiv preprint arXiv:2508.18265},
  year    = {2025},
  note    = {OpenGVLab/InternVL3\_5-30B-A3B checkpoint; 30.8B parameters in
             total, 3B activated},
  url     = {https://huggingface.co/OpenGVLab/InternVL3_5-30B-A3B}
}

@article{aae2015cbct,
  title   = {{AAE} and {AAOMR} Joint Position Statement: Use of Cone Beam
             Computed Tomography in Endodontics 2015 Update},
  author  = {Fayad, Mohamed I. and Nair, Madhu and Levin, Martin D. and Benavides, Erika and
             Rubinstein, Richard A. and Barghan, Sevin and Hirschberg, Craig S. and Ruprecht, Axel},
  journal = {Oral Surgery, Oral Medicine, Oral Pathology and Oral Radiology},
  volume  = {120},
  number  = {4},
  pages   = {508--512},
  year    = {2015},
  doi     = {10.1016/j.oooo.2015.07.033}
}

@article{herrera2025periodontal,
  title   = {Consensus Report of the 20th {European Workshop on Periodontology}:
             Contemporary and Emerging Technologies in Periodontal Diagnosis},
  author  = {Herrera, David and
             Tonetti, Maurizio S. and
             Chapple, Iain and
             Kebschull, Moritz and
             Papapanou, Panos N. and
             Sculean, Anton and
             Abusleme, Loreto and
             Aimetti, Mario and
             Belibasakis, Georgios and
             Blanco, Juan and
             others},
  journal = {Journal of Clinical Periodontology},
  volume  = {52},
  number  = {S29},
  pages   = {4--33},
  year    = {2025},
  doi     = {10.1111/jcpe.14152}
}

@article{yarlagadda2025development,
  title={Development and validation of an {AI}-enabled oral score using large-scale dental data},
  author={Yarlagadda, Sri Kalyan and Samavati, Navid and Ghorbanifarajzadeh, Mina and Levinta, Vlada and Sojoudi, Alireza and Inam, Wardah and Dolan, Teresa A},
  journal={Scientific Reports},
  volume={15},
  number={1},
  pages={20398},
  year={2025},
  doi={10.1038/s41598-025-07484-7}
}

@article{lv2026code,
  title={A Benchmark Multimodal Oro-Dental Dataset for Large Vision-Language Models},
  author={Lv, Haoxin and Haq, Ijazul and Du, Jin and Ma, Jiaxin and Zhu, Binnian and Dang, Xiaobing and Liang, Chaoan and Du, Ruxu and Zhang, Yingjie and Saqib, Muhammad},
  journal={Scientific Data},
  volume={13},
  pages={990},
  year={2026},
  doi={10.1038/s41597-026-07342-9}
}

@article{qwen25vl2025,
  title={{Qwen2.5-VL} Technical Report},
  author={Bai, Shuai and
          Chen, Keqin and
          Liu, Xuejing and
          Wang, Jialin and
          Ge, Wenbin and
          Song, Sibo and
          Dang, Kai and
          Wang, Peng and
          Wang, Shijie and
          Tang, Jun and
          others},
  journal={arXiv preprint arXiv:2502.13923},
  year={2025}
}

@article{dentvlm2026,
  title   = {A Multimodal Vision-Language Model for Comprehensive Dental Diagnosis and Enhanced Clinical Practice},
  author  = {Meng, Zijie and
             Hao, Jin and
             Dai, Xiwei and
             Feng, Yang and
             Liu, Jiaxiang and
             Feng, Bin and
             Wu, Huikai and
             Gai, Xiaotang and
             Zhu, Hengchuan and
             Hu, Tianxiang and
             others},
  journal = {Nature Communications},
  volume  = {17},
  pages   = {8933},
  year    = {2026},
  doi     = {10.1038/s41467-026-75718-x}
}

@article{orthoagent2026,
  title   = {{OrthoAgent}: A Knowledge-Enhanced Multi-Agent Framework for Multimodal Orthodontic
             Diagnosis and Treatment Planning},
  author  = {Hao, Jin and Dai, Xiwei and Meng, Zijie and Yuan, Botang and Jiao, Tong and Feng, Bin and
             Wu, Huikai and Feng, Yang and Jing, Dian and Zhao, Jun and Zhou, Joey Tianyi and
             Fang, Bing and Liu, Zuozhu and Xia, Lunguo},
  journal = {Dental Research},
  volume  = {1},
  number  = {3},
  pages   = {100039},
  year    = {2026},
  doi     = {10.1016/j.dtrs.2026.100039}
}

@article{dentagent2026,
  title   = {{DentAgent}: Evidence-Centric Multi-Agent Coordination for Multimodal Dental Reasoning},
  author  = {Meng, Zijie and Dai, Xiwei and Tang, Yixuan and Hao, Jin and Feng, Yang and Zhu, Fudong and
             Liu, Xiaoqiang and Cao, Shaosheng and Liu, Zuozhu},
  journal = {arXiv preprint arXiv:2608.18878},
  year    = {2026}
}

@misc{gemini37flash2026,
  title        = {{Gemini 3.7 Flash}: Model Card},
  author       = {{Google DeepMind}},
  year         = {2026},
  howpublished = {\url{https://deepmind.google/models/model-cards/gemini-3-7-flash/}},
  note         = {Model card published 13 August 2026. Used as the LLM judge for the
                  MMOral open-ended split}
}

@inproceedings{muirbench2025,
  title     = {{MuirBench}: A Comprehensive Benchmark for Robust Multi-image Understanding},
  author    = {Wang, Fei and
               Fu, Xingyu and
               Huang, James Y. and
               Li, Zekun and
               Liu, Qin and
               Liu, Xiaogeng and
               Ma, Mingyu Derek and
               Xu, Nan and
               Zhou, Wenxuan and
               Zhang, Kai and
               others},
  booktitle = {International Conference on Learning Representations (ICLR)},
  year      = {2025}
}

@inproceedings{mmiu2025,
  title     = {{MMIU}: Multimodal Multi-image Understanding for Evaluating Large Vision-Language Models},
  author    = {Meng, Fanqing and Wang, Jin and Li, Chuanhao and Lu, Quanfeng and
               Tian, Hao and Yang, Tianshuo and Liao, Jiaqi and Zhu, Xizhou and
               Dai, Jifeng and Qiao, Yu and Luo, Ping and Zhang, Kaipeng and Shao, Wenqi},
  booktitle = {International Conference on Learning Representations (ICLR)},
  year      = {2025}
}

@inproceedings{blink2024,
  title     = {{BLINK}: Multimodal Large Language Models Can See but Not Perceive},
  author    = {Fu, Xingyu and Hu, Yushi and Li, Bangzheng and Feng, Yu and
               Wang, Haoyu and Lin, Xudong and Roth, Dan and Smith, Noah A. and
               Ma, Wei-Chiu and Krishna, Ranjay},
  booktitle = {Computer Vision -- ECCV 2024},
  series    = {Lecture Notes in Computer Science},
  volume    = {15081},
  publisher = {Springer},
  year      = {2024},
  doi       = {10.1007/978-3-031-73337-6_9}
}

@article{mirb2024,
  title   = {Benchmarking Multi-Image Understanding in Vision and Language Models:
             Perception, Knowledge, Reasoning, and Multi-Hop Reasoning},
  author  = {Zhao, Bingchen and Zong, Yongshuo and Zhang, Letian and Hospedales, Timothy},
  journal = {arXiv preprint arXiv:2406.12742},
  year    = {2024}
}

@article{dentiask2026,
  title   = {{DentiAsk}: A {VQA} Benchmark for Multimodal Reasoning in
             Panoramic Dental Radiographs},
  author  = {Jha, Debesh and Dutta, Tapas Kumar and Paudel, Roshan and
             Susladkar, Onkar Kishor and Ghimire, Aashish and Dhakal, Anupam and
             Adhikari, Sabin and Yadav, Nand Kumar and Nayak, Deepak Ranjan and
             Pawar, Pravin and Chen, William C. W. and Reynolds, Glenda},
  journal = {arXiv preprint arXiv:2607.08790},
  year    = {2026}
}

@article{oralmllmbench2026,
  title   = {{OralMLLM-Bench}: Evaluating Cognitive Capabilities of Multimodal
             Large Language Models in Dental Practice},
  author  = {Wang, Rongyang and Zhou, Shuang and Wang, Jiashuo and
             Xie, Wenya and Che, Xiaoxia},
  journal = {arXiv preprint arXiv:2605.01333},
  year    = {2026}
}

@article{metadent2026,
  title     = {{MetaDent}: Labeling Clinical Images for Vision-Language Models in Dentistry},
  author    = {Li, Meng-Xun and Deng, Wen-Hui and Wu, Zhi-Xing and Jin, Chun-Xiao and
               Wu, Jia-Min and Han, Yue and Tsoi, James Kit Hon and Xia, Gui-Song and Huang, Cui},
  journal   = {Journal of Dental Research},
  publisher = {SAGE Publications},
  year      = {2026},
  doi       = {10.1177/00220345261424242}
}

@article{zhou2025dentalsurvey,
  title   = {Deep Learning in Dental Image Analysis: A Systematic Review of
             Datasets, Methodologies, and Emerging Challenges},
  author  = {Zhou, Zhenhuan and Zhu, Jingbo and Zhang, Yuchen and Guan, Xiaohang and
             Wang, Peng and Li, Tao},
  journal = {arXiv preprint arXiv:2510.20634},
  year    = {2025},
  url     = {https://arxiv.org/abs/2510.20634}
}

@article{singh2022dentalreview,
  title   = {Progress in Deep Learning-Based Dental and Maxillofacial Image
             Analysis: A Systematic Review},
  author  = {Singh, Nripendra Kumar and Raza, Khalid},
  journal = {Expert Systems with Applications},
  volume  = {199},
  pages   = {116968},
  year    = {2022},
  doi     = {10.1016/j.eswa.2022.116968}
}

@article{sivari2023dentalDL,
  title   = {Deep Learning in Diagnosis of Dental Anomalies and Diseases:
             A Systematic Review},
  author  = {Sivari, Esra and Senirkentli, G{\"u}ler Burcu and Bostanci, Erkan and
             Guzel, Mehmet Serdar and Acici, Koray and Asuroglu, Tunc},
  journal = {Diagnostics},
  volume  = {13},
  number  = {15},
  pages   = {2512},
  year    = {2023},
  doi     = {10.3390/diagnostics13152512}
}

@article{khattak2025dentalreview,
  title   = {Deep Learning Applications in Dental Image-Based Diagnostics:
             A Systematic Review},
  author  = {Khattak, Osama and Hashem, Ahmed Shawkat and Alqarni, Mohammed Saad and
             Almufarrij, Raha Ahmed Shamikh and Siddiqui, Amna Yusuf and Anis, Rabia and
             Ahmad, Shahzad and Fareed, Muhammad Amber and Alothmani, Osama Shujaa and
             Alkhershawy, Lama Habis Samah and Alabidin, Wesam Waleed Zain and
             Issrani, Rakhi and Agarwal, Anshoo},
  journal = {Healthcare},
  volume  = {13},
  number  = {12},
  pages   = {1466},
  year    = {2025},
  doi     = {10.3390/healthcare13121466}
}

@article{demir2024dentallesion,
  title   = {Comprehensive Insights into Artificial Intelligence for Dental
             Lesion Detection: A Systematic Review},
  author  = {Demir, Kubra and Sokmen, Ozlem and Karabey Aksakalli, Isil and
             Torenek-Agirman, Kubra},
  journal = {Diagnostics},
  volume  = {14},
  number  = {23},
  pages   = {2768},
  year    = {2024},
  doi     = {10.3390/diagnostics14232768}
}

@article{mohammadrahimi2022cariesreview,
  title   = {Deep learning for caries detection: A systematic review},
  author  = {Mohammad-Rahimi, Hossein and
             Motamedian, Saeed Reza and
             Rohban, Mohammad Hossein and
             Krois, Joachim and
             Uribe, Sergio E. and
             Mahmoudinia, Erfan and
             Rokhshad, Rata and
             Nadimi, Mohadeseh and
             Schwendicke, Falk},
  journal = {Journal of Dentistry},
  volume  = {122},
  pages   = {104115},
  year    = {2022},
  doi     = {10.1016/j.jdent.2022.104115}
}

@article{khubrani2025periodontalreview,
  title   = {Detection of periodontal bone loss and periodontitis from
             {2D} dental radiographs via machine learning and deep learning:
             systematic review employing {APPRAISE-AI} and meta-analysis},
  author  = {Khubrani, Yahia H. and
             Thomas, David and
             Slator, Paddy J. and
             White, Richard D. and
             Farnell, Damian J. J.},
  journal = {Dentomaxillofacial Radiology},
  volume  = {54},
  number  = {2},
  pages   = {89--108},
  year    = {2025},
  doi     = {10.1093/dmfr/twae070}
}

@inproceedings{hudson2019gqa,
  title     = {{GQA}: A New Dataset for Real-World Visual Reasoning and Compositional Question Answering},
  author    = {Hudson, Drew A. and Manning, Christopher D.},
  booktitle = {IEEE/CVF Conference on Computer Vision and Pattern Recognition (CVPR)},
  pages     = {6700--6709},
  year      = {2019}
}

@article{dong2023raft,
  title   = {{RAFT}: Reward rAnked FineTuning for Generative Foundation Model Alignment},
  author  = {Dong, Hanze and Xiong, Wei and Goyal, Deepanshu and Zhang, Yihan and Chow, Winnie and
             Pan, Rui and Diao, Shizhe and Zhang, Jipeng and Shum, Kashun and Zhang, Tong},
  journal = {Transactions on Machine Learning Research (TMLR)},
  year    = {2023}
}

@article{gulcehre2023rest,
  title   = {Reinforced Self-Training ({ReST}) for Language Modeling},
  author  = {Gulcehre, Caglar and Paine, Tom Le and Srinivasan, Srivatsan and Konyushkova, Ksenia and
             Weerts, Lotte and Sharma, Abhishek and Siddhant, Aditya and Ahern, Alex and Wang, Miaosen and
             Gu, Chenjie and Macherey, Wolfgang and Doucet, Arnaud and Firat, Orhan and de Freitas, Nando},
  journal = {arXiv preprint arXiv:2308.08998},
  year    = {2023}
}

@article{li2025synthetic,
  title   = {Synthetic Vasculature and Pathology Enhance Vision-Language Model Reasoning},
  author  = {Li, Chenjun and Wan, Cheng and Lux, Laurin and Berger, Alexander and
             Rosen, Richard B. and Menten, Martin J. and Paetzold, Johannes C.},
  journal = {arXiv preprint arXiv:2512.11060},
  year    = {2025}
}

@inproceedings{li2025fine,
  title     = {Fine-tuning vision language models with graph-based knowledge for explainable medical image analysis},
  author    = {Li, Chenjun and Lux, Laurin and Berger, Alexander H. and
               Menten, Martin J. and Sabuncu, Mert R. and Paetzold, Johannes C.},
  booktitle = {International Conference on Medical Image Computing and Computer-Assisted Intervention},
  pages     = {198--207},
  year      = {2025},
  publisher = {Springer},
  doi       = {10.1007/978-3-032-05185-1_20}
}

\appendix
\crefalias{section}{appendix}
\crefalias{subsection}{subappendix}
\crefalias{subsubsection}{subsubappendix}
\clearpage
\raggedbottom

\section*{Appendix}
\setcounter{section}{0}
\renewcommand{\thesection}{\Alph{section}}
\setcounter{figure}{0}
\renewcommand{\thefigure}{\thesection\arabic{figure}}
\makeatletter
\@addtoreset{figure}{section}
\makeatother
\renewcommand{\theHfigure}{appendix.\thesection.\arabic{figure}}

\section{Limitations}
\label{sec:exp:lim}

The training supervision may inherit errors from its source systems. Much of
the geometry comes from production segmentation and detection models, so an
incorrect region can affect multiple records generated from the same case. The
teacher model may also introduce omissions or unclear phrasing in longer
targets. Our validation catches malformed coordinates and inconsistencies with
the structured facts, but it cannot identify every clinically plausible error.

The evaluation also has limited external coverage. Although \bench is
patient-disjoint, it is drawn from the same clinical database as the training
corpus. Its results therefore do not establish performance on data from other
institutions, imaging devices, acquisition protocols, or patient populations.
MMOral-OPG-Bench provides an external evaluation, but it covers only panoramic
radiographs and question answering.

\FloatBarrier

\section{Training Details}
\label{sec:app:training}

\paragraph{Supervised fine-tuning.}
Overjet-1 is a full fine-tune of \nbase, a mixture-of-experts
vision-language model with 25.2B total parameters and 3.8B activated during inference.
All parameters are trained with bf16 and DeepSpeed ZeRO-3 on eight H200 GPUs.

\begin{table}[!htb]
  \centering
  \caption{Supervised fine-tuning configuration.}
  \label{tab:hyper}
  \normalsize
  \setlength{\tabcolsep}{4pt}
  \begin{tabularx}{\linewidth}{@{}>{\raggedright\arraybackslash}p{0.25\linewidth} >{\raggedright\arraybackslash}X@{}}
    \toprule
    Component & Configuration \\
    \midrule
    Backbone & \nbase, instruction-tuned; full-parameter training \\
    Hardware and sharding & 8$\times$H200, bf16, DeepSpeed ZeRO-3 \\
    Objective & Cross-entropy on assistant tokens; prompt and visual tokens masked \\
    Context & 20{,}480 tokens; longest training record 19{,}623 tokens \\
    Token budget & 14{,}336 unpadded tokens per rank per step \\
    Visual budget & 1{,}120 tokens per view for up to 8 images; 560 for 9--16; 280 for 17 or more \\
    Optimization & Learning rate $1\times10^{-5}$, cosine schedule, 3\% warmup, gradient clip 0.3 \\
    Schedule & 1 epoch; 23{,}398 optimizer steps \\
    Training volume & 2.68B tokens over 256{,}600 packed batches; 87\% packing rate \\
    \bottomrule
  \end{tabularx}
\end{table}

\paragraph{DC-RL.}
DC-RL starts from the final SFT checkpoint and uses 1,120 visual tokens per image.

We apply DC-RL to the full supervised checkpoint. Each step samples 16 prompts
and eight completions per prompt. The DC-RL mixture contains 11,679 image-based
records, 84\% of which include reference boxes. DC-RL runs for 500 steps using
the configuration in \cref{tab:rlhyper}. We also train a matched control that
removes the spatial-consistency contribution from graph grounding while
keeping the checkpoint, training data, random seeds, optimizer, rollout
settings, and step budget fixed. Comparing this control with supervised
fine-tuning measures the effect of DC-RL without spatial consistency, while
comparing it with full DC-RL isolates the contribution of spatial consistency.

\begin{table}[!htb]
  \centering
  \caption{DC-RL configuration.}
  \label{tab:rlhyper}
  \normalsize
  \setlength{\tabcolsep}{4pt}
  \begin{tabularx}{\linewidth}{@{}>{\raggedright\arraybackslash}p{0.25\linewidth} >{\raggedright\arraybackslash}X@{}}
    \toprule
    Component & Configuration \\
    \midrule
    Method & GRPO with DAPO token normalization and batch-scaled rewards \\
    Hardware and sharding & 8$\times$H200, bf16, DeepSpeed ZeRO-3 \\
    Sampling & 16 prompts per step, 8 completions per prompt, temperature 1.0, top-$p$ 0.95 \\
    Length & 16{,}384-token context; 4{,}096-token completion limit \\
    Optimization & 500 steps, language learning rate $2\times10^{-6}$, vision learning rate $5\times10^{-7}$ \\
    Regularization & $\beta=0.1$, 3\% warmup, gradient clip 1.0 \\
    Reward & $c(1+0.35g+0.15e+0.05f)$ from \cref{eq:reward} \\
    Generation mode & Evidence trace followed by a separately parsed final answer \\
    \bottomrule
  \end{tabularx}
\end{table}

\FloatBarrier

\section{Data Construction and Prompt Design}
\label{sec:app:pipeline}

\begin{table}[!htb]
  \centering
  \caption{\textbf{Training distribution.} The 122 task types are grouped by
  their target. Each task type appears once, and percentages use all
  $1{,}631{,}594$ records. Among the \ncorpus 2D and text records, \ncotshare
  include a supported reasoning trace. Single-view, multi-view, and text-only
  records account for $91.0$\%, $5.0$\%, and $3.9$\%, respectively. Records
  contain up to 38 views. Four volumetric task types add 24,066 records for the
  3D encoder in \cref{sec:app:cbct}.}
  \label{tab:data}
  \normalsize
  \setlength{\tabcolsep}{4pt}
  \begin{tabular}{@{}l r r r@{}}
    \toprule
    Family and category & Task types & Records & \% \\
    \midrule
    \multicolumn{2}{@{}l}{\textbf{Grounding \& localization}} & \textbf{557,394} & \textbf{34.2} \\
    \quad Tooth grounding & 6 & 261,821 & 16.0 \\
    \quad Pathology localization & 6 & 183,107 & 11.2 \\
    \quad Reverse grounding & 1 & 52,409 & 3.2 \\
    \quad Landmarks \& keypoints & 3 & 23,879 & 1.5 \\
    \quad CBCT, 2D views & 5 & 32,885 & 2.0 \\
    \quad Restorations & 2 & 3,293 & 0.2 \\
    \multicolumn{2}{@{}l}{\textbf{Visual QA \& classification}} & \textbf{532,262} & \textbf{32.6} \\
    \quad Closed questions & 2 & 169,502 & 10.4 \\
    \quad Multiple choice & 34 & 143,584 & 8.8 \\
    \quad Tooth identity & 11 & 65,720 & 4.0 \\
    \quad Bone level & 2 & 66,372 & 4.1 \\
    \quad Modality \& position & 4 & 38,285 & 2.3 \\
    \quad Counting \& eruption & 3 & 25,115 & 1.5 \\
    \quad Orthodontic measures & 6 & 7,803 & 0.5 \\
    \quad CBCT views & 5 & 15,881 & 1.0 \\
    \midrule
    \multicolumn{2}{@{}l}{\textbf{Reports \& structured reads}} & \textbf{268,575} & \textbf{16.5} \\
    \quad Whole-image reports & 4 & 155,229 & 9.5 \\
    \quad Per-tooth reports & 1 & 73,843 & 4.5 \\
    \quad Chart transcription & 3 & 23,971 & 1.5 \\
    \quad Text Extraction & 9 & 15,532 & 1.0 \\
    \multicolumn{2}{@{}l}{\textbf{Cross-view reasoning}} & \textbf{89,147} & \textbf{5.5} \\
    \quad Paired-view comparison & 2 & 30,530 & 1.9 \\
    \quad Label repair & 2 & 54,703 & 3.4 \\
    \quad Full-mouth reconciliation & 1 & 3,914 & 0.2 \\
    \multicolumn{2}{@{}l}{\textbf{Clinical decisions}} & \textbf{112,471} & \textbf{6.9} \\
    \quad Report Validation \& planning & 4 & 89,889 & 5.5 \\
    \quad Document pages & 1 & 22,582 & 1.4 \\
    \multicolumn{2}{@{}l}{\textbf{Knowledge}} & \textbf{47,679} & \textbf{2.9} \\
    \quad Text-only QA & 1 & 47,679 & 2.9 \\
    \midrule
    \quad CBCT, 3D volumes & \phantom{0}4 & \phantom{0}24,066 & \phantom{0}1.5 \\
    \midrule
    \textbf{Total} & \textbf{122} & \textbf{1,631,594} & \textbf{100.0} \\
    \bottomrule
  \end{tabular}
\end{table}

Grounding and localization account
for $34.2\%$ of the records, and
visual question answering and classification account for $32.6\%$; the
remaining records cover reports, structured reads, multi-image reasoning,
clinical decisions, knowledge, and volumetric CBCT tasks
(\cref{tab:data}).

\begin{figure}[!htb]
  \centering
  \includegraphics[width=\linewidth,trim=0 0 0 520bp,clip]{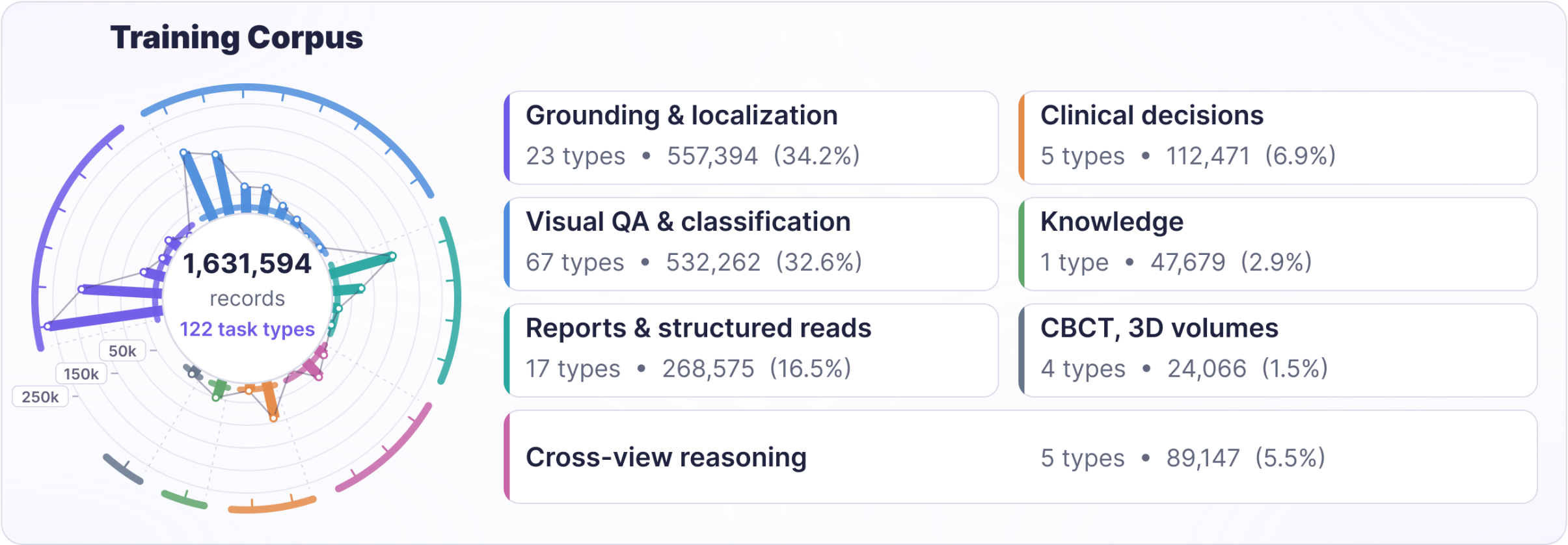}
  \caption{Distribution of $1{,}631{,}594$ training records over 122 task
  types.}
  \label{fig:corpus}
\end{figure}

\subsection{Dental Graph construction}
\label{sec:app:graph}

The Dental Graph integrates information such as tooth outlines and numbers, finding regions,
restorations, bone measurements, cephalometric landmarks, periodontal charts, and
CBCT annotations. Each view-specific tooth node stores identity,
geometry, findings, restorations, and available measurements. Within-view edges
encode arch adjacency, while cross-view edges connect the same physical tooth.

\subsection{Record generation}
\label{sec:app:record-generation}

Each task type defines a Dental Graph query, prompt template, and target schema.
The query fixes the relevant teeth, findings, relations, and geometry before
the prompt wording is rendered. Short targets use task-specific templates.
For longer targets, Gemini 3.5 Flash-Lite rewrites the graph-derived facts and reasoning
traces in natural language; all supplied coordinates are copied exactly.

For example, the record in \cref{fig:graph} queries the decay in the G3
periapical view, follows its finding-to-tooth link to tooth \#21, and retrieves
the tooth type and lesion surfaces. The rendered prompt requests the tooth ID,
type, involved surfaces, and lesion box; the target supplies tooth \#21,
\emph{first premolar}, \emph{mesial} and \emph{occlusal}, and the normalized
box \texttt{[705, 619, 824, 701]}.

Verified reasoning traces follow an annotation-derived graph walk from the
requested structure to the final answer. Record validation checks the schema,
tooth identities, coordinates, clinical claims, and graph alignment. It also
removes annotation-only metadata, exact duplicates, and repeated reasoning
text. Supported abstention targets are generated only when the source target
explicitly rules out every listed tooth.\label{sec:app:abstain} Separately audited narrative and chart
tasks retain their existing traces, while records without sufficient evidence
contain only the answer.
A post-QC audit flagged unsupported additional descriptions in
2/500 pairs (0.4\%).

\begin{table}[!htb]
  \centering
  \caption{\textbf{Record construction pipeline.} Each record is generated
  from a validated Dental Graph query and its task-specific target schema.}
  \label{tab:pipeline}
  \normalsize
  \setlength{\tabcolsep}{4pt}
  \begin{tabularx}{\linewidth}{@{}r >{\raggedright\arraybackslash}p{0.24\linewidth} >{\raggedright\arraybackslash}X@{}}
    \toprule
    \# & Stage & What it does \\
    \midrule
    1 & Eligibility & Retain records with an answerable prompt, complete target fields, valid tooth identities, and valid geometry. \\
    2 & Clinical normalization & Reconcile source-group facts and apply the task-specific clinical rules. \\
    3 & Choice construction & Balance distractors, answer positions, and the required multiple-choice layout. \\
    4 & Dental Graph query & Retrieve the relevant teeth, findings, relations, measurements, and geometry. \\
    5 & Target rendering & Render the task schema, copy exact coordinates, and compute structured chart totals. \\
    6 & Reasoning trace & Attach an annotation-derived graph walk when every step is supported. \\
    7 & Validation & Check schema, content, and grounding; deduplicate records; add supported abstention variants (\cref{sec:app:abstain}). \\
    \bottomrule
  \end{tabularx}
\end{table}

\begin{table}[!htbp]
  \centering
  \captionsetup{font=small,skip=5pt}
  \renewcommand{\thetable}{C1}
  \caption{\textbf{Source-system performance (\%).}
  Production systems were evaluated on 1,000 \bench samples per task
  against references independently annotated by dentists, with IoU $\geq 0.1$
  matching. Tooth numbering uses the same model and scoring protocol as
  \cref{tab:specialist}, on a different test set (1,000 samples versus
  170 cases/849 boxes). Pathology annotations can vary between clinicians.
  Restorations include fillings, crowns, root canal treatments, and implants.}
  \label{tab:source-system}
  \addtocounter{table}{-1}
  \small
  \setlength{\tabcolsep}{5pt}
  \renewcommand{\arraystretch}{1.05}

  \begin{tabularx}{\linewidth}{@{}l*{4}{>{\centering\arraybackslash}X}@{}}
    \toprule
    Source task & Test samples & Recall & Precision & $F_1$ \\
    \midrule
    Tooth numbering & 1,000 & 98.0 & 91.0 & 94.4 \\
    Decay detection & 1,000 & 86.9 & 93.7 & 90.2 \\
    Restorations & 1,000 & 86.4 & 93.0 & 89.6 \\
    \bottomrule
  \end{tabularx}
\end{table}

\FloatBarrier

\subsection{General prompt structure}
\label{sec:app:prompt-structure}

\begin{table}[!htb]
  \centering
  \caption{General prompt structure used to form training records. The system
  body is fixed; only the optional reasoning prefix and task-specific content
  vary by record.}
  \label{tab:prompt_structure}
  \normalsize
  \setlength{\tabcolsep}{5pt}
  \renewcommand{\arraystretch}{1.18}
  \begin{tabularx}{\linewidth}{@{}>{\raggedright\arraybackslash\bfseries}p{0.18\linewidth} >{\raggedright\arraybackslash}X@{}}
    \toprule
    Part & Structure shown to the model \\
    \midrule
    Turn order &
    \textsc{System} $\rightarrow$ \textsc{User} (ordered media and task
    instruction) $\rightarrow$ \textsc{Assistant} (optional verified reasoning
    and final answer). \\
    System message &
    \emph{You are an expert dental AI assistant. Review the provided
    radiographs, photographs, documents, or clinical text and answer the
    question.}\newline
    $\bullet$ Refer to teeth by Universal Numbering System (UNS) number,
    \#1--\#32.\newline
    $\bullet$ Give any region as \texttt{[x1, y1, x2, y2]} in 0--1000
    normalized coordinates.\newline
    $\bullet$ Ground every claim in the evidence; do not state findings it does
    not support.\newline
    $\bullet$ Answer in exactly the format the question asks for. For multiple
    choice, end with the single letter (A/B/C/D) on its own line. \\
    Reasoning control &
    A record with a verified reasoning trace prepends
    \texttt{\detokenize{<|think|>}} to the otherwise identical system message,
    which activates the model's reasoning channel. A record without a
    trace uses no prefix and no empty reasoning block. \\
    User message &
    One \texttt{\detokenize{<image>}} marker per ordered visual input, followed
    by the task-specific question or instruction. The task text may also supply
    view identifiers, a query region, answer choices, and the required response
    schema. Text-only records omit the media markers. \\
    Assistant target &
    Optional verified reasoning in the reasoning channel,
    followed by the final answer in the requested task schema. Without a
    verified trace, the final answer follows the user turn directly. \\
    \bottomrule
  \end{tabularx}
\end{table}

\FloatBarrier

\Needspace{0.45\textheight}
\subsection{Prompt vocabulary}

\begin{figure}[!htb]
  \centering
  \includegraphics[width=\linewidth]{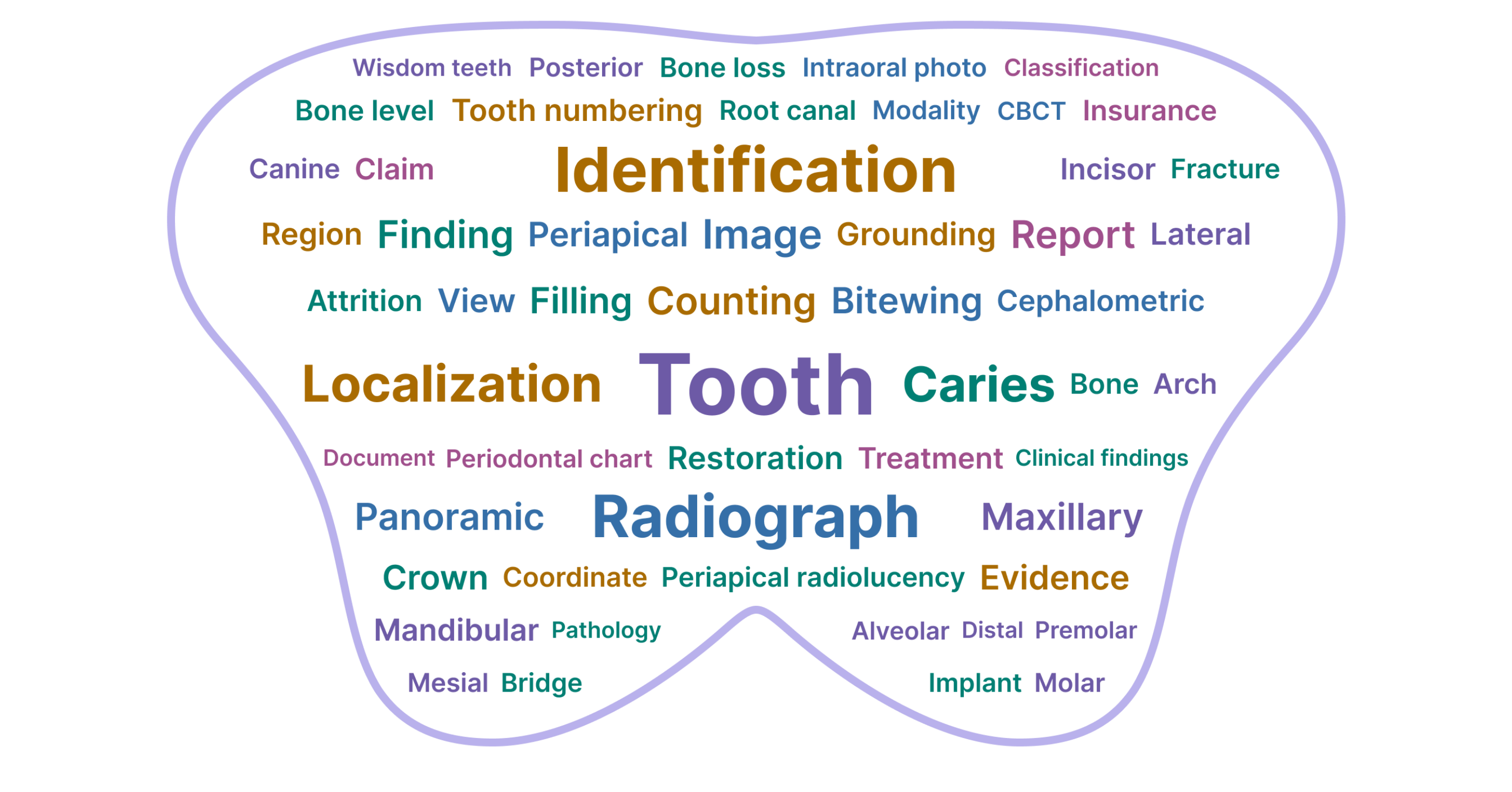}
  \caption{\textbf{Prompt word cloud.} Word size represents document frequency
  across user prompts, with each normalized term counted at most once
  per prompt. Color denotes semantic family.}
  \label{fig:prompt-wordcloud}
\end{figure}

\FloatBarrier

\section{Algorithms and Reward Details}
\label{sec:app:pseudo}

\subsection{Record construction}

\begin{algorithm}[!htb]
\normalsize
\textbf{Input:} source record $r$, Dental Graph $\mathcal{G}$ \\
\textbf{Returns:} validated record set $R$
\begin{algorithmic}[1]
\State \textbf{if} $r$ lacks a supported target \textbf{then return} $\emptyset$
\State $r \gets \textsc{NormalizePromptAndTarget}(r)$
\State $T \gets \textsc{Query}(\mathcal{G},r)$
\State $r \gets \textsc{Render}(r,T)$; $\tau \gets \textsc{None}$
\State $\tau \gets \textsc{ReasoningTrace}(T)$ when supported
\State $R \gets \textsc{Validate}(\{(r,\tau)\},T)$
\If{$T$ supports explicit abstention}
  \State $R \gets R\cup\{\textsc{Abstention}(r,T)\}$
\EndIf
\State \textbf{return} \textsc{Deduplicate}($R$)
\end{algorithmic}
\caption{Dental Graph record construction.}
\label{alg:build}
\end{algorithm}

\FloatBarrier

\Needspace{0.35\textheight}
\subsection{Annotation-derived reasoning}

\begin{algorithm}[!htb]
\normalsize
\textbf{Input:} question $q$, answer $a$, Dental Graph $\mathcal{G}$ \\
\textbf{Returns:} reasoning trace or \textsc{None}
\begin{algorithmic}[1]
\State $T \gets \textsc{Query}(\mathcal{G},q,a)$
\State \textbf{if} $T$ lacks the required clinical evidence \textbf{then return} \textsc{None}
\ForAll{relevant view $v$ in prompt order}
  \ForAll{tooth $t\in T_v$ in anatomical order}
    \State emit the tooth identity and source region for $t$
  \EndFor
  \ForAll{finding $z\in T_v$}
    \State emit $z$, its tooth identity, and its source region
  \EndFor
\EndFor
\State emit the conclusion specified by $T$
\end{algorithmic}
\caption{Reasoning trace derived from Dental Graph evidence.}
\label{alg:walk}
\end{algorithm}

\FloatBarrier

\subsection{DC-RL reward components}
\label{sec:app:rl}

\paragraph{Target representation and reward.}
For each training record $r$, the Dental Graph query produces the typed target
\begin{equation}
  T_r=(a_r,\mathcal{T}_r,\mathcal{C}_r,\mathcal{B}_r,
       \mathcal{R}_r,\mathcal{P}_r),
  \label{eq:typed-target}
\end{equation}
where $a_r$ is the requested answer, $\mathcal{T}_r$ contains tooth identities,
$\mathcal{C}_r$ contains tooth--finding--polarity claims, and
$\mathcal{B}_r$, $\mathcal{R}_r$, and $\mathcal{P}_r$ contain tooth boxes,
finding boxes, and keypoint coordinates. The model receives only the prompt and
images, while $T_r$ is used by the deterministic reward.

Multi-image and multi-modal targets retain shared tooth identities, source-image IDs, and clinical
claims from the Dental Graph. Reference geometry remains tied to its source
view or modality. The scorer retains one reference occurrence per tooth and
evaluates 2D boxes, chart entries, and 3D cuboids in their native spaces.

A prediction is parsed into an evidence trace $\hat h$, final answer $\hat a$,
claims (tooth--finding--polarity tuples), tooth identities, source-image IDs,
findings, and normalized coordinates. The DC-RL reward is
\begin{equation}
  r(\hat y)=c(\hat y)
  \left[1+0.35g(\hat y)+0.15e(\hat y)+0.05f(\hat y)\right].
  \label{eq:reward-expanded}
\end{equation}
Here, every component lies in $[0,1]$ and $0\leq r\leq1.55$. The
multiplicative factor $c$ makes clinical correctness a prerequisite for the
grounding $g$, evidence $e$, and format terms $f$. Set-valued targets receive proportional
credit through their task-specific $F_1$ scores.

\paragraph{Clinical correctness $c$.}
The target schema selects the correctness function summarized in
\cref{tab:typed-correctness}. Counts use exact match,
multiple-choice questions use the final selected option, tooth sets use set
$F_1$, and per-tooth statements are compared by tooth identity, finding, and
polarity. Localization-only tasks use a presence check because their spatial
accuracy is measured by $g$.

\begin{table}[!htb]
  \centering
  \caption{Task-specific correctness functions used by DC-RL.}
  \label{tab:typed-correctness}
  \normalsize
  \setlength{\tabcolsep}{4pt}
  \renewcommand{\arraystretch}{1.12}
  \begin{tabularx}{\linewidth}{@{}>{\raggedright\arraybackslash}p{0.24\linewidth} >{\raggedright\arraybackslash}X@{}}
    \toprule
    Target type & Clinical correctness \\
    \midrule
    Multiple choice & Exact match to the final committed option; an option mentioned only inside the evidence trace is not a verdict. \\
    Count & Exact integer match; an explicit enumeration is also counted when no total is written. \\
    Tooth set or tooth localization & Set $F_1$ over canonical tooth identities. \\
    Per-tooth clinical claim & $0.55F_1^{\rm tooth}+0.45F_1^{\rm claim}$, where a claim is a tooth, finding, and polarity tuple. \\
    Region or keypoint localization & Presence of the requested coordinate type; geometric accuracy is scored by $g$. \\
    Jaw or clinical label & $F_1$ over canonical typed claims. \\
    Other graph query & Equal-weight tooth and claim $F_1$ when typed entities exist; otherwise content-token $F_1$ against $a_r$. \\
    \bottomrule
  \end{tabularx}
\end{table}

Negative claims are scored only when the target explicitly encodes absence.

\paragraph{Grounding score $g$.}
Tooth boxes combine mean overlap with one-to-one detection $F_1$, keypoints
use normalized distance, and finding regions combine overlap recall with a
penalty for predicting too many or too few regions.
Image coordinates are integers on a $0$--$1000$ scale, and valid regions have
positive area. For identity-aware tooth boxes, let $\hat b_t$ and $b_t$ denote
the predicted and reference box for tooth $t$. The grounding score is evaluated by a
function based on intersection-over-union (IoU):
\begin{equation}
  \overline{\operatorname{IoU}}_{\rm target}
  =\frac{1}{|\mathcal{B}_r|}\sum_{t\in\mathcal{B}_r}
  \operatorname{IoU}(\hat b_t,b_t).
\end{equation}
Unmatched targets contribute zero to the target-wise mean. A tooth is detected when
the identity agrees and
$\operatorname{IoU}(\hat b_t,b_t)\geq0.3$. Precision includes unmatched and
duplicate predictions.
The identity-aware score is
\begin{equation}
  i_{\rm tooth\text{-}bbox}=0.75\overline{\operatorname{IoU}}_{\rm target}
  +0.25F_1^{\rm det}.
\end{equation}
With at least two predicted tooth boxes, spatial consistency $s$ (defined below) is included as
\begin{equation}
  g_{\rm tooth\text{-}bbox}=0.9i_{\rm tooth\text{-}bbox}+0.1s;
  \label{eq:box-graph}
\end{equation}
otherwise $g_{\rm tooth\text{-}bbox}=i_{\rm tooth\text{-}bbox}$.

Reference keypoints are paired greedily to predictions by Euclidean
distance, where the distance is denoted $d$. With $d_{\max}=150$ normalized-coordinate units and
$q=\min(n_{\rm pred},n_{\rm ref})/\max(n_{\rm pred},n_{\rm ref})$,
\begin{equation}
  g_{\rm point}=0.8\,\overline{\max(0,1-d/d_{\max})}+0.2q.
\end{equation}
Generic finding regions use greedy one-to-one IoU matching. If $u$ is mean IoU
recall over the reference regions, their score is
\begin{equation}
  g_{\rm findings\text{-}bbox}=0.8u+0.2q\min(1,u/0.1).
\end{equation}
Finally, the mutually exclusive branches in Algorithm~\ref{alg:reward}
select tooth-box geometry before keypoints and finding boxes; inactive
components remain zero. Thus the sum of $g_{\rm tooth\text{-}bbox}$,
$g_{\rm point}$, and $g_{\rm findings\text{-}bbox}$ has at most one active
component and remains in $[0,1]$.  When reference geometry is unavailable, positive
targets use the capped
topology term $g=0.2s$, while fully negative targets use $g=0$.

\paragraph{Spatial consistency $s$.}
For every predicted tooth box, let $(x_t,y_t)$ be its center and $w_t$ its
width, and let $\tilde w$ be the median positive box width in the prediction.
The canonical sweep order is $(1,\ldots,16)$ for the maxillary arch and
$(32,\ldots,17)$ for the mandibular arch. For successive reported teeth $t,u$
in one arch, DC-RL computes
\begin{align}
  o_{tu} &= \mathbf{1}[x_u>x_t], \\
  p_{tu} &= \max\!\left(0,1-
    \frac{|\,|x_u-x_t|/\tilde w-1\,|}{2}\right), \\
  a_{tu} &= 0.6o_{tu}+0.4p_{tu}.
  \label{eq:arch-pair}
\end{align}
The within-arch term is the mean of $a_{tu}$ over reported successive teeth.
When both arches are present, the separation term is
$\mathbf{1}[\overline y_{\rm max}<\overline y_{\rm mand}]$. The duplicate term
is the fraction of distinct tooth pairs whose boxes have IoU below $0.85$.
The final $s$ is the mean of all applicable arch, separation, and duplicate
terms. Fewer than two valid tooth-box pairs give $s=0$. These relations use relative
order and scale within one 2D view. Note that the cross-image and multi-modal
relations are scored through the shared Dental Graph identities in $c$ and $e$. For
cross-image and multi-modal tasks,
the \graphname supplies the shared tooth identities and typed clinical facts
used by the correctness and evidence terms. The scalar geometry target retains
one reference occurrence per tooth rather than defining overlap between
incommensurate views or between 2D and 3D coordinates.

\paragraph{Evidence and format scores $e$ and $f$.}
The evidence trace is parsed separately from the final answer.
Reward $e$ extracts complete task-specific graph-trace patterns using key
tokens such as ``tooth \#N in image X.'' Image-bound patterns include tooth
and source-image IDs, with finding and polarity where required. Evidence
credit requires a complete pattern matching the Dental Graph; incomplete or
wrong-image patterns receive none.

The format score is $1$ for a closed evidence channel followed by a nonempty
answer, $0.25$ for a valid direct or separately recoverable answer, and $0$
when no answer is present. Its small weight distinguishes clinically correct
predictions with different response structures.

\paragraph{Boundary conditions.}
\Cref{tab:reward-boundaries} summarizes reward behavior across task and
annotation conditions.

\begin{table}[!htb]
  \centering
  \caption{DC-RL reward behavior across task and annotation conditions.}
  \label{tab:reward-boundaries}
  \normalsize
  \setlength{\tabcolsep}{4pt}
  \renewcommand{\arraystretch}{1.12}
  \begin{tabularx}{\linewidth}{@{}>{\raggedright\arraybackslash}p{0.27\linewidth} >{\raggedright\arraybackslash}X@{}}
    \toprule
    Case & Reward behavior \\
    \midrule
    Incorrect exact-match answer & $c=0$, so the complete reward is zero. \\
    Set-valued answer & Set $F_1$ provides proportional $c$, which scales all remaining terms. \\
    Unavailable or invalid coordinates & Unmatched targets contribute zero overlap; out-of-range boxes are excluded. \\
    Single tooth box & Reference overlap is scored, while $s=0$. \\
    One visible arch & Available arch terms are renormalized without an arch-separation term. \\
    Positive target without reference geometry & Grounding uses the capped topology term $g=0.2s$. \\
    Unspecified annotation & The claim is omitted from the typed target. \\
    Cross-image input & Shared identities and relations are scored through $c$ and $e$; geometry remains view-specific. \\
    Cross-modal or 2D--3D input & Shared semantics are scored through $c$ and $e$; each geometry type uses its native coordinate space. \\
    \bottomrule
  \end{tabularx}
\end{table}

\begin{samepage}
\paragraph{No-spatial-consistency ablation.}
The control run starts from the same full-SFT checkpoint and uses the same
records, data order, seeds, optimizer, rollout configuration, and step budget.
Its reward is
\begin{equation}
  r_{\neg s}(\hat y)=c(\hat y)\left(1+0.35g_{\neg s}(\hat y)
  +0.15e(\hat y)+0.05f(\hat y)\right).
\end{equation}
For the tooth-box branch, $g_{\neg s}=0.9i_{\rm tooth\text{-}bbox}$
with at least two valid predicted tooth boxes, and
$g_{\neg s}=i_{\rm tooth\text{-}bbox}$ otherwise. The topology-only branch
without reference geometry is disabled. Keypoint distance, region overlap,
clinical correctness, evidence, format, and the absolute-grounding
coefficient remain unchanged.
\end{samepage}

\begin{algorithm}[!htb]
\normalsize
\textbf{Input:} prediction $\hat y$, graph-derived target $T_r$ \\
\textbf{Returns:} scalar reward
\begin{algorithmic}[1]
\State $(\hat h,\hat a,\hat{\mathcal T},\hat{\mathcal C},\hat{\mathcal Z})
  \gets \textsc{Parse}(\hat y)$
\State $c \gets \textsc{TypedCorrectness}(\hat a,T_r)$
\If{$c=0$}
  \State \textbf{return} $0$
\EndIf
\State $s \gets \textsc{SpatialConsistency}(\hat{\mathcal Z})$; $g_{\rm
tooth\text{-}bbox}\gets0$, $g_{\rm point}\gets0$, $g_{\rm
findings\text{-}bbox}\gets0$
\If{$T_r$ has identity-aware reference tooth boxes}
  \State $i_{\rm tooth\text{-}bbox} \gets 0.75\,\overline{\mathrm{IoU}}_{\rm target}+0.25F_1^{\rm det}$
  \State $g_{\rm tooth\text{-}bbox} \gets 0.9i_{\rm tooth\text{-}bbox}+0.1s$ if
  $n_{\rm box}^{\rm pred}\geq2$;
    otherwise $g_{\rm tooth\text{-}bbox}\gets i_{\rm tooth\text{-}bbox}$
\ElsIf{$T_r$ has reference keypoints}
  \State $g_{\rm point} \gets 0.8\,\overline{\max(0,1-d/d_{\max})}+0.2q$
\ElsIf{$T_r$ has reference regions}
  \State $u \gets \mathrm{IoURecall}$; $g_{\rm findings\text{-}bbox} \gets 0.8u+0.2q\min(1,u/0.1)$
\EndIf
\If{$T_r$ is a fully negative target or has no spatial reference}
  \State $g \gets 0$ for a fully negative target; otherwise $g\gets0.2s$
\Else
   \State $g \gets g_{\rm tooth\text{-}bbox} +  g_{\rm point} + g_{\rm findings\text{-}bbox}$
\EndIf
\State $e \gets \textsc{CompletePatternReward}(\hat h,T_r)$
\State $f \gets \textsc{FormatScore}(\hat y)$
\State \textbf{return} $c(1+0.35g+0.15e+0.05f)$
\end{algorithmic}
\caption{Deterministic DC-RL reward. Cross-view and cross-modal relations use
typed Dental Graph targets, while geometry remains view-specific.}
\label{alg:reward}
\end{algorithm}

\section{Direct CBCT Encoding and Cross-modal Evaluation}
\label{sec:app:cbct}

The main image encoder processes CBCT-derived 2D views. Direct CBCT volumes are
processed by a dedicated encoder comprising a frozen 3D vision backbone, a
projector, and language adapters. The adapters are trained with paired 2D and
3D records from the same examination.

The vision backbone is a hierarchical 3D ConvNeXt~\citep{convnext2022}.
Volumes are resampled to $240\times272\times336$ voxels. A stride-4 stem feeds
four stages with depths $(3,3,9,3)$ and widths $(64,128,256,512)$. A feature
pyramid predicts anatomy segmentation, and three-axis sinusoidal embeddings
encode position. The language model receives fixed semantic slots followed by
a coarse spatial grid. Slots represent teeth, pulp, named structures, and
per-tooth restoration states; tooth geometry also locates each restoration.

\begin{figure*}[t]
  \centering
  \includegraphics[width=\textwidth]{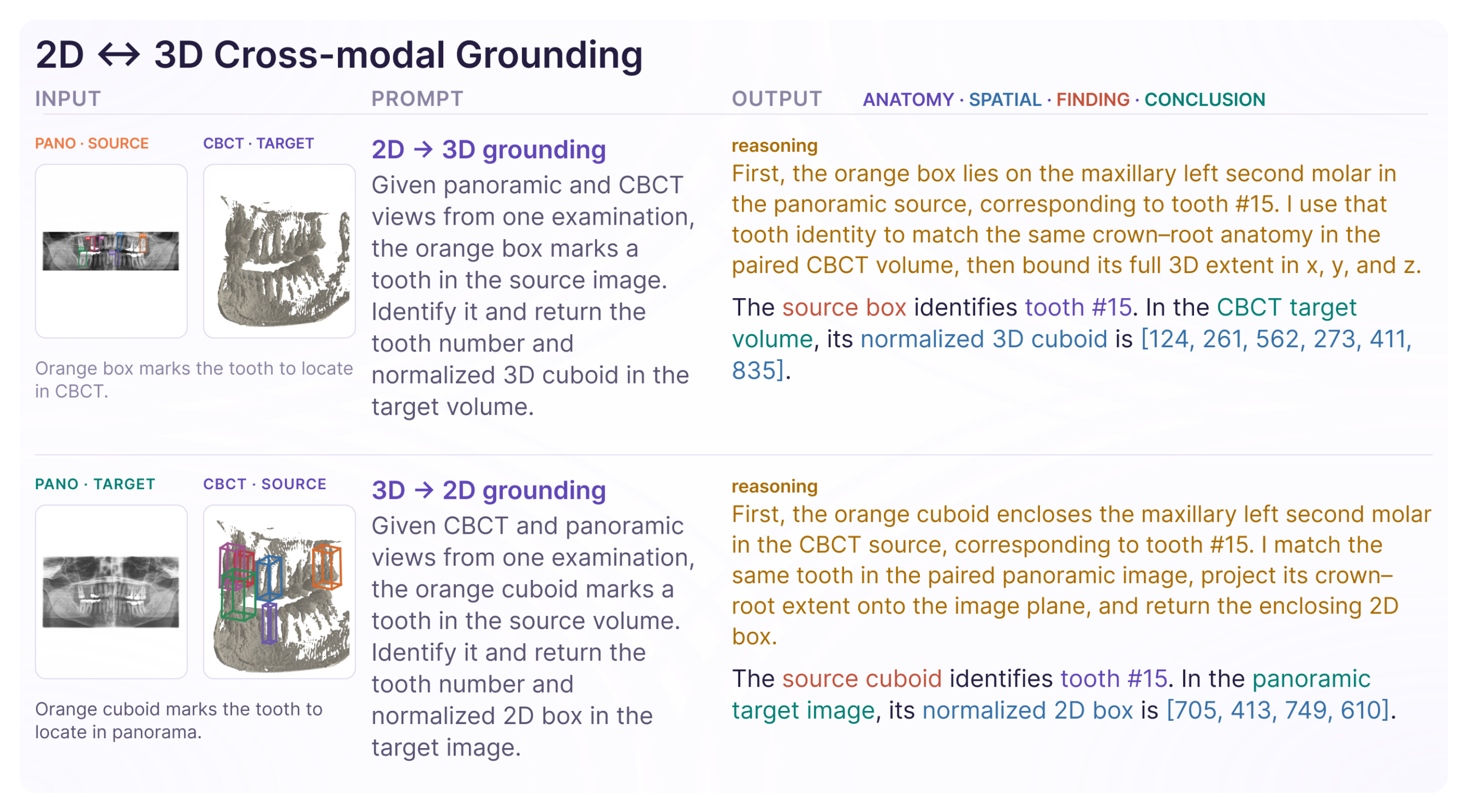}
  \caption{\textbf{Bidirectional 2D--3D cross-modal grounding.} Both rows use a
  panoramic radiograph and CBCT volume from the same examination. The first
  row maps the panoramic box for tooth \#15 to its CBCT cuboid. The second maps
  the cuboid back to the panoramic box. Only the source modality contains the
  orange geometry.}
  \label{fig:crossmodal-2d3d}
\end{figure*}

Paired cross-modal records connect a 2D box and 3D cuboid through a shared tooth
identity. The model identifies the tooth from either endpoint and returns its
geometry in the paired modality. Figure~\ref{fig:crossmodal-2d3d} shows both
directions for tooth \#15 in one panoramic--CBCT examination.

\FloatBarrier

\paragraph{Evaluation of the multi-modal utilization}
For multi-modal tasks, the optimal answer should be derived by aggregating
information from all sources, rather than providing shortcut solutions from a single
modality. To explicitly test if the model can utilize multi-modal information, we
ran the following experiment. We define two evaluation slices of 200 cases that
correspond directly to
multi-source tasks represented during training: grounded orthodontic
qualification from radiographs and intraoral photographs, and bidirectional
tooth grounding between a panoramic radiograph and a direct CBCT volume. The
two slices are patient-disjoint from training and from each other.

For orthodontic qualification, policy criteria and structured clinical fields
are fixed across input conditions, and every case contains scored evidence from
both the radiographs and photographs. The 2D--3D tasks match a tooth between
the panoramic radiograph and CBCT and require both a 2D box and a 3D cuboid.

Each full-evidence condition is compared with either source alone and with an
auxiliary input shuffled from another patient with the intention of distracting the
model. Shuffled photographs are matched
by acquisition composition, and shuffled CBCT volumes by arch and approximate
tooth coverage. All controls
retain the same prompt and output schema as the full-evidence condition.

\begin{table}[!htbp]
  \centering
  \caption{\textbf{Evaluation of the multi-modal utilization.}
  Primary $F_1$ denotes orthodontic-qualification $F_1$ or 2D--3D
  tooth-identity $F_1$, depending on the slice.
  Evidence $F_1$ is computed over task-specific finding or rule-evidence
  tuples. 2D R@.50 is recall of required evidence regions at IoU $\geq 0.50$;
  3D R@.25/.50 is CBCT cuboid recall at the two IoU thresholds. Predictions
  for a withheld target modality are scored against reference annotations; ``--''
  denotes a metric not evaluated for that input condition. For Pano only and CBCT
  only experiments, only 2D $\rightarrow$ 3D and 3D $\rightarrow$ 2D directions are
  evaluated, respectively.}
  \label{tab:crossmodal}
  \normalsize
  \setlength{\tabcolsep}{4pt}
  \renewcommand{\arraystretch}{1.06}
  \begin{tabularx}{\linewidth}{@{}L *{4}{c}@{}}
    \toprule
    Input condition & \makecell{Primary\\$F_1$} & \makecell{Evidence\\$F_1$} & \makecell{2D\\R@.50} & \makecell{3D\\R@.25/.50} \\
    \midrule
    \multicolumn{5}{@{}p{\linewidth}@{}}{\emph{Radiographs + intraoral photographs:
    orthodontic qualification ($n=200$)}} \\
    \textbf{Full evidence} & \textbf{88.9} & \textbf{80.3} & \textbf{87.5} & -- \\
    Radiographs only & 46.1 & 31.4 & 52.5 & -- \\
    Photographs only & 41.8 & 28.8 & 47.5 & -- \\
    Shuffled Radiographs & 28.6 & 16.6 & 44.5 & -- \\
    Shuffled photographs & 24.3 & 14.3 & 42.0 & -- \\
    \addlinespace[3pt]
    \multicolumn{5}{@{}p{\linewidth}@{}}{\emph{Panoramic radiograph + direct CBCT volume:
    bidirectional tooth grounding ($n=200$)}} \\
    \textbf{Full pair} & \textbf{90.2} & \textbf{79.9} & 85.5 & \textbf{83.5/71.0} \\
    Panoramic radiograph only & 24.7 & 13.8 & -- & 12.0/2.5 \\
    CBCT only & 26.1 & 15.2 & 12.5 & -- \\
    Shuffled CBCT & 13.6 & 6.9 & 11.0 & 9.0/1.5 \\
    Shuffled Pano & 12.4 & 5.9 & 9.5 & 8.0/1.0 \\
    \bottomrule
  \end{tabularx}
\end{table}

Across both slices in \cref{tab:crossmodal}, the full evidence (original) gives the
highest primary and evidence $F_1$. Orthodontic qualification reaches 88.9
primary $F_1$ and 80.3 evidence $F_1$; shuffling the photographs reduces these
scores to 24.3 and 14.3. This demonstrates that the performance is reduced when only
a single image source is available. The performance is also compromised when the
wrong information is injected in one of the modalities. This demonstrates that the
model consumes both modalities to provide the answer.  In the 2D--3D slice, the full
pair achieves 90.2
primary $F_1$, 79.9 evidence $F_1$, and 83.5/71.0 cuboid recall. This signifies that
the model indeed extracts necessary information from all sources to provide the
optimal answer, hence demonstrating the multi-modal reasoning capability.

\FloatBarrier

\section{\bench Specification}
\label{sec:app:benchcomp}

\subsection{Composition and scoring}

\bench contains 3,000 examples across 29 task types in nine families.
The entire benchmark was annotated and checked by a team of 31 expert
annotators: 17 specialists and 14 general dentists. They verified reference
boxes and clinical facts against the source inputs.
Each record stores a stable identifier, ordered views, prompt, target, task
family, modality, answer schema, and primary scorer. The benchmark contains
7,797 ordered view references to 5,314 unique images, with 825 single-image,
1,040 multi-image, and 1,135 multi-modal examples. Radiographic MI tasks
combine views of one type; MM tasks combine BW/PA/PAN types or radiographs
with intraoral photographs. Multi-input radiographic tasks use two to eight
images and draw from all source dataset partitions.
The multi-modal subset includes radiograph--intraoral grounding and synthesis,
cross-modal numbering, and orthodontic qualifier evaluation.

\begingroup
\small
\setlength{\tabcolsep}{3pt}
\setlength{\LTcapwidth}{0.98\linewidth}
\renewcommand{\arraystretch}{1.05}
\begin{longtable}{@{}>{\raggedright\arraybackslash}p{0.28\linewidth} r r c >{\raggedright\arraybackslash}p{0.15\linewidth} >{\raggedright\arraybackslash}p{0.27\linewidth}@{}}
\caption{\textbf{Detailed \bench composition.} S, MI, and MM denote
  single-image, multi-image, and multi-modal records. BW, PA, PAN, CEPH, and IO
  denote bitewing, periapical, panoramic, lateral cephalometric, and intraoral
  photographic inputs. ``Mixed'' denotes a set with more than one
  radiographic modality. The final column gives the scorer for each task;
  family totals appear in \cref{tab:bench}.
  JSA denotes joint semantic accuracy, requiring all requested fields
  to be correct and box IoU $\geq0.5$.}
  \label{tab:bench_detailed} \\
    \toprule
    Benchmark task & Rows & Views & Set & Modality & Scoring rule \\
    \midrule
\endfirsthead
\caption[]{\textbf{Detailed \bench composition (continued).}} \\
    \toprule
    Benchmark task & Rows & Views & Set & Modality & Scoring rule \\
    \midrule
\endhead
\midrule
\multicolumn{6}{r@{}}{Continued on next page} \\
\endfoot
\bottomrule
\endlastfoot

    \multicolumn{6}{@{}l}{\emph{Bone assessment (125 rows)}} \\
    Global bone-loss assessment & 40 & 40 & S & PAN & mean severity/distribution agreement \\
    Bone-loss multiple choice & 40 & 40 & S & PAN & committed-letter accuracy \\
    Local bone-severity assessment & 45 & 45 & S & BW, PA, PAN & severity/distribution agreement \\
    \addlinespace[2pt]
    \multicolumn{6}{@{}l}{\emph{Closed QA (380 rows)}} \\
    Radiographic closed QA & 170 & 378 & S/MI/MM & BW, PA, PAN & closed-answer proxy / per-image sets and union JSA \\
    Intraoral-photograph closed QA & 20 & 20 & S & IO & yes/no, number, or token-$F_1$ proxy \\
    Closed multiple-choice questions & 190 & 393 & S/MI/MM & BW, PA, PAN & selected-option accuracy \\
    \addlinespace[2pt]
    \multicolumn{6}{@{}l}{\emph{Counting (220 rows)}} \\
    Third-molar eruption count & 35 & 35 & S & PAN & mean tooth-set/status agreement \\
    Teeth per arch & 185 & 633 & S/MI/MM & BW, PA, PAN & count agreement / tooth-set and count JSA \\
    \addlinespace[2pt]
    \multicolumn{6}{@{}l}{\emph{Localization (810 rows)}} \\
    Requested-tooth localization & 205 & 714 & S/MI/MM & BW, PA, PAN & tooth-ID box recall / per-image JSA \\
    All-visible-teeth localization & 205 & 651 & S/MI/MM & BW, PA, PAN & tooth-ID box recall / per-image JSA \\
    Cross-radiograph tooth localization & 185 & 485 & MI/MM & BW/PA/PAN, mixed & box recall / target-box JSA \\
    Radiograph--intraoral tooth localization & 25 & 85 & MM & PAN/PA + IO & one-to-one box recall at IoU $\geq0.5$ \\
    Radiographic pathology localization & 170 & 408 & S/MI/MM & BW, PA & box recall / per-image lesion JSA \\
    Intraoral finding localization & 20 & 20 & S & IO & finding-box recall at IoU $\geq0.5$ \\
    \addlinespace[2pt]
    \multicolumn{6}{@{}l}{\emph{Modality and position (190 rows)}} \\
    Full-mouth-series position & 35 & 35 & S & PA, PAN & normalized label exact match \\
    Radiograph modality identification & 140 & 539 & S/MI/MM & BW, PA, PAN & label exact / types and type-count JSA \\
    Intraoral view identification & 15 & 15 & S & IO & normalized label exact match \\
    \addlinespace[2pt]
    \multicolumn{6}{@{}l}{\emph{Cross-input reasoning (210 rows)}} \\
    Cross-radiograph comparison & 170 & 731 & MI/MM & BW/PA/PAN, mixed & tooth-set/token $F_1$ / tooth--image JSA \\
    Radiograph--intraoral evidence synthesis & 20 & 40 & MM & PAN/PA + IO & tooth-set $F_1$; token-$F_1$ fallback \\
    Orthodontic claim qualification & 20 & 60 & MM & PAN, CEPH, IO & tooth-set $F_1$; token-$F_1$ fallback \\
    \addlinespace[2pt]
    \multicolumn{6}{@{}l}{\emph{Report generation (135 rows)}} \\
    Whole-image report & 45 & 45 & S & BW, PA, PAN & ROUGE-L \\
    Open clinical synthesis & 45 & 45 & S & BW, PA, PAN & token $F_1$ \\
    Per-tooth report & 45 & 45 & S & BW, PA, PAN & ROUGE-L \\
    \addlinespace[2pt]
    \multicolumn{6}{@{}l}{\emph{Tooth identity (540 rows)}} \\
    Tooth identity from a marked region & 180 & 458 & S/MI/MM & BW, PA, PAN & tooth-set exact / per-image ID JSA \\
    Highlighted-tooth identification & 180 & 436 & S/MI/MM & BW, PA, PAN & tooth-set exact / per-image ID JSA \\
    Neighboring-tooth discrimination & 180 & 443 & S/MI/MM & BW, PA, PAN & selected-option accuracy \\
    \addlinespace[2pt]
    \multicolumn{6}{@{}l}{\emph{Tooth numbering (390 rows)}} \\
    Cross-radiograph numbering correction & 180 & 432 & MI/MM & BW/PA/PAN, mixed & tooth-set $F_1$ / cross-view ID JSA \\
    Radiograph--photo numbering transfer & 25 & 75 & MM & PAN/PA + IO & tooth-set $F_1$ \\
    Per-image numbering correction & 185 & 451 & S/MI/MM & BW, PA, PAN & tooth-set $F_1$ / per-image ID JSA \\
    \midrule
    \textbf{Total} & \textbf{3,000} & \textbf{7,797} & \multicolumn{3}{l@{}}{\textbf{825 S / 1,040 MI / 1,135 MM}} \\
    \multicolumn{6}{@{}l@{}}{\textbf{5,314 unique input images; 29 task types}} \\

\end{longtable}
\endgroup

\FloatBarrier

\begin{table}[t]
  \centering
  \caption{\textbf{\bench evaluation set.} The 3,000 examples span nine task families
  across S, MI, and MM settings. Exact targets use deterministic metrics;
  structured multi-input targets use joint semantic accuracy (JSA), with
  IoU $\geq0.5$ for boxes; reports use content-overlap metrics.
  Detailed task composition and scoring appear in
  \cref{tab:bench_detailed,sec:app:benchcomp}.}
  \label{tab:bench}
  \normalsize
  \setlength{\tabcolsep}{5pt}
  \begin{tabular}{@{}l r l@{}}
    \toprule
    Family & Rows & Signal \\
    \midrule
    Localization & 810 & IoU recall / JSA \\
    Report generation & 135 & ROUGE-L / token $F_1$ \\
    Bone assessment & 125 & severity/distribution; choice \\
    Tooth identity & 540 & tooth-set exact / choice / JSA \\
    Closed QA & 380 & closed-answer proxy / choice / JSA \\
    \midrule
    Tooth numbering & 390 & tooth-set $F_1$ / JSA \\
    Counting & 220 & count/status agreement / JSA \\
    Modality \& position & 190 & exact label / JSA \\
    Cross-input & 210 & tooth-set/token $F_1$ / JSA \\
    \textbf{Total} & \textbf{3,000} & \textbf{29 tasks} \\
    \bottomrule
  \end{tabular}
\end{table}

Each family uses a scoring rule matched to its output
(\cref{tab:bench_detailed}). Choices and labels use exact matching;
tooth sets use exact match or $F_1$. Counts, eruption status, and bone
severity/distribution use agreement over the requested fields. Closed QA
uses yes/no or numeric matching, with token-$F_1$ fallback.
Whole-image and per-tooth reports use ROUGE-L, while open clinical synthesis
uses token $F_1$.

Localization uses box recall at IoU $\geq0.5$, with tooth-ID matching
for requested/all-visible teeth and greedy one-to-one matching otherwise.
Image-bound joint targets use joint semantic accuracy (JSA): all requested
fields must be correct, including tooth IDs, image IDs, sets, counts, and
boxes. Boxes require IoU $\geq0.5$; lesion boxes use maximum-cardinality
one-to-one matching within each image. Extra or missing fields and duplicate
set entries fail JSA; empty targets require empty outputs. Coordinates use
positive-area boxes normalized to 0--1000.

On the same 810 grounding questions, question-averaged precision,
recall, and $F_1$ are 93.8, 84.7, and 87.0 for \ours, compared with 34.2,
21.3, and 24.5 for GPT-5.6 Sol, respectively. Matching follows the
task-specific identity and source-view requirements at IoU $\geq0.5$;
unmatched or duplicate predictions count as false positives. Each metric
is computed per question and then averaged.

The Overall score summarizes task coverage rather than a single accuracy
measure. Each family and S/MI/MM score is the mean of its per-question
scores. Overall averages all 3,000 questions, including cross-input reasoning.
The report-generation family therefore contributes 4.5\% of Overall:
3.0\% from 90 ROUGE-L questions and 1.5\% from 45 token-$F_1$ questions.

\paragraph{Clinical text-output audit.}
\Cref{tab:clinical-audit} compares automatic scores with blinded expert
ratings on the same sampled outputs. Spearman's $\rho$ between automatic
scores and clinical ratings is 0.972 across the 240 report outputs scored
with ROUGE-L and 0.903 across the 120 synthesis outputs scored with token
$F_1$. The automatic and clinical averages both rank \ours first among
the 12 audited models. These results support positive
association between the metrics and clinical ratings on the audited subset.

\begin{table}[!htbp]
  \centering
  \renewcommand{\thetable}{F1}
  \caption{\textbf{Blinded clinical audit of report generation.}
  Thirty of the 135 report-generation questions were randomly sampled:
  ten each for whole-image reports, per-tooth reports, and clinical synthesis.
  The same questions were evaluated for all 12 models in \cref{tab:devbench},
  yielding 360 outputs.
  Four clinical experts rated the outputs, with one expert per output;
  model identities were hidden and presentation order was randomized.
  Clinical scores use a five-point scale (5: completely correct;
  3: partially correct; 1: completely incorrect).
  ROUGE-L and token $F_1$ are scaled to 0--100 and cover 20 report questions
  and 10 synthesis questions per model, respectively. Avg. columns average
  all 30 questions, giving these two groups weights of 2:1.
  Bold marks the highest score in each column.}
  \label{tab:clinical-audit}
  \addtocounter{table}{-1}
  \small
  \setlength{\tabcolsep}{2.5pt}
  \renewcommand{\arraystretch}{1.05}

  \begin{tabularx}{\linewidth}{l*{6}{C}}
    \toprule
    & \multicolumn{2}{c}{Reports} & \multicolumn{2}{c}{Clinical synthesis}
    & \multicolumn{2}{c}{All 30 questions} \\
    \cmidrule(lr){2-3}\cmidrule(lr){4-5}\cmidrule(lr){6-7}
    Model & ROUGE-L & Clinical & Token $F_1$ & Clinical & Auto Avg. & \mbox{Clinical Avg.} \\
    \midrule
    \hlrow\textbf{\ours} & \best{58.46} & \best{3.10} & \best{61.90} & \best{3.50} & \best{59.61} & \best{3.23} \\
    GPT-5.6 Sol & 23.28 & 2.55 & 26.81 & 2.30 & 24.46 & 2.47 \\
    Gemini 3.1 Pro & 23.70 & 2.60 & 24.61 & 2.10 & 24.01 & 2.43 \\
    Claude Opus 5 & 23.48 & 2.35 & 21.49 & 2.50 & 22.82 & 2.40 \\
    Muse Glimmer-30B & 22.21 & 1.75 & 21.05 & 2.20 & 21.82 & 1.90 \\
    Qwen3.6-35B-A3B & 15.44 & 1.95 & 9.56 & 1.50 & 13.48 & 1.80 \\
    \nbase{} base & 13.97 & 1.65 & 12.33 & 1.70 & 13.43 & 1.67 \\
    MedGemma 1.5-4B & 13.01 & 1.70 & 12.28 & 1.70 & 12.76 & 1.70 \\
    InternVL3.5-30B-A3B & 12.98 & 1.55 & 12.28 & 1.70 & 12.75 & 1.60 \\
    LLaVA-Med & 11.60 & 1.20 & 13.76 & 1.60 & 12.32 & 1.33 \\
    MedVLM-R1 & 0.63 & 1.00 & 4.96 & 1.00 & 2.08 & 1.00 \\
    HealthGPT-XL32 & 1.35 & 1.25 & 0.72 & 1.50 & 1.14 & 1.33 \\
    \bottomrule
  \end{tabularx}
\end{table}

\paragraph{Evaluation protocol.}\label{sec:app:eval}
The
closed-ended split reports accuracy for teeth, pathology, treatment, bone,
summary, and overall performance. Primary evaluation uses fixed decoding and
task-specific length limits. Each
run stores the model identifier, prompt, decoding parameters, prediction, and
scorer version. Localization follows the task-specific matching rules
above. Proprietary-model evaluations use dated
model identifiers, identical prompts, and the same scorer implementations.
The open-ended split follows the original
LLM-as-a-judge protocol: Gemini 3.7 Flash~\citep{gemini37flash2026} receives the benchmark's nine-example
few-shot prompt together with the question, reference answer, and prediction,
and assigns a score from 0 to 1. The prompt construction, score levels, and
aggregation otherwise follow the
original protocol~\citep{mmoral2025}.
Each proprietary model is evaluated in three independent complete calls for
each MMOral split and a 1,000-example \bench subset;
\cref{tab:api-repeatability} reports the individual scores and their sample
variation. Table~\ref{tab:devbench} reports first-pass scores.

\begin{table}[t]
  \centering
  \caption{\textbf{Repeatability of proprietary-model evaluations.}
  MMOral Closed cells show correct/491 with accuracy in parentheses. Open uses
  Gemini 3.7 Flash under the benchmark's original nine-example few-shot rubric
  on 578 questions and reports the mean 0--1 score as a percentage.
  The 1,000-example \bench subset uses the unweighted
  nine-family macro. Summary statistics use the unrounded scorer outputs.
  SD and $s^2$ are the sample standard deviation and variance over three
  independent complete API calls; Range is max--min.}
  \label{tab:api-repeatability}
  \normalsize
  \renewcommand{\arraystretch}{1.08}
  \setlength{\tabcolsep}{3pt}
  \begin{tabular*}{\linewidth}{@{\extracolsep{\fill}}llcccccc@{}}
    \toprule
    Model & Split & Run 1 & Run 2 & Run 3 & Mean $\pm$ SD & $s^2$ & Range \\
    \midrule
    \multicolumn{8}{@{}l}{\emph{MMOral-OPG-Bench}} \\
    \addlinespace[2pt]
    \multirow{2}{*}{GPT-5.6 Sol}
      & Closed & \makecell{304/491\\(61.9)} & \makecell{293/491\\(59.7)} & \makecell{306/491\\(62.3)} & 61.30 $\pm$ 1.43 & 2.03 & 2.65 \\
      & Open   & 64.7 & 59.0 & 59.0 & 60.90 $\pm$ 3.29 & 10.81 & 5.73 \\
    \addlinespace[2pt]
    \multirow{2}{*}{Gemini 3.1 Pro}
      & Closed & \makecell{276/491\\(56.2)} & \makecell{289/491\\(58.9)} & \makecell{269/491\\(54.8)} & 56.62 $\pm$ 2.07 & 4.27 & 4.07 \\
      & Open   & 65.4 & 59.5 & 65.9 & 63.60 $\pm$ 3.55 & 12.61 & 6.35 \\
    \addlinespace[2pt]
    \multirow{2}{*}{Claude Opus 5}
      & Closed & \makecell{282/491\\(57.4)} & \makecell{284/491\\(57.8)} & \makecell{244/491\\(49.7)} & 54.99 $\pm$ 4.59 & 21.07 & 8.15 \\
      & Open   & 58.7 & 64.4 & 54.9 & 59.30 $\pm$ 4.78 & 22.80 & 9.49 \\
    \addlinespace[4pt]
    \multicolumn{8}{@{}l}{\emph{\bench macro (1,000-example subset)}} \\
    \addlinespace[2pt]
    GPT-5.6 Sol    & Overall & 26.63 & 30.55 & 32.47 & 29.88 $\pm$ 2.98 & 8.86 & 5.84 \\
    Gemini 3.1 Pro & Overall & 19.81 & 24.62 & 17.46 & 20.63 $\pm$ 3.65 & 13.34 & 7.17 \\
    Claude Opus 5  & Overall & 27.34 & 21.10 & 30.17 & 26.20 $\pm$ 4.64 & 21.51 & 9.06 \\
    \bottomrule
  \end{tabular*}
\end{table}

\subsection{External COde evaluation}
\label{sec:app:code}

We evaluate six-class anomaly classification on the external COde
dataset~\citep{lv2026code}. We follow the original task definition: the model
receives the available demographics, chief complaint, radiographs, and
intraoral photographs and predicts one of six anomaly categories. We report
accuracy, weighted precision, and weighted $F_1$.

\begin{table}[t]
  \centering
  \caption{\textbf{Six-class anomaly classification on COde (\%).}
  We follow the task definition and metrics of the original study:
  accuracy, weighted precision (wP), and weighted $F_1$ (w$F_1$).
  All rows use the complete evaluation set; only the two marked reference
  models were fine-tuned on COde. $^\dagger$ denotes
  COde-fine-tuned results reported by \citet{lv2026code}. Best and
  second-best values are bolded and underlined.  All other models were evaluated
  zero-shot, including our model \ours. \ours not only achieved the best zero-shot
  accuracy, but also outperformed the 3B model fine-tuned on the reference dataset.}
  \label{tab:code}
  \normalsize
  \setlength{\tabcolsep}{4pt}
  \begin{tabularx}{\linewidth}{L c r r r}
    \toprule
    Model & Params & Accuracy & wP & w$F_1$ \\
    \midrule
    \nbase{} base
      & 26B & 52.04 & 62.97 & 49.56 \\
    \hlrow\textbf{\ours (zero-shot)}
      & 26B & \nd{76.63} & \nd{80.24} & \nd{76.35} \\
    \midrule
    \multicolumn{5}{l}{\emph{COde-fine-tuned reference models}} \\
    Qwen-VL-7B$^\dagger$
      & 7B & \best{78.92} & \best{85.06} & \best{79.39} \\
    Qwen-VL-3B$^\dagger$
      & 3B & 74.90 & 79.97 & 76.19 \\
    \midrule
    \multicolumn{5}{l}{\emph{Medical and dental vision-language models}} \\
    MedVLM-R1~\citep{medvlmr1_2025}
      & 2B & 31.79 & 34.54 & 25.90 \\
    MedGemma 1.5-4B~\citep{medgemma15_4bit2026}
      & 4B & 27.77 & 46.64 & 25.15 \\
    LLaVA-Med~\citep{llavamed2023}
      & 7B & 26.83 & 56.12 & 21.72 \\
    HealthGPT-XL32~\citep{healthgpt2025}
      & 32B & 17.96 & 19.55 & 15.50 \\
    \midrule
    \multicolumn{5}{l}{\emph{General open models}} \\
    Muse Glimmer-30B~\citep{museglimmer30b2026}
      & 30B & 57.33 & 50.51 & 53.01 \\
    InternVL3.5-30B-A3B~\citep{internvl35_30ba3b2025}
      & 30B & 47.85 & 63.21 & 47.02 \\
    Qwen3.6-35B-A3B~\citep{qwen36_35ba3b2026}
      & 35B & 46.01 & 58.21 & 42.50 \\
    \midrule
    \multicolumn{5}{l}{\emph{Frontier proprietary models}} \\
    GPT-5.6 Sol~\citep{gpt56sol2026}
      & \na & 65.14 & 70.47 & 63.74 \\
    Gemini 3.1 Pro~\citep{gemini31pro2026}
      & \na & 53.93 & 68.77 & 51.71 \\
    Claude Opus 5~\citep{claudeopus5_2026}
      & \na & 51.65 & 57.73 & 49.20 \\
    \bottomrule
  \end{tabularx}
\end{table}

\ours was not fine-tuned on COde. It reaches 76.63\% accuracy and 76.35\%
weighted $F_1$, matching the COde-fine-tuned 3B reference model and approaching
the fine-tuned 7B model. All rows use the complete 1,793-example evaluation set.

\clearpage

\section{Experimental Setup}
\label{sec:app:setup}

\subsection{Evaluation sets}
For comparison with specialist models, we use two shared held-out image sets
for five-class dental-image modality recognition and PA/BW classification
within full-mouth series. We also evaluate end-to-end tooth numbering on 170
cases containing 849 boxes.

MMOral uses FDI tooth identifiers, whereas
\ours is trained with Universal numbers. We therefore apply a fixed
FDI-to-Universal translation to every \ours variant before inference.

\subsection{Comparison models}
For MMOral and \bench, every model that we evaluate directly receives
the same case inputs, task content, and answer schema. We save each raw prediction before
normalization and apply the same scorer implementation to all models.
Published results are included only when the benchmark and metric match ours
exactly.

The specialist comparisons use task-specific production models for modality
recognition, PA/BW classification, and tooth numbering. Only the final
DC-RL-trained \ours checkpoint is included. Test-set sizes and metrics are
specified in \cref{tab:specialist}.

\subsection{Inference and scoring}

Locally hosted models use the fixed decode saved with each evaluation:
MMOral uses temperature 0.1, repetition penalty 1.05, and a fixed seed, while
the task benchmarks use greedy decoding with task-specific output-length
limits. The proprietary models are evaluated in separate API calls using the
default reasoning setting. Repeatability settings are given in
\cref{sec:app:eval}.

The MMOral closed-ended split uses inclusive accuracy for each clinical
dimension and for the overall score. \bench uses the task-specific
scorers in \cref{sec:app:benchcomp}. Image-bound answers identify inputs as
IMG1, IMG2, etc.; all models receive the same answer schema. Parsing
normalizes IDs and field aliases without consulting references, accepting
structured answers or supported image-labelled prose. Missing or unparseable
required fields receive zero under the task's scoring rule.

\begin{table}[!htbp]
  \centering
  \caption{\textbf{Parsing failures and ranking sensitivity.}
  Starting from the saved predictions in \cref{tab:devbench}, only parsing
  failures receive up to three additional independent generations at
  temperature 0.5 with the same input and system prompt. All models use the same parser, retry cap,
  and stopping rule: retain the first parseable answer without consulting
  references; unrecovered failures retain their failure score. Counts use
  $N=3{,}000$ examples; first-pass and retry scores both average these same 3,000 questions,
  with rankings computed from the resulting scores.
  \Cref{tab:devbench} reports first-pass scores. \ours remains first,
  with Overall changing from 73.53 to 73.66.}
  \label{tab:parsing-sensitivity}
  \small
  \setlength{\tabcolsep}{2pt}
  \renewcommand{\arraystretch}{1.05}

  \begin{tabularx}{\linewidth}{lcc*{3}{C}}
    \toprule
    Model & \makecell{First-pass failures\\$n/N$ (\%) $\downarrow$}
    & \makecell{After $\leq3$ retries\\$n/N$ (\%) $\downarrow$}
    & \makecell{First-pass\\score} & \makecell{Retry\\score}
    & \makecell{Rank\\first $\to$ retry} \\
    \midrule
    \nbase{} base & 39/3000 (1.30\%) & 1/3000 (0.03\%) & 18.60 & 19.20 & $6\to 5$ \\
    \hlrow\textbf{\ours} & 4/3000 (0.13\%) & 0/3000 (0.00\%) & 73.53 & 73.66 & $1\to 1$ \\
    LLaVA-Med & 83/3000 (2.77\%) & 8/3000 (0.27\%) & 8.23 & 8.80 & $11\to 11$ \\
    MedVLM-R1 & 95/3000 (3.17\%) & 8/3000 (0.27\%) & 6.15 & 6.93 & $12\to 12$ \\
    MedGemma 1.5-4B & 74/3000 (2.47\%) & 2/3000 (0.07\%) & 15.79 & 16.62 & $8\to 8$ \\
    HealthGPT-XL32 & 22/3000 (0.73\%) & 3/3000 (0.10\%) & 13.82 & 13.93 & $9\to 10$ \\
    Qwen3.6-35B-A3B & 12/3000 (0.40\%) & 0/3000 (0.00\%) & 17.30 & 17.43 & $7\to 7$ \\
    InternVL3.5-30B-A3B & 62/3000 (2.07\%) & 0/3000 (0.00\%) & 13.10 & 14.13 & $10\to 9$ \\
    Muse Glimmer-30B & 10/3000 (0.33\%) & 0/3000 (0.00\%) & 37.24 & 37.40 & $2\to 2$ \\
    GPT-5.6 Sol & 6/3000 (0.20\%) & 0/3000 (0.00\%) & 36.00 & 36.07 & $3\to 3$ \\
    Gemini 3.1 Pro & 10/3000 (0.33\%) & 0/3000 (0.00\%) & 18.71 & 18.90 & $5\to 6$ \\
    Claude Opus 5 & 8/3000 (0.27\%) & 0/3000 (0.00\%) & 28.52 & 28.67 & $4\to 4$ \\
    \bottomrule
  \end{tabularx}
\end{table}

We compute 95\% confidence intervals using case-level bootstrap resampling,
with all inputs from the same case kept together. Paired system comparisons
reuse the same bootstrap samples. We apply Holm correction to the prespecified
ablation comparisons.

\subsection{Ablation design}

The main ablation series uses the 26B backbone and contains eleven variants:
the base model, SFT without both grounding and reasoning traces,
SFT without grounding, SFT without reasoning traces, full SFT,
correctness-only RL, DC-RL without grounding reward $g$, without evidence
reward $e$, without spatial consistency $s$, without format reward $f$,
and full DC-RL. The grounding ablation removes
coordinates from the training targets, while the reasoning ablation removes
supported reasoning traces and retains the corresponding answers. All other
data and optimization settings are kept fixed.

All RL variants start from the same full-SFT checkpoint and use the same
records, data order, random seeds, optimizer, rollout configuration, and
number of training steps. The matched control removes every contribution from
spatial consistency: it removes the topology mixture from identity-aware tooth
grounding and disables the capped topology branch when reference geometry is
unavailable, while leaving the coefficient of absolute grounding,
evidence, and format unchanged. The exact control is defined in \cref{sec:app:rl}.
Correctness-only RL uses $r=c$; the $g$, $e$, and $f$ ablations remove only
the named reward term.

A second ablation series uses Qwen2.5-VL-7B, the backbone used by OralGPT. It
includes the base model, full SFT, and full DC-RL using the same training data and
schedule. This experiment tests whether the proposed data and reinforcement
learning procedure transfer across model scale rather than being specific to
the 26B backbone.

\FloatBarrier

\section{Additional Results}
\label{sec:app:results}

\subsection{MMOral-OPG-Bench}
\label{sec:app:results:mmoral}

DC-RL raises closed-split accuracy from 65.4\% after full SFT
to 71.5\%, a 6.1-point gain with a paired 95\% interval of [3.3, 9.0]. Both
variants use the same backbone, 491 questions, decode, and scorer.
DC-RL improves all five closed clinical dimensions over SFT and gives the best
listed result for teeth, pathology, and bone. It scores 71.0\% for teeth,
66.2\% for pathology, and 73.2\% for treatment. Its bone and summary scores
are 76.7\% and 67.7\%. The corresponding gains over SFT are 5.9, 5.4, 0.7,
9.3, and 3.2 points, so the overall gain is not driven by a single category.

\begin{table}[!htbp]
  \centering
  \caption{\textbf{MMOral-OPG-Bench Open split under different judges.}
  The same saved predictions are rescored with the reference answers,
  nine-example rubric, and aggregation unchanged. Scores are percentages;
  bold indicates the best result under each judge. \ours ranks first under
  all three judges.}
  \label{tab:judge-sensitivity}
  \small
  \setlength{\tabcolsep}{3pt}
  \renewcommand{\arraystretch}{1.05}

  \begin{tabularx}{\linewidth}{l*{3}{C}}
    \toprule
    Model & Gemini 3.7 Flash & GPT-5.6 Sol & Claude Opus 5 \\
    \midrule
    \nbase{} base & 61.30 & 57.06 & 66.24 \\
    \hlrow\textbf{\ours} & \best{75.10} & \best{72.14} & \best{78.45} \\
    \midrule
    \multicolumn{4}{l}{\emph{Medical and dental vision-language models}} \\
    LLaVA-Med & 52.30 & 49.37 & 58.23 \\
    MedVLM-R1 & 42.30 & 37.66 & 47.20 \\
    MedGemma 1.5-4B & 45.20 & 41.77 & 47.70 \\
    HealthGPT-XL32 & 46.70 & 47.59 & 45.58 \\
    \midrule
    \multicolumn{4}{l}{\emph{General open models}} \\
    Qwen3.6-35B-A3B & 57.50 & 52.11 & 62.04 \\
    InternVL3.5-30B-A3B & 58.40 & 54.74 & 61.24 \\
    Muse Glimmer-30B & 50.10 & 51.00 & 52.13 \\
    \midrule
    \multicolumn{4}{l}{\emph{Frontier proprietary models}} \\
    GPT-5.6 Sol & 60.90 & 56.81 & 67.69 \\
    Gemini 3.1 Pro & 63.60 & 57.53 & 61.88 \\
    Claude Opus 5 & 59.30 & 60.07 & 62.67 \\
    \bottomrule
  \end{tabularx}
\end{table}

\subsection{Effect of DC-RL}
\label{sec:app:results:rl}

The displayed input-setting scores show the same overall progression.
MI rises from 62.3\% after SFT to 63.0\% without spatial consistency and
73.6\% with the full reward; MM rises from 61.0\% to 61.8\% and then 71.4\%.
The cross-benchmark Overall score rises from 66.4\% after SFT to 67.7\%
without spatial consistency and 73.4\% with the full reward.
On a 1,000-example analysis subset,
full DC-RL corrects geometry without changing an already correct clinical answer
on 16.6\% of paired records. It corrects both answer and geometry on
another 8.4\%. Correct-answer regressions occur on 2.0\%, and
unsupported spatially plausible predictions occur on 0.4\%.
The low regression rate is consistent with the multiplicative gate. A sampled
prediction receives no geometric credit after a wrong clinical decision.
Spatial shaping therefore concentrates on predictions that first satisfy the
task's correctness rule.

In a 1,000-case analysis, adjacent-tooth box errors fell from 180
with SFT to 97 with DC-RL, a 46.1\% relative reduction.

\begin{table}[!htbp]
  \centering
  \caption{\textbf{Evidence attribution across RL checkpoints.}
  Both arms share the full-SFT initialization, data, seeds, optimizer settings,
  and RL budget; only evidence reward $e$ differs. Checkpoints denote fractions
  of planned RL steps, evaluated on the same held-out MI/MM cases pooled
  together. Attribution is determined by parsing predicted tooth and
  source-view IDs. Rates use assessable evidence items: wrong-tooth requires
  an interpretable tooth ID; wrong-view additionally requires correct tooth
  attribution and an interpretable source-view ID, accepting any
  reference-supported view. Final rates are lower with $e$.
  Bold and underline mark the lowest and second-lowest rates in each column.}
  \label{tab:evidence-attribution}
  \small
  \setlength{\tabcolsep}{3pt}
  \renewcommand{\arraystretch}{1.05}

  \begin{tabularx}{\linewidth}{l*{4}{C}}
    \toprule
    & \multicolumn{2}{c}{DC-RL w/o $e$} & \multicolumn{2}{c}{DC-RL w/ $e$} \\
    \cmidrule(lr){2-3}\cmidrule(lr){4-5}
    RL checkpoint & \makecell{Wrong-tooth\\(\%) $\downarrow$}
    & \makecell{Wrong-view\\(\%) $\downarrow$}
    & \makecell{Wrong-tooth\\(\%) $\downarrow$}
    & \makecell{Wrong-view\\(\%) $\downarrow$} \\
    \midrule
    0\% (shared SFT start) & 22.5 & 18.7 & 22.5 & 18.7 \\
    25\% & 20.0 & 19.4 & 16.4 & 14.7 \\
    50\% & \nd{18.3} & 17.1 & 16.8 & \nd{10.3} \\
    75\% & 19.1 & \best{16.2} & \nd{11.1} & 11.0 \\
    \hlrow 100\% (final) & \best{17.3} & \nd{16.8} & \best{9.0} & \best{6.9} \\
    \bottomrule
  \end{tabularx}
\end{table}

\subsection{Comparison with specialist models}
\label{sec:results:specialist}

\begin{table}[t]
  \centering
  \caption{\textbf{Comparison with specialist models (\%).} The specialist
  systems are task-specific production models, and \ours is the final
  DC-RL-trained checkpoint. FMX denotes a full-mouth series; PA and BW denote
  periapical and bitewing radiographs. $\Delta$ is the percentage-point
  difference, \ours minus the specialist model. The end-to-end tooth-numbering
  metric is measured on 170 cases containing 849 boxes.}
  \label{tab:specialist}
  \normalsize
  \setlength{\tabcolsep}{4pt}
  \begin{tabularx}{\linewidth}{@{}>{\raggedright\arraybackslash}X >{\raggedleft\arraybackslash}p{0.15\linewidth} >{\raggedright\arraybackslash}p{0.18\linewidth} r r r@{}}
    \toprule
    Task & Test items & Metric & Specialist & \ours & $\Delta$ \\
    \midrule
    Five-class modality recognition
      & 44,346 images & Accuracy & \best{99.58} & 98.29 & $-1.29$ \\
    FMX PA/BW classification
      & 20,970 images & Accuracy & 98.71 & \best{99.82} & $+1.11$ \\
    End-to-end tooth numbering
      & \makecell[r]{170 cases\\849 boxes} & $F_1$ at IoU $\geq 0.1$ & \best{97.4} & 95.3 & $-2.1$ \\
    \bottomrule
  \end{tabularx}
\end{table}

We compare the final \ours checkpoint with
specialist models for dental-image modality recognition, FMX PA/BW
classification, and end-to-end tooth numbering. These comparisons assess
narrow task performance and are not controlled backbone ablations.

\Cref{tab:specialist} compares the final \ours checkpoint with our in-house specialist
models on three tasks. On the shared 44,346-image set, five-class
modality accuracy is 98.29\%, compared with 99.58\% for the specialist model.
On the shared 20,970-image FMX set, \ours reaches 99.82\% PA/BW accuracy,
1.11 points above the specialist model. End-to-end tooth-numbering $F_1$ is
95.3\% for \ours and 97.4\% for the specialist model on 170 cases containing
849 boxes.

We additionally evaluate external transfer to COde~\citep{lv2026code}.
Without fine-tuning on COde, \ours reaches 76.63\% accuracy and 76.35\%
weighted $F_1$, matching the performance of the in-domain fine-tuned model
(\cref{tab:code}).

\subsection{Ablations}
\label{sec:app:results:ablation}

Full SFT improves over the untrained 26B base on every aggregate metric. Closed
accuracy increases from 46.4\% to 65.4\%, and the open score
increases from 61.3\% to 72.2\%. The \bench Overall score rises
from 18.6\% to 64.0\%.
SFT without grounding or graph-traced reasoning reaches 32.8 Overall,
a 14.2-point gain over base; adding both raises it by a further 31.2 points.
The unseen-question-style subset contains 669 questions (22.3\%). SFT improves
over base across all nine families on this subset, by 36.4 points on average;
grounding gains the most (65.0) and modality recognition the least (4.3).
Removing grounding lowers the closed, open, and Overall scores by
8.8, 7.1, and 24.5 points.
The corresponding losses on S, MI, and MM are 21.0, 25.5, and 26.2
points. Coordinates therefore provide the direct supervision needed to
attach findings to image regions.
Removing supported reasoning traces also reduces all three aggregate scores.
The losses are 4.7 points closed, 10.3 points open, and
12.9 points on \bench Overall; S, MI, and MM fall by 8.4, 14.2, and
15.1 points, respectively.

The reinforcement-learning ablation isolates the contribution of spatial
consistency. Relative to full SFT, DC-RL without spatial consistency improves
MMOral closed accuracy and \bench Overall, while the
MMOral open score changes by $-0.3$ point. The full reward improves every
measure again and is the best 26B variant.
Compared with the no-spatial control, full DC-RL gains 1.2, 10.6, and
9.6 points on S, MI, and MM, respectively. Removing $e$ lowers these scores
by 1.7, 7.0, and 7.5 points. Correctness-only RL reaches 66.2 Overall;
removing $g$, $e$, or $f$ gives 69.0, 67.8, or 71.3, compared with 73.5
for full DC-RL.

The same ordering transfers to Qwen2.5-VL-7B. Full SFT improves its MMOral closed,
open, and \bench Overall scores by 28.7, 22.8, and
38.9 points. Full DC-RL adds another 2.2, 3.6, and
2.8 points.
The 7B DC-RL model improves S, MI, and MM by 2.4, 3.3, and 2.7 points
over 7B SFT. Its cross-benchmark Overall score rises from 23.8\% at base to
56.1\% after SFT and 59.0\% after DC-RL.
Relative to OralGPT (11.8 on \bench Overall), Qwen full SFT gains
13.6 points on MMOral Closed and 40.3 on \bench Overall
(\cref{tab:mmoral,tab:ablation}).

\FloatBarrier

\begin{table}[!htb]
  \centering
  \caption{\textbf{Sensitivity to reward weights.}
  Each setting changes one parameter while keeping the others fixed.
  Scores follow \cref{tab:devbench}; Overall ranges from 72.6 to 74.2,
  exceeding full SFT (64.0) in every setting. The shaded row is the default.
  Bold and underline indicate the best and second-best scores in each column.}
  \label{tab:reward-sensitivity}
  \small
  \setlength{\tabcolsep}{3pt}
  \renewcommand{\arraystretch}{1.05}

  \begin{tabularx}{\linewidth}{l*{8}{C}}
    \toprule
    & \multicolumn{4}{c}{Reward-weight settings}
    & \multicolumn{4}{c}{\bench results $\uparrow$} \\
    \cmidrule(lr){2-5}\cmidrule(lr){6-9}
    Setting & $\lambda_g$ & $\lambda_e$ & $\mu$ & $\alpha$
    & S & MI & MM & Overall \\
    \midrule
    \hlrow Default & 0.35 & 0.15 & 0.050 & 0.10 & 76.4 & \best{73.6} & 71.4 & \nd{73.5} \\
    Lower $\lambda_g$ & 0.20 & 0.15 & 0.050 & 0.10 & 75.0 & 72.6 & 71.3 & 72.8 \\
    Higher $\lambda_g$ & 0.50 & 0.15 & 0.050 & 0.10 & \best{77.7} & 73.2 & \best{72.6} & \best{74.2} \\
    Lower $\lambda_e$ & 0.35 & 0.05 & 0.050 & 0.10 & 76.8 & 72.2 & 70.0 & 72.6 \\
    Higher $\lambda_e$ & 0.35 & 0.25 & 0.050 & 0.10 & 75.7 & \nd{73.4} & \nd{71.6} & 73.3 \\
    Lower $\mu$ & 0.35 & 0.15 & 0.025 & 0.10 & \nd{77.1} & 72.2 & 71.2 & 73.2 \\
    Higher $\mu$ & 0.35 & 0.15 & 0.075 & 0.10 & 76.7 & 72.5 & 70.8 & 73.0 \\
    Lower $\alpha$ & 0.35 & 0.15 & 0.050 & 0.05 & 76.1 & 72.2 & 71.2 & 72.9 \\
    Higher $\alpha$ & 0.35 & 0.15 & 0.050 & 0.15 & 75.8 & 72.7 & 71.5 & 73.1 \\
    \bottomrule
  \end{tabularx}
\end{table}

\begin{figure}[!htb]
  \centering
  \includegraphics[width=\linewidth]{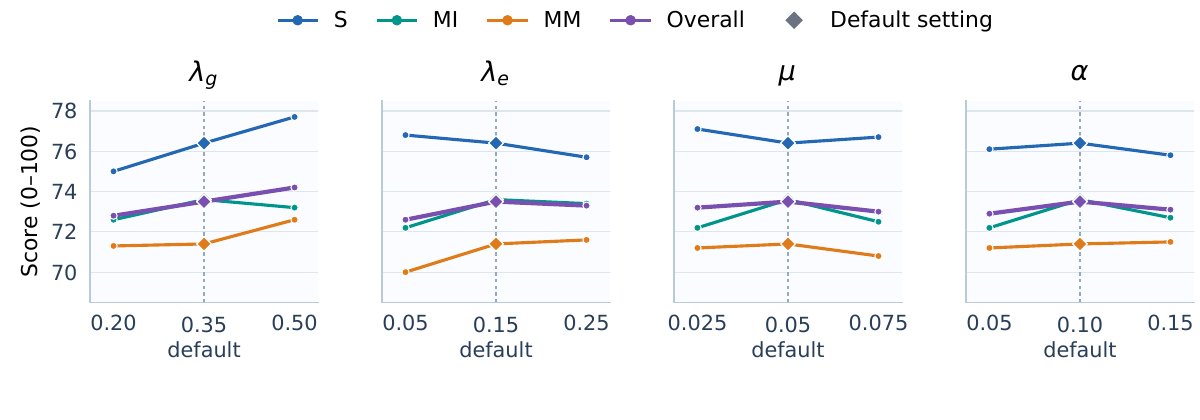}
  \caption{\textbf{Local sensitivity to reward weights.}
  Lines connect the measured settings in \cref{tab:reward-sensitivity};
  diamonds mark the default. Relative to the default, changes are at most
  approximately 1.4 points for S, MI, and MM, and 0.9 for Overall, indicating limited
  sensitivity over the tested ranges.}
  \label{fig:reward-sensitivity}
\end{figure}
\FloatBarrier

\begin{table}[!htb]
  \centering
  \caption{\textbf{Joint versus per-view supervision.}
  Per-view and joint variants use the same 10\% of training cases, with
  matched initialization, image exposure, and budget within each stage.
  Evaluation uses identical inputs on MMOral-comparable tasks and their MI/MM extensions.
  Loc. is identity-aware, same-view localization $F_1$ at IoU $\geq 0.5$;
  Ident. is tooth-set $F_1$. Localization and identification use task-macro
  averages; MMOral Closed reports accuracy (\%).}
  \label{tab:joint-supervision}
  \footnotesize
  \setlength{\tabcolsep}{3pt}
  \renewcommand{\arraystretch}{1.05}

  \begin{tabularx}{\linewidth}{>{\raggedright\arraybackslash}p{0.245\linewidth}>{\raggedright\arraybackslash}p{0.12\linewidth}*{5}{C}}
    \toprule
    Training stage & Training inputs & MMOral
    & \multicolumn{2}{c}{Single-image (S)}
    & \multicolumn{2}{c}{Cross-input (MI/MM)} \\
    \cmidrule(lr){4-5}\cmidrule(lr){6-7}
    & & \footnotesize Closed $\uparrow$ & \mbox{\footnotesize Loc. $F_1\!\uparrow$} & \mbox{\footnotesize Ident. $F_1\!\uparrow$}
    & \mbox{\footnotesize Loc. $F_1\!\uparrow$} & \mbox{\footnotesize Ident. $F_1\!\uparrow$} \\
    \midrule
    Gemma 4 26B-A4B base & No post-training & 46.4 & 9.8 & 17.2 & 6.7 & 11.5 \\
    \midrule
    SFT & Per-view & 54.4 & 60.4 & 65.3 & 44.5 & 49.7 \\
    & Joint & 55.8 & 63.6 & 67.9 & 53.3 & 59.0 \\
    \midrule
    DC-RL w/o spatial consistency & Per-view & 57.2 & 68.0 & 71.7 & 49.3 & 55.8 \\
    & Joint & 58.5 & 70.6 & 74.0 & 59.0 & 65.1 \\
    \midrule
    DC-RL & Per-view & 60.1 & 70.2 & 74.8 & 54.3 & 60.4 \\
    \hlrow & Joint & \best{61.5} & \best{72.1} & \best{77.0} & \best{65.1} & \best{71.0} \\
    \bottomrule
  \end{tabularx}
\end{table}

\begin{table}[!htbp]
  \centering
  \renewcommand{\thetable}{H1}
  \caption{\textbf{Clinical-finding attribution under joint supervision.}
  The matched per-view and joint models from \cref{tab:joint-supervision}
  are evaluated on the same 280 MI/MM questions from \bench (140 MI and 140 MM)
  containing image-bound clinical claims. Question-averaged complete-claim
  $F_1$ (\%) uses one-to-one matching: the finding, polarity, tooth identity,
  and source image must all match the reference.
  Unmatched or duplicate predictions are false positives; missing or
  unparseable required claims receive no credit. The reward configuration
  is fixed within each training stage. Gain is joint minus per-view in points.
  Bold and underline mark the highest and second-highest values in each column.}
  \label{tab:clinical-attribution}
  \addtocounter{table}{-1}
  \small
  \setlength{\tabcolsep}{5pt}
  \renewcommand{\arraystretch}{1.05}

  \begin{tabularx}{\linewidth}{l*{3}{C}}
    \toprule
    Training stage & Per-view $F_1$ & Joint $F_1$ & Gain \\
    \midrule
    SFT & 39.2 & 46.3 & 7.1 \\
    DC-RL without spatial consistency & \nd{45.6} & \nd{55.0} & \best{9.4} \\
    \hlrow Full DC-RL & \best{50.7} & \best{58.6} & \nd{7.9} \\
    \bottomrule
  \end{tabularx}
\end{table}

\begin{table}[!htbp]
  \centering
  \renewcommand{\thetable}{H2}
  \caption{\textbf{Supporting-view replacement.}
  The six per-view and joint models from \cref{tab:joint-supervision}
  are evaluated on 182 questions with at least three input views
  (91 MI and 91 MM). A supporting view supplies evidence needed for the
  answer; a non-target view does not. Either view is replaced by a
  same-modality image from another patient, keeping the primary image,
  question, and original reference answer fixed. Scores use the
  question-averaged complete-claim $F_1$ (\%) from
  \cref{tab:clinical-attribution}. Supporting-view drop is matched-input
  $F_1$ minus $F_1$ after supporting-view replacement, in points.}
  \label{tab:view-replacement}
  \addtocounter{table}{-1}
  \footnotesize
  \setlength{\tabcolsep}{3pt}
  \renewcommand{\arraystretch}{1.08}

  \begin{tabularx}{\linewidth}{>{\raggedright\arraybackslash}p{0.22\linewidth}>{\raggedright\arraybackslash}p{0.135\linewidth}*{4}{C}}
    \toprule
    Training stage & \makecell[l]{Training\\configuration}
    & \makecell{Matched\\inputs $F_1$}
    & \makecell{Non-target\\view replaced}
    & \makecell{Supporting\\view replaced}
    & \makecell{Supporting-\\view drop} \\
    \midrule
    SFT & Per-view & 38.3 & 38.6 & 26.4 & 11.9 \\
    \hlrow & Joint & 44.8 & 44.1 & 24.2 & 20.7 \\
    \midrule
    DC-RL without spatial consistency & Per-view & 45.1 & 44.6 & 31.2 & 13.9 \\
    \hlrow & Joint & 54.3 & 54.5 & 32.5 & 21.8 \\
    \midrule
    Full DC-RL & Per-view & 48.8 & 48.5 & 34.8 & 14.0 \\
    \hlrow & Joint & 58.8 & 58.3 & 37.1 & 21.7 \\
    \bottomrule
  \end{tabularx}
\end{table}

\FloatBarrier

\providecommand{\gemsynthans}{100.0}\providecommand{\gemsynthgrnd}{99.3}
\providecommand{\gemsynthcons}{100.0}\providecommand{\gemsynthjoint}{99.3}
\providecommand{\gemgqaans}{71.4}\providecommand{\gemgqagrnd}{48.5}
\providecommand{\gemgqacons}{69.1}\providecommand{\gemgqajoint}{30.9}

\section{Generality of the Consistency Reward}
\label{sec:app:consistency}

The spatial-consistency term in \cref{eq:reward} is defined for dental tooth
layouts. We evaluate the same idea on non-dental images with different
consistency rules. Two experiments use Qwen2.5-VL-7B as the base model and
compare reward settings that differ only in the shaping terms: final-answer
correctness $c$, correctness with grounding, and correctness with grounding and a
consistency term; on GQA we also train correctness with the consistency term alone.
Reinforcement learning uses reward-ranked fine-tuning
\citep{dong2023raft,gulcehre2023rest}. The settings share the base checkpoint,
the training records, and the schedule. We also report zero-shot Gemini 3.1 Pro
on the same test sets for reference \citep{gemini31pro2026}.

The first experiment uses synthetic images. Each image contains several objects
with distinct sizes, and the task asks for the objects and their boxes ordered
from smallest to largest. Absolute grounding scores the predicted boxes against
the references as a set and ignores their order. The consistency score is the
fraction of adjacent predicted boxes that increase in size. Joint accuracy
requires the count to be correct and every predicted box to match the
size-sorted reference at the same position. The base model localizes the objects
but lists them in an arbitrary order, so a prediction can score high on grounding
and near zero on the joint metric. The ordering signal comes from the consistency
reward.

The second experiment uses GQA \citep{hudson2019gqa}. We build the task from the
GQA scene graphs. Each image has a reference object and several instances of a
query class. Some instances stand in one semantic relation to the reference
(holding, riding, sitting on, carrying, and others). The relation is not named in
the question. The model identifies it, counts the instances that hold it, and
boxes them. The relation is a scene-graph edge. It cannot be read off the box
coordinates, so grounding cannot supply it. The count depends on it: the image
also contains query instances that do not stand in the relation. Consistency is
the fraction of predictions whose stated relation matches the scene-graph edge.
It is read from the text and needs no boxes. The answer is the count; the
grounding is the box $F_1$. The test set has 427 held-out images.

\begin{table}[t]
  \centering
  \caption{\textbf{Generality of the consistency reward.} Two non-dental tasks,
  each trained from the same Qwen2.5-VL-7B checkpoint with reward-ranked
  fine-tuning; the reward settings differ only in the shaping terms.
  \emph{Answer} is task-answer accuracy; \emph{Ground} is absolute grounding
  (order-blind box $F_1$ for the synthetic task, box $F_1$ for GQA);
  \emph{Consist.} is the consistency score (fraction of adjacent predicted boxes
  in increasing size order for the synthetic task, fraction of predictions whose
  stated relation matches the scene-graph edge for GQA); \emph{Joint} requires a
  correct answer and, for the synthetic task, every predicted box matching the
  size-sorted gold box at the same position at IoU $0.5$; for GQA, box $F_1\ge0.5$
  and the correct relation. Zero-shot Gemini 3.1 Pro is listed for reference.
  The best fine-tuned value in each metric column within a block is bolded.}
  \label{tab:consistency}
  \normalsize
  \setlength{\tabcolsep}{5pt}
  \renewcommand{\arraystretch}{1.1}
  \begin{tabular}{@{}l cccc@{}}
    \toprule
    Reward & Answer & Ground & Consist. & Joint \\
    \midrule
    \multicolumn{5}{@{}l}{\emph{Synthetic ordering (smallest to largest)}} \\
    Gemini 3.1 Pro (zero-shot)      & 100.0 & 99.3 & 100.0 & 99.3 \\
    Answer only                     & 99.5 & 77.9 & 49.7 & 1.1 \\
    \;+ grounding                   & \best{99.6} & 84.2 & 49.8 & 1.6 \\
    \;+ grounding + consistency    & 99.5 & \best{90.9} & \best{98.7} & \best{71.6} \\
    \midrule
    \multicolumn{5}{@{}l}{\emph{GQA (scene-graph relation)}} \\
    Gemini 3.1 Pro (zero-shot)      & 71.4 & 48.5 & 69.1 & 30.9 \\
    Answer only                     & 85.5 & 46.9 & 75.4 & 44.7 \\
    \;+ grounding                   & 85.0 & \best{50.9} & 73.5 & \best{45.2} \\
    \;+ grounding + consistency     & \best{85.9} & 48.0 & 77.8 & \best{45.2} \\
    Answer only + consistency       & \best{85.9} & 47.5 & \best{78.0} & 45.0 \\
    \bottomrule
  \end{tabular}
\end{table}

\begin{figure}[t]
  \centering
  \begin{minipage}[t]{0.40\linewidth}
    \centering
    \includegraphics[height=3.2cm]{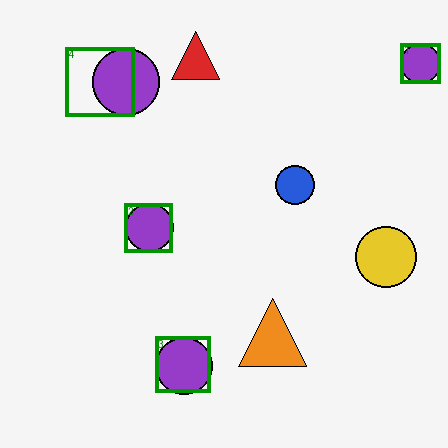}
  \end{minipage}\hfill
  \begin{minipage}[t]{0.52\linewidth}
    \centering
    \includegraphics[height=3.2cm]{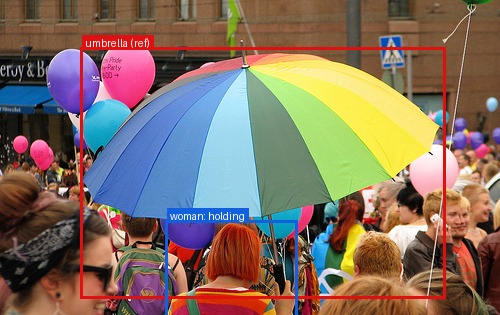}
  \end{minipage}
  \caption{\textbf{One example per task}, with boxes from the consistency model.
  \emph{Left, synthetic:} \emph{List all purple circles from smallest to largest.}
  The model returns \texttt{\{"count":4,"boxes":[\ldots]\}} with boxes ordered
  $1\!\to\!4$ by size. \emph{Right, GQA:} the image has one umbrella and several
  women. The model identifies the relation, counts the women that hold the
  umbrella, and boxes them: \texttt{\{"relation":"holding","count":1,\ldots\}}.
  One woman holds the umbrella; the others do not. Both cases score $1.0$ on the
  joint metric.}
  \label{fig:consistency-examples}
\end{figure}

\Cref{tab:consistency} reports the results. The consistency reward gives the
highest consistency score in both experiments. On the synthetic task it also gives
the highest joint accuracy. \Cref{fig:consistency-examples} shows one example per
task. On the synthetic task
the consistency term raises the order-sensitive joint accuracy from 1.6\% to
71.6\%, because the size order is not determined by absolute box positions. It
also raises absolute grounding from 84.2\% to 90.9\%: fitting the size order
sharpens the boxes. On GQA the consistency term raises relation consistency from
75.4\% to 78.0\%. The grounding term does not: it moves relation consistency to
73.5\%. The relation is a scene-graph edge, independent of the box coordinates, so
grounding cannot supply it. Consistency read from the text alone gives the same
relation gain as consistency with grounding.

Zero-shot Gemini 3.1 Pro reaches \gemsynthjoint\% joint accuracy on the synthetic
task and \gemgqajoint\% on GQA. The synthetic ordering is within reach for a
frontier model, and the consistency reward moves the 7B model toward it on the
part that absolute grounding leaves unsolved. On GQA the frontier model names the
correct scene-graph relation on \gemgqacons\% of images, below the fine-tuned 7B
model. It also localizes weakly under zero-shot transfer, so its grounding and
joint stay low.

The consistency reward can improve absolute grounding, as the synthetic grounding
gain shows. The largest gains appear when the consistency rule is part of the
correct solution and is not recoverable from the boxes alone, as with size order
here or with tooth ordering in the dental task. On GQA the relation
is a scene-graph edge that grounding cannot supply, so the consistency reward is
the signal that improves graph faithfulness; the gain is smaller because
recognizing the relation is bounded by perception. In both cases grounding alone
does not secure the consistency, and the consistency reward improves it. This
holds beyond dental tasks.

\FloatBarrier

\section{Dentist-Verified Model Output Case Studies}
\label{sec:app:tasks}

\begin{figure}[!htbp]
  \centering
  \includegraphics[width=\linewidth]{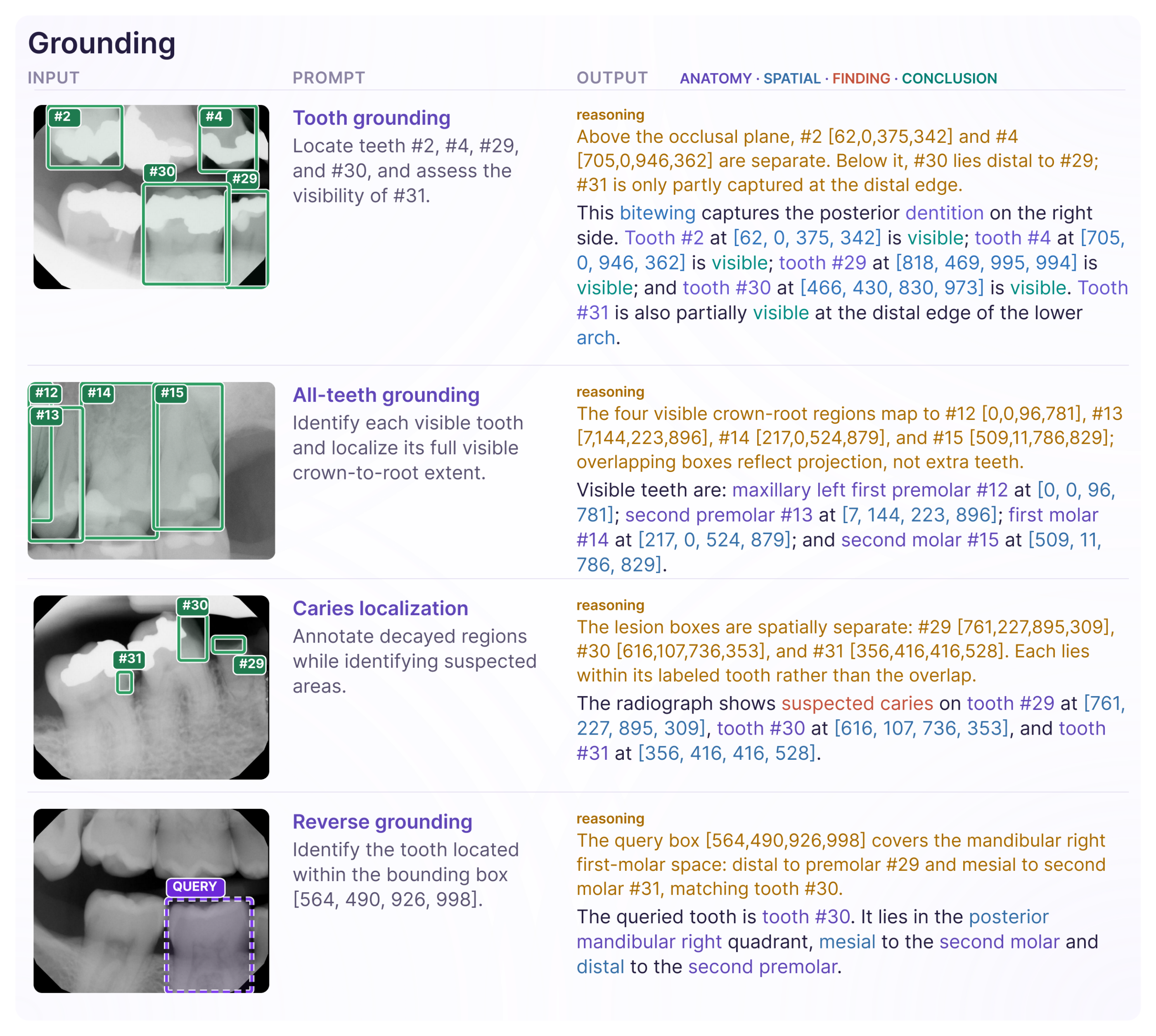}
  \caption{\textbf{Grounding and localization.} This set of tasks evaluates the
  ability of the model to ground the solution in the image. It includes tooth
  grounding, pathology localization, grounding of multiple objects, and queries
  about grounded information.}
  \label{fig:case-grounding}
\end{figure}

\begin{figure}[p]
  \centering
  \includegraphics[width=\linewidth]{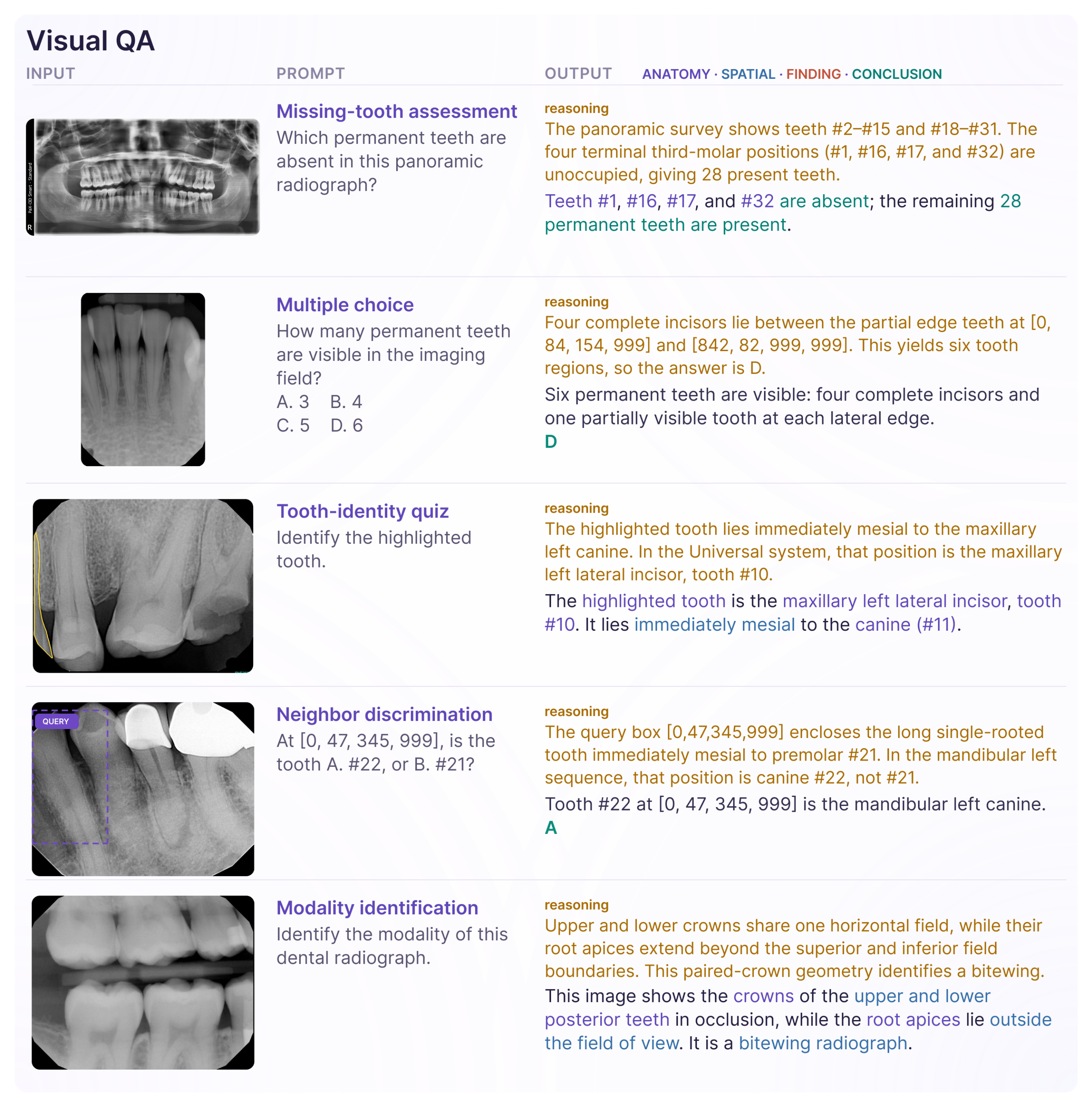}
  \caption{\textbf{Visual question answering and classification.} Examples
  include tooth identification, counting, closed questions, and modality
  recognition.}
  \label{fig:case-vqa}
\end{figure}

\begin{figure}[p]
  \centering
  \includegraphics[width=\linewidth]{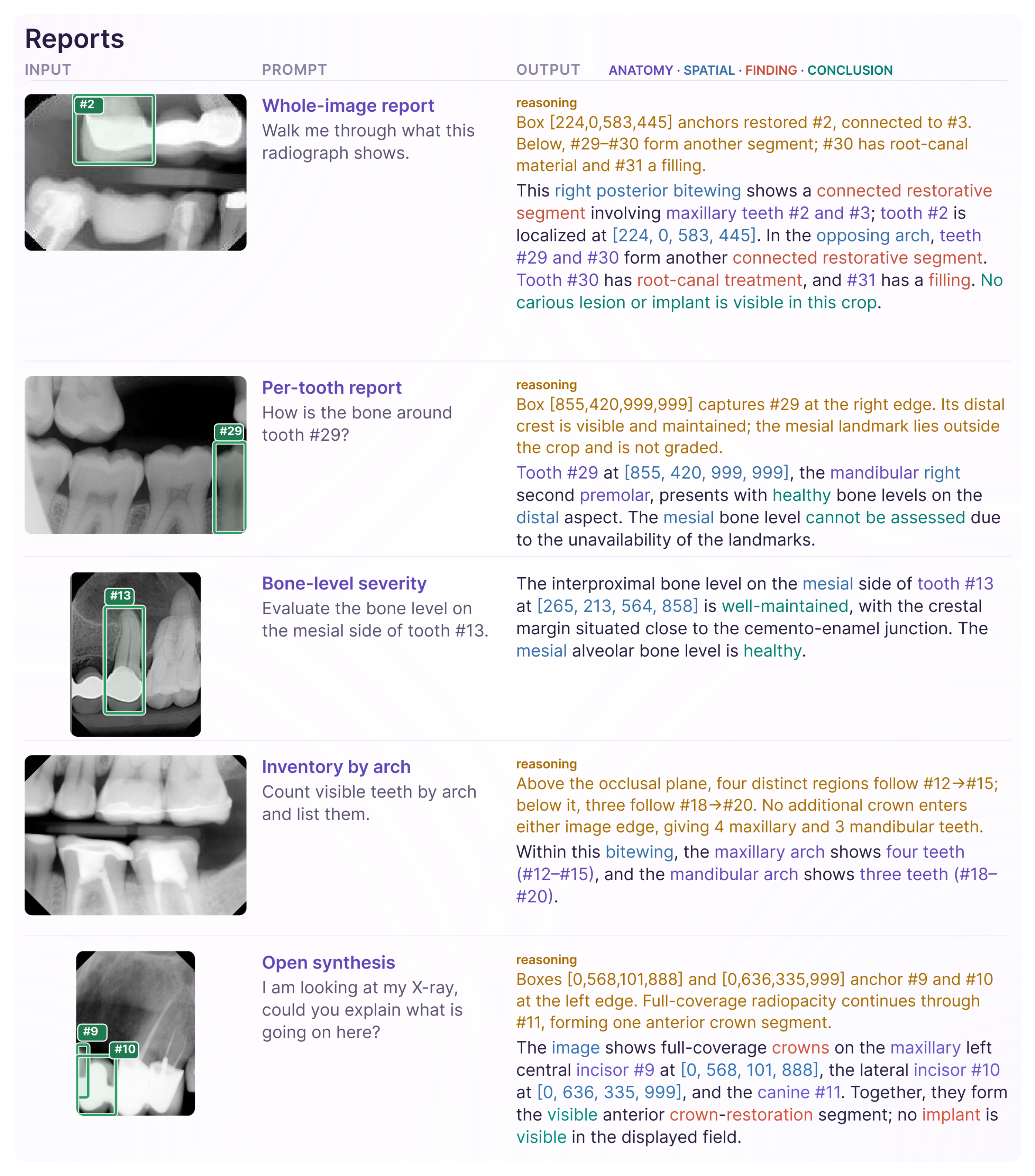}
  \caption{\textbf{Reports and structured reads.}}
  \label{fig:case-reports}
\end{figure}

\begin{figure}[p]
  \centering
  \includegraphics[width=\linewidth]{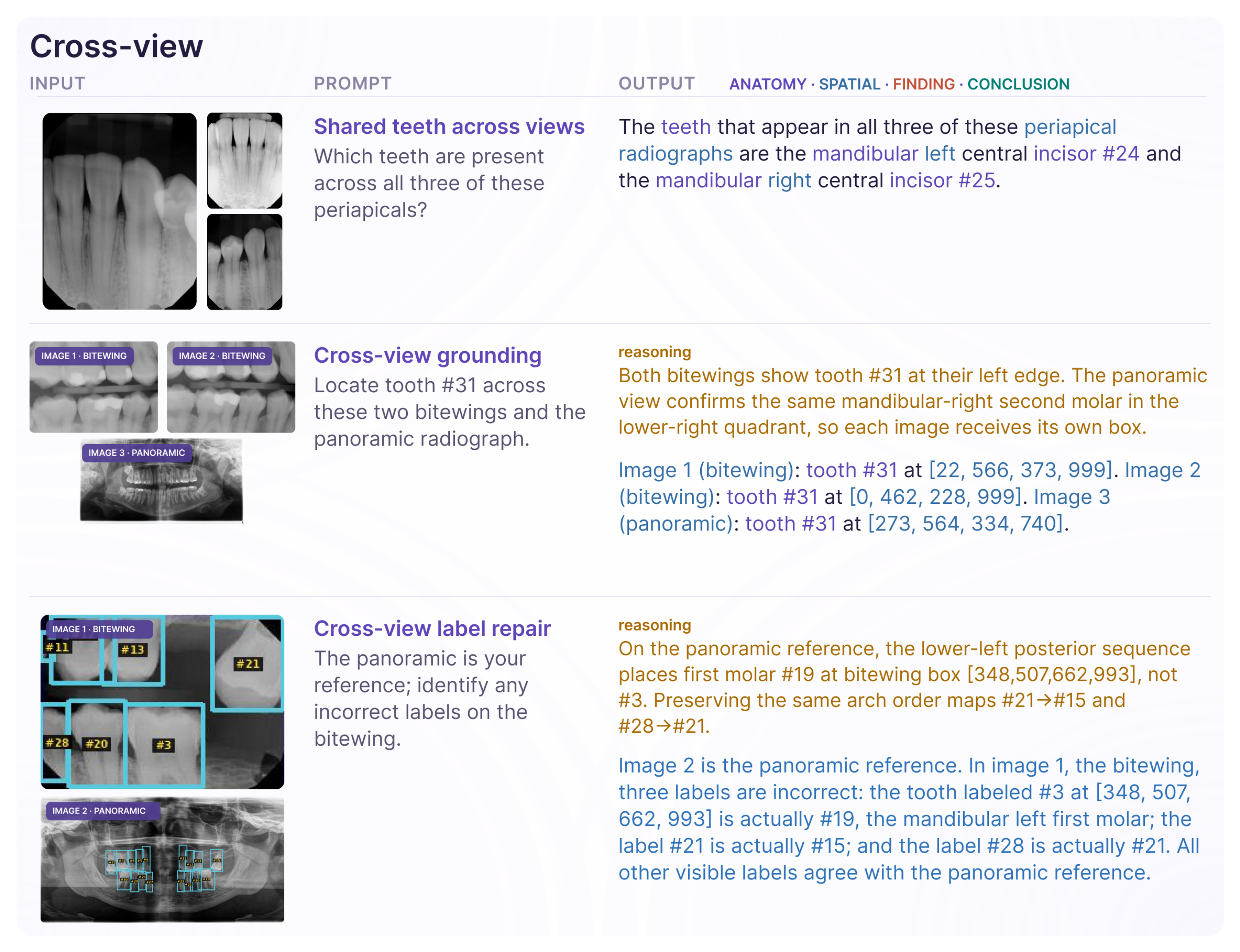}
  \caption{\textbf{Cross-view reasoning.} Cross-view reasoning tasks involve
  multiple full-mouth X-ray (FMX) views as well as a panoramic radiograph, and the
  model is required to aggregate the information across multiple views to provide a
  consistent answer.}
  \label{fig:case-crossview}
\end{figure}

\begin{figure}[p]
  \centering
  \includegraphics[width=\linewidth]{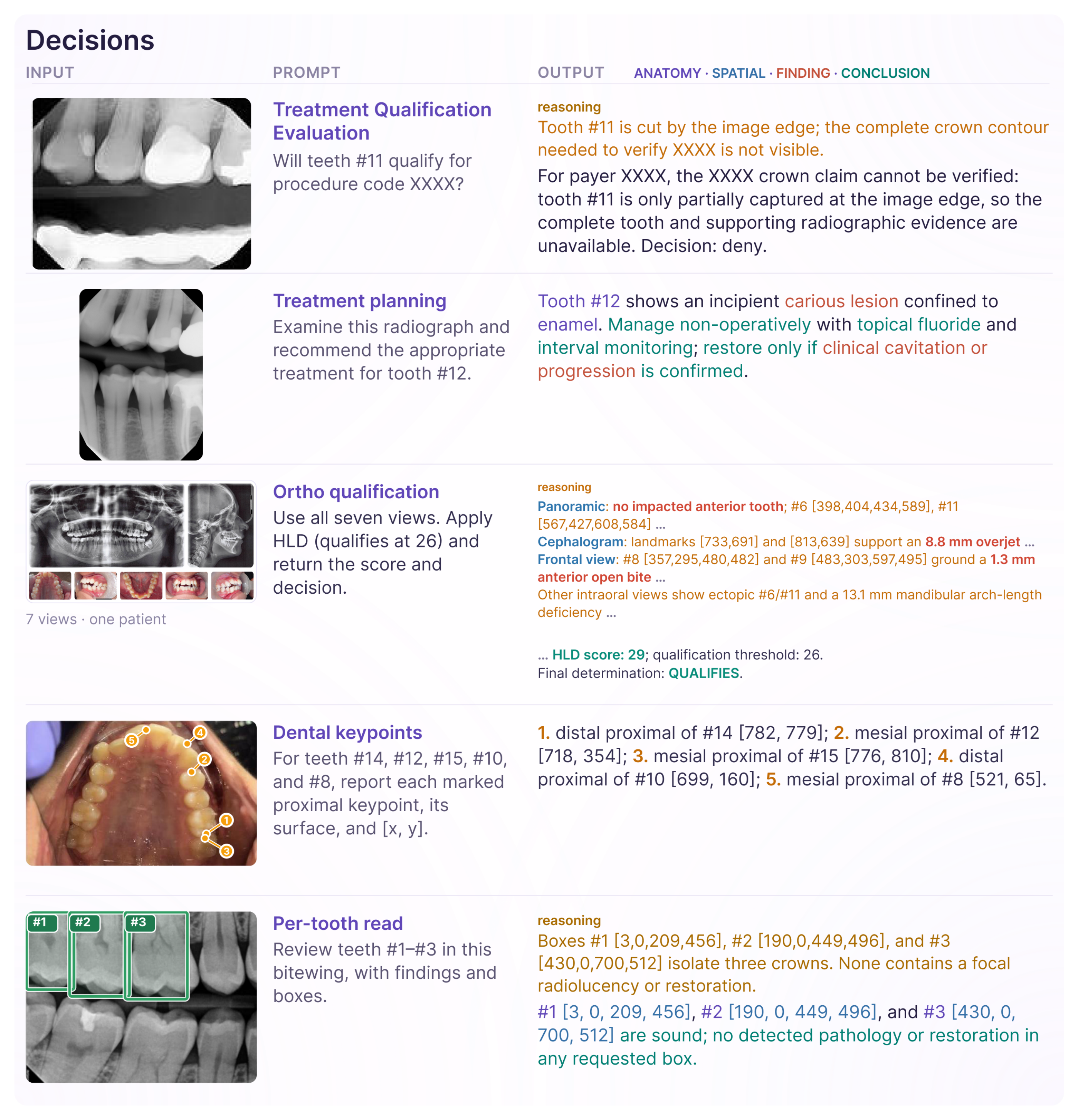}
  \caption{\textbf{Clinical decisions and structured records.} Decision and
  per-tooth examples connect each conclusion to its supporting evidence.}
  \label{fig:case-decisions}
\end{figure}

\begin{figure}[p]
  \centering
  \includegraphics[width=\linewidth]{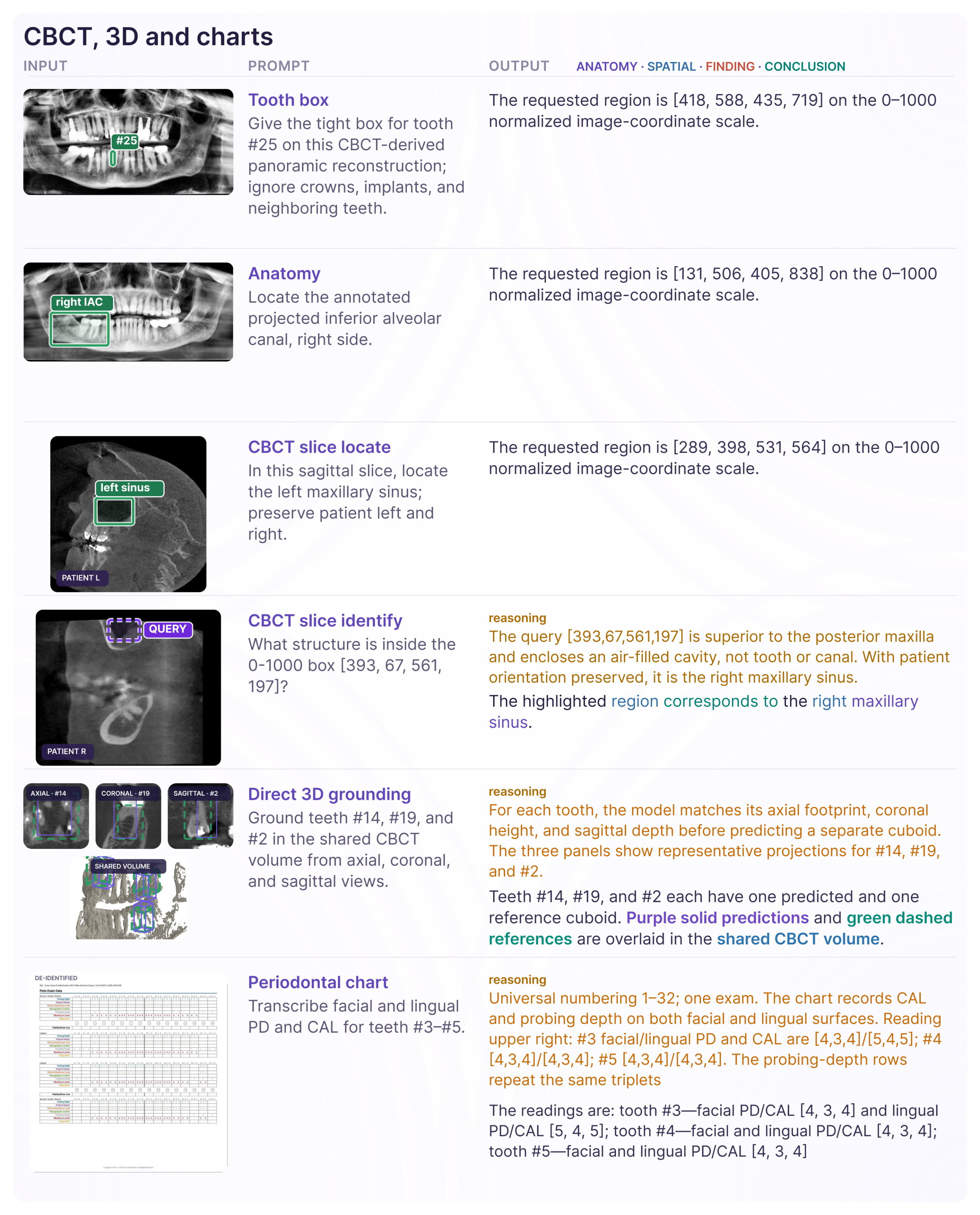}
  \caption{\textbf{CBCT and Periochart.} Coordinates on
  panoramic reconstructions use the same geometry that produced the rendered
  view. Direct-volume examples overlay predictions (purple, solid) and
  references (green, dashed) on axial, coronal, and sagittal slices and in the
  shared volume.}
  \label{fig:case-cbct}
\end{figure}

Figures~\ref{fig:case-grounding}--\ref{fig:case-cbct} present case studies
from real Overjet-1 model outputs. Dentists verified every displayed answer
against the corresponding clinical evidence. Each case includes the inputs,
prompt, and model output.

\FloatBarrier

\end{document}